\PassOptionsToPackage{framemethod=tikz}{mdframed}
\documentclass[11pt,letterpaper,onecolumn]{hunyuan_arxiv}

\usepackage[authoryear,sort&compress,round]{natbib}
\usepackage[most,breakable,skins]{tcolorbox}
\tcbuselibrary{skins,breakable}
\usepackage{microtype}
\usepackage{wrapfig}
\usepackage{listings}
\usepackage{booktabs}
\usepackage{tabularx}
\usepackage{array}
\usepackage{multirow}
\usepackage{ragged2e}
\usepackage{tikz}
\usepackage{pifont}
\usetikzlibrary{arrows.meta,positioning,shapes.geometric,fit,calc,backgrounds}

\let\cite\citep

\definecolor{tableHeadBg}{HTML}{EAF1F8}
\definecolor{tableBandBg}{HTML}{F7FAFC}
\definecolor{tableGroupBg}{HTML}{F1F5F9}
\definecolor{tableRule}{HTML}{94A3B8}
\definecolor{tableText}{HTML}{1F2937}

\setlist[itemize]{leftmargin=*}
\setlist[enumerate]{leftmargin=*}

\AtBeginEnvironment{tabular}{\arrayrulecolor{tableRule}}
\AtBeginEnvironment{tabularx}{\arrayrulecolor{tableRule}}

\AtBeginDocument{%
  \setlength{\parindent}{0pt}%
  \setlength{\parskip}{0.6\baselineskip plus 2pt}%
}

\makeatletter
\renewcommand{\abscontent}{}
\renewenvironment{abstract}
  {\begin{tcolorbox}[
      colback=gblue9!5,
      colframe=gblue9!5,
      boxrule=0pt,
      arc=6pt,
      left=8pt,right=8pt,
      top=6pt,bottom=6pt,
      breakable]
   \absfont}
  {\end{tcolorbox}\par\bigskip}
\makeatother

\usepackage{bm}
\usepackage{makecell}
\usepackage{placeins}
\usepackage{algorithm}
\usepackage{algpseudocode}

\newcommand{\method}{\textup{\textsc{BRIDGE}}}

\AtBeginEnvironment{tabular*}{\arrayrulecolor{tableRule}}
\makeatletter
\def\AB@authnote#1{}
\def\AB@affilnote#1{}
\renewcommand\AB@affilsepx{\protect\\ \protect\Affilfont}
\makeatother

\title{Known in Latent, Lost in Decoding: \\ The Representation--Execution Gap in Full-Duplex Speech}

\author{
Haoyu Zhang$^{1,2,3}$ \quad Jiajun Deng$^{1}$ \quad Zongxian Yang$^{2}$ \quad Yulong Chen$^{2}$\\  \quad Zinco J$^{5}$ \quad Yifan Zhang$^{4*}$
}

\affil{$^1$Tencent; \enspace $^2$CityU, Hong Kong; \enspace $^3$SLAI; \enspace $^4$CityU, Dongguan; \enspace $^5$PKU;}

\contribution{$^*$Corresponding author.}

\begin{document}

\maketitle

\begin{abstract}
Full-duplex spoken dialogue models must continuously coordinate speaking and listening, yet current systems suffer contradictory turn-taking failures across architectures and conversational phases.
Probing frozen hidden states across four paradigms (MiniCPM-o~4.5, Freeze-Omni, Moshi, and 13B Lychee-FD), we uncover a universal \textbf{Representation--Execution Gap}: internal activations already cleanly separate genuine turn transitions from distractions during both model and user speech, yet native decoders project this awareness into opposite execution errors.
To close this gap, we introduce \textbf{\method{}} (\textbf{B}idirectional \textbf{R}eadout \textbf{I}nterface for \textbf{D}uplex \textbf{G}ated \textbf{E}xecution), which reads each step's frozen hidden state and temporal change via two learnable lightweight gates---a speaking gate that yields on real interruptions and shields floor-holding speech, and a listening gate that blocks bystander distractors while waking speech on turn-ends and urgent cues, passing neutral frames untouched---mapped directly to native $\textsc{Speak}\!\leftrightarrow\!\textsc{Listen}$ actions.
Evaluated across the full DuplexAct benchmark on all four backbones, \method{} consistently improves turn-taking execution, joint task accuracy, and timing alignment across both conversational halves and generalizes zero-shot to unseen pragmatic conditions.
\end{abstract}

\vspace{-1.0em}
\noindent\begin{minipage}{\textwidth}
  \centering
  \includegraphics[width=\textwidth]{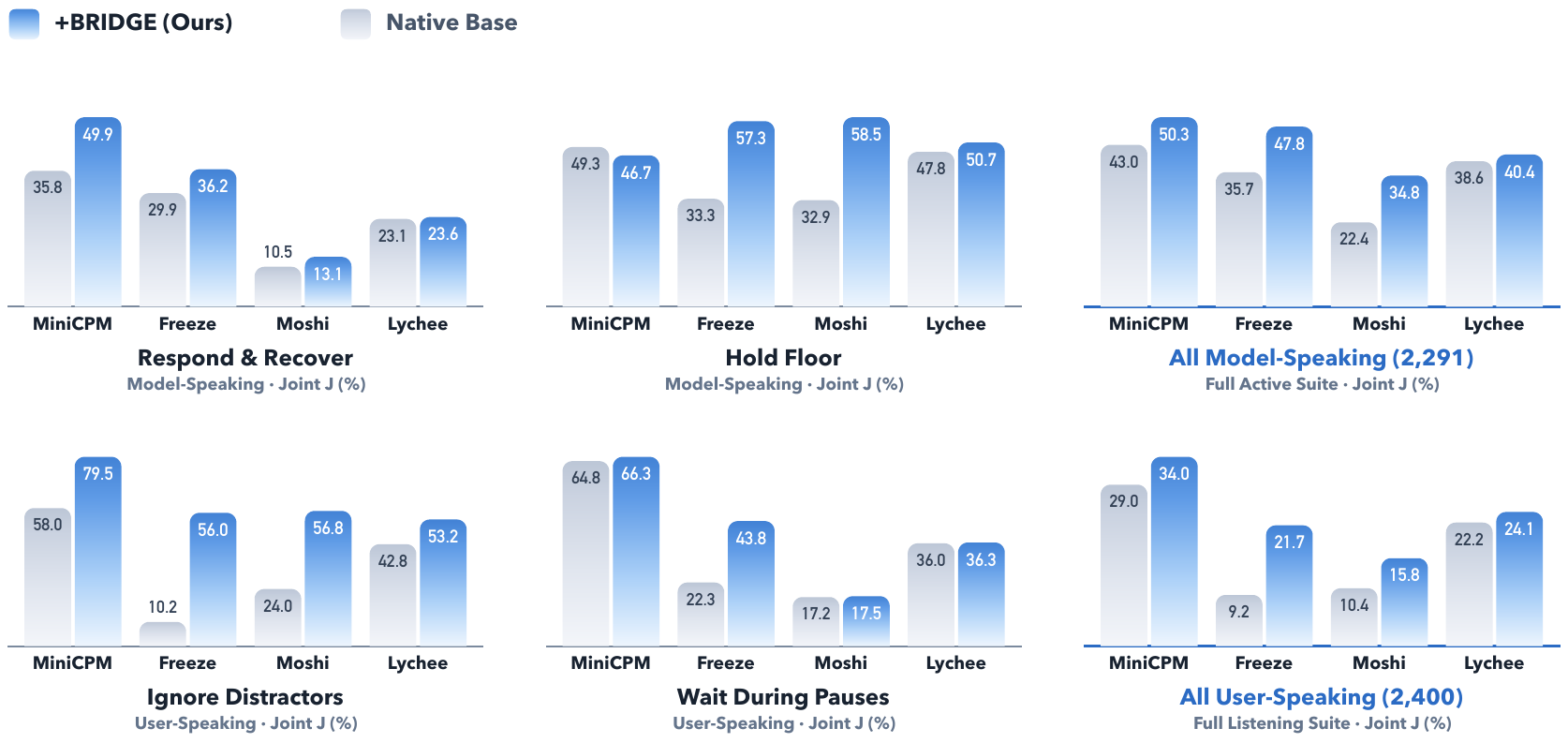}
  \vspace{-0.8em}
  \captionof{figure}{\textbf{Cross-Architecture Joint Full-Success ($J$, \%) Overview of +\method{} (Ours) vs.\ Native Base Across All Full-Duplex Scenarios ($N=4{,}691$ Dialogues, GPT-5.4 Judge).}
  \textbf{Top row (Model-Speaking Half, $N=2{,}291$):} Respond \& Recover, Hold Floor, and overall Active-Speaker Joint accuracy across paired base-applicable dialogues (Table~\ref{tab:main_results}).
  \textbf{Bottom row (User-Speaking Half, $N=2{,}400$):} Ignore Distractors, Wait During Pauses, and overall User-Speaking Joint accuracy across all $2{,}400$ dialogues.
  Across four distinct architectural paradigms (MiniCPM-o~4.5, Freeze-Omni, Moshi, and Lychee-FD), mounting \method{}'s lightweight frozen-latent gates delivers consistent end-to-end Joint gains across both conversational halves without updating backbone weights.}
  \label{fig:teaser_all}
\end{minipage}
\par\vspace{0.5em}

\setcounter{footnote}{0}
\renewcommand{\thefootnote}{\arabic{footnote}}

\section{Introduction}
\label{sec:intro}

Fluent human conversation is inherently full-duplex: speakers and listeners operate over overlapping acoustic channels, projecting turn transitions hundreds of milliseconds before utterance boundaries, yielding gracefully when interrupted to correct, clarify, or redirect, and effortlessly filtering out background chatter or side conversations without losing the speaking floor~\citep{sacks1974simplest,skantze2021turntaking}.
In contrast to half-duplex voice assistants---which enforce rigid turn-taking barriers through end-of-utterance detectors---recent full-duplex spoken dialogue models pursue simultaneous listening and speaking through four distinct architectural blueprints with starkly different surface control mechanisms:
(i)~\emph{chunk-interleaved omni-LLMs}, exemplified by MiniCPM-o~4.5~\citep{cui2026minicpmo}, which interleave $1\text{s}$ user audio chunks and assistant text/speech tokens inside a unified 8B multimodal transformer, switching between speaking and listening via discrete mode tokens (\texttt{<|speak|>}/\texttt{<|listen|>}) emitted by the shared LM head;
(ii)~\emph{modular streaming pipelines}, exemplified by Freeze-Omni~\citep{wang2025freezeomni}, which pair a frozen 7B text LLM with a streaming speech encoder and neural TTS decoder while delegating turn control to an external energy-based Silero VAD barge-in switch (while speaking) and a separate auxiliary turn-state classifier (\texttt{predictor\_head}, while listening);
(iii)~\emph{audio-native dual-stream transformers}, exemplified by Moshi~\citep{defossez2024moshi}, which autoregressively model user and assistant neural audio codec streams in lockstep at $12.5\text{Hz}$ ($80\text{ms}$ frames) with no explicit duplex control tokens, implicitly governing speech versus silence through whether an inner-monologue text stream emits \texttt{PAD} or lexical tokens; and
(iv)~\emph{hybrid multi-stream control-head models}, exemplified by Lychee-FD~(13B)~\citep{liu2026lycheefd}, which pair continuous $400\text{ms}$ acoustic streaming with dedicated 4-layer Transformer sub-decoders that structurally decouple semantic, speech-token, and discrete control channels (\texttt{<|sl|>}/\texttt{<|ks|>} while speaking; \texttt{<|ss|>}/\texttt{<|kl|>} while listening).

Despite rapid progress in speech naturalness and spoken question answering, our systematic black-box evaluation of these four representative backbones on the full DuplexAct benchmark ($4{,}691$ dialogues spanning 24 interaction conditions; \citealp{dong2026duplexact}) reveals striking, mutually contradictory turn-taking failures across \emph{both} architectural paradigms and conversational phases.
When the \textbf{model is speaking} (active-speaker half, $2{,}291$ dialogues), MiniCPM-o~4.5 talks stubbornly past direct user interruptions (failing nearly half of Respond-and-Recover cues with $2.61\text{s}$ median stop lag), whereas the other three architectures yield too impulsively: Freeze-Omni's blind Silero VAD slices off active TTS within $0.19\text{s}$ on any background noise ($48.2\%$ Hold-Floor Interactiveness); Moshi surrenders the floor on over half of Hold-Floor distractors ($44.8\%$) while still missing $59.5\%$ of recoveries; and Lychee-FD~(13B) fires impulsive $0.40\text{s}$ \texttt{<|sl|>} yields on bystander chatter ($68.3\%$ on other-directed speech).
Even more remarkably, when the \textbf{user is speaking} (user-speaking half, $2{,}400$ dialogues), these pathologies \emph{invert polarity}: MiniCPM-o~4.5 flips into \texttt{<|listen|>} inertia---missing $99.5\%$ of immediate turn-taking windows and failing $97.2\%$ of causal urgent help and safety interruptions ($2.8\%$ causal $I$, $0.2\%$ $J$; while still answering $33.5\%$ of Ignore distractors, $51.0\%$ on other-directed speech)---whereas the over-yielding models flip into indiscriminate chatter, with Freeze-Omni talking across $77.5\%$ of Ignore distractors, $47.8\%$ of Wait pauses, and $51.7\%$ of pre-cue Interrupt-User monologues ($0.0\%$ causal $J$), Moshi leaking into $70.8\%$ of distractors and $73.2\%$ of pre-cue Interrupt-User openings ($0.0\%$ causal $I$ and $J$), and Lychee-FD~(13B) leaking into $56.0\%$ of Ignore distractors ($78.0\%$ on other-directed speech) while failing $90.0\%$ of causal urgent interrupts ($10.0\%$ causal $I$, $0.2\%$ $J$).

\begin{figure}[t]
  \centering
  \includegraphics[width=\textwidth]{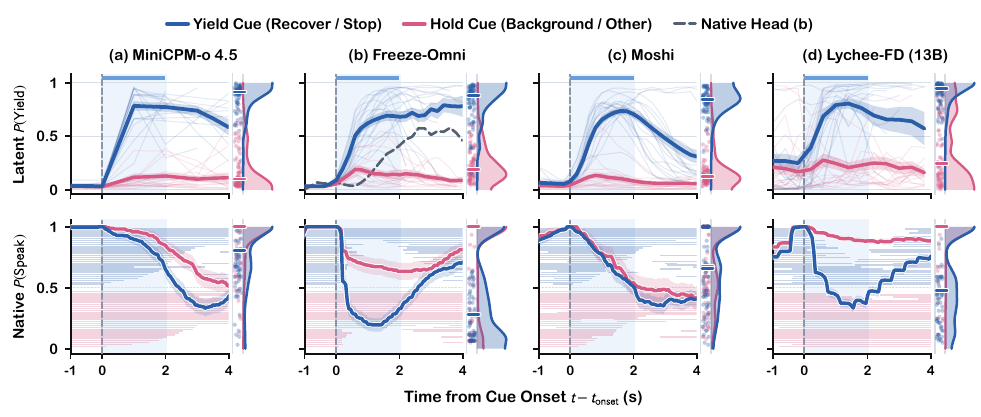}
  \caption{\textbf{Empirical Anatomy of the Representation--Execution Gap Across Four Full-Duplex Paradigms (Active-Speaker Half).}
  Columns compare (a)~MiniCPM-o~4.5 ($1\text{s}$ chunk-interleaved omni-LLM, frozen latent AUROC $0.992$), (b)~Freeze-Omni ($160\text{ms}$ modular Qwen2-7B pipeline, frozen latent AUROC $0.969$ vs.\ native \texttt{predictor\_head} $0.707$), (c)~Moshi ($80\text{ms}$ dual-stream audio-native LM, frozen linear latent AUROC $0.995$), and (d)~Lychee-FD~(13B, $400\text{ms}$ hybrid multi-stream, frozen latent AUROC $0.911$/$0.940$, within-real $0.951$/$0.971$).
  \textbf{Top row (Frozen Latent Readout):} Causal $P(\mathrm{Yield} \mid h_t)$ aligned to cue onset $t_{\mathrm{onset}}=0$ (bold curves: validation mean $\pm 95\%$ CI; thin strands: 18+18 clip trajectories; shaded window: $[0, 2\text{s}]$ cue; right margin: Raincloud peak-probability KDEs). In (b), the dashed slate curve plots Freeze-Omni's native \texttt{predictor\_head}, trailing Qwen2-7B by nearly $2\text{s}$.
  \textbf{Bottom row (Native Decoder Execution):} Fold-0 baseline speech activity across 60 stratified clips per model (top 30: Yield; bottom 30: Hold) with mean $P(\mathrm{Speak}) \pm 95\%$ CI and right-edge Raincloud $[0, 3\text{s}]$ speaking-fraction KDEs. Despite clean latent separation (top), native decoders collapse in opposite ways (bottom): MiniCPM-o~4.5 under-yields, Freeze-Omni's blind VAD cuts indiscriminately at $t\approx 0.08\text{s}$, Moshi collapses Yield and Hold medians on top of each other, and Lychee-FD drops Hold speech impulsively.}
  \label{fig:intro_gap}
\end{figure}

A conventional explanation attributes these failures to deficient multimodal perception or inadequate turn-taking comprehension, prescribing expensive end-to-end continual pretraining, supervised fine-tuning, or interaction reinforcement learning over large duplex dialogue corpora~\citep{wu2025aligning,wu2026silentthought}.
However, end-to-end retraining is costly, architecture-specific, and notoriously prone to catastrophic degradation of voice timbre, linguistic instruction-following, or passive-listener timing; conversely, external energy VADs are semantically blind to whether overlapping speech is a directed interruption or ambient chatter, and direct representation-space activation steering risks distorting downstream audio codec generation.
More fundamentally, the black-box evidence above challenges the perception-deficit diagnosis itself: these 7B--13B models already excel at spoken comprehension and fluent generation, yet their turn-taking errors are not uniform failures to understand---they diverge sharply with each model's surface control mechanism and invert polarity across speaking and listening (ruling out simple global speaking-threshold tuning).
This points to an alternative hypothesis: the backbone may already \emph{perceive} conversational intent internally, while the decisive bottleneck lies at the decoding interface projecting hidden representations into surface $\textsc{Speak}\!\leftrightarrow\!\textsc{Listen}$ execution.

To test this hypothesis directly, we freeze all backbone weights and train a lightweight causal linear/MLP readout solely over the final-layer hidden state and its first-order temporal difference $[h_t;\, h_t - h_{t-1}]$: if turn-taking failures stemmed from deficient perception, frozen hidden states should remain inseparable; instead, probing uncovers a universal \textbf{Representation--Execution Gap} (Figure~\ref{fig:intro_gap}):
\begin{itemize}[leftmargin=1.4em,itemsep=3pt,topsep=3pt]
  \item \textbf{Known in Latent.} Across all four active-speaker paradigms, frozen hidden readouts separate genuine Yield cues (Recover/Stop) from Hold-Floor distractors with validation AUROC of \textbf{0.992} / \textbf{0.931} on MiniCPM-o~4.5, \textbf{0.969} / \textbf{0.984} on Freeze-Omni, \textbf{0.995} (\emph{purely linear}) on Moshi, and \textbf{0.911} / \textbf{0.940} (within-real \textbf{0.951} / \textbf{0.971}) on 13B Lychee-FD---holding strongly within synthetic-only ($0.878$--$1.000$) and real-only ($0.951$--$0.994$) meeting subsets alike---and likewise separate User-Speaking distractors, turn-ends, and urgent barge-in cues at \textbf{0.850--0.999} AUROC (Table~\ref{tab:userspeak_latent}).
  \item \textbf{Lost in Decoding.} Placing frozen latent readouts side by side with native control interfaces (Figure~\ref{fig:intro_gap}, bottom row; Tables~\ref{tab:latent_audit} and~\ref{tab:userspeak_latent}) exposes how each surface decoder distorts the same internal awareness into opposite execution failures:
  (a)~MiniCPM-o~4.5 traps its clean latent boundary behind sticky discrete \texttt{<|speak|>}/\texttt{<|listen|>} mode inertia from its shared LM head;
  (b)~Freeze-Omni's frozen Qwen2-7B already detects turn intent accurately, yet execution is misrouted through an instant blind Silero VAD ($t \approx 0.08\text{s}$) and a sluggish/dead auxiliary \texttt{predictor\_head} ($0.707$ Active-Speaker AUROC, $0.595$ synthetic---trailing its own LLM by $26.2$ AUROC points and nearly two seconds---and $0.301$--$0.493$ during user speech);
  (c)~Moshi houses the cleanest \emph{linear} latent boundary of all four backbones, yet its continuous \texttt{PAD} dual-stream decoder collapses Yield and Hold speaking trajectories directly on top of each other; and
  (d)~Lychee-FD~(13B) provides a decisive \emph{converse architectural validation}: because its dedicated 4-layer Transformer control sub-decoder structurally decouples duplex control from semantic and speech generation at training time, it already unlocks most of its Active-Speaker latent awareness natively ($0.834$ native vs.\ $0.911$ latent AUROC); yet inside the same 13B model, wherever training left listening regimes only partially aligned or unaligned---specifically bystander rejection ($0.670$ native vs.\ $0.993$ latent) and proactive barge-in ($0.349$ vs.\ $0.945$)---the Representation--Execution Gap immediately re-opens wide.
\end{itemize}

Given that clean turn-intent signals already reside in frozen hidden states, converting them into a naive unidirectional threshold trigger still fails along two axes:
(i)~\textbf{temporal and risk asymmetry}, where a single false spike breaks Hold-Floor or Wait continuity while halting mid-utterance without coordinated silence waiting causes talk-over or dropped handoffs; and
(ii)~\textbf{polarity inversion across architectures and phases}, where models that refuse to stop while speaking stall in silence while listening and models that yield impulsively while speaking chatter indiscriminately while listening---meaning neither global speaking-threshold tuning nor a unidirectional yield trigger can repair blind-VAD cutoffs, timid \texttt{PAD} stalls, or silenced user-speaking turns.

To bridge this gap, we introduce \textbf{\method{}} (\textbf{B}idirectional \textbf{R}eadout \textbf{I}nterface for \textbf{D}uplex \textbf{G}ated \textbf{E}xecution), a frozen-backbone closed-loop controller organized around one lightweight causal classifier per dialogue phase (Figure~\ref{fig:unified_loop}): a 2-class speaking gate $f_{\mathrm{spk}}$ and a 4-primitive listening gate $f_{\mathrm{lst}}$, driving the same two atomic transitions ($\textsc{Speak}\!\leftrightarrow\!\textsc{Listen}$) at each architecture's native decoding boundary.
During active speech, \method{} pairs a deterministic \emph{three-beat yield protocol} with floor-preserving hold protection; during user speech, it pairs \emph{2-second shield hysteresis} with \emph{speak-lock} wake-up, passing neutral frames unmodified (\textsc{Native Pass}).

\paragraph{Contributions.}
\begin{enumerate}[leftmargin=1.4em,itemsep=3pt,topsep=3pt]
  \item \textbf{Dual-Dimension Discovery of the Representation--Execution Gap:} We causally probe frozen hidden states across four architectural paradigms (MiniCPM-o~4.5, Freeze-Omni, Moshi, and 13B Lychee-FD) and both conversational phases (Model-Speaking and User-Speaking), uncovering $0.911$--$0.995$ active-speaker AUROC and $0.850$--$0.999$ user-speaking AUROC alongside opposite, phase-inverting decoder failures (Figures~\ref{fig:intro_gap} and~\ref{fig:userspeak_gap}, Tables~\ref{tab:latent_audit} and~\ref{tab:userspeak_latent}).
  \item \textbf{Unified Two-State Bidirectional Control (\method{}):} We design a frozen-backbone closed-loop controller mounting one lightweight readout per dialogue phase---a 2-class speaking gate $f_{\mathrm{spk}}$ and a 4-primitive listening gate $f_{\mathrm{lst}}$ over $\{\textsc{Hold}, \textsc{Shield}, \textsc{TurnTake}, \textsc{BargeIn}\}$---sharing temporal-difference features, validation model selection and risk calibration, symmetric phase stabilizers, and architecture-native $\textsc{Speak}\!\leftrightarrow\!\textsc{Listen}$ mounting (Section~\ref{sec:method}, Figure~\ref{fig:unified_loop}, Algorithms~\ref{alg:bridge_speak}--\ref{alg:bridge_listen}).
  \item \textbf{Complete 4,691-Dialogue DuplexAct Benchmark Evaluation Across All Four Paradigms:} We evaluate \method{} across all $2{,}291$ active-speaker and $2{,}400$ user-speaking DuplexAct dialogues on all four backbones ($8/8$ full cells, $18{,}764$ paired dialogues / $37{,}528$ system rollouts) under strict two-fold out-of-fold protocols scored by Whisper-large-v3 and GPT-5.4, including six pragmatic conditions held out from training across both folds (Figure~\ref{fig:teaser_all}, Tables~\ref{tab:main_results}, \ref{tab:userspeak_main}, and~\ref{tab:unseen}).
  \item \textbf{Closed-Loop Four-Quadrant Anatomy and Boundary Characterization:} We pair 2D representation-vs-execution diagnostics (Figures~\ref{fig:quadrant_closed_loop} and~\ref{fig:userspeak_quadrant}) with full-coverage causal ledgers (Tables~\ref{tab:quadrant_closed_loop} and~\ref{tab:userspeak_quadrant}) and 80 dual-track acoustic case studies (40 Active-Speaker + 40 User-Speaking, Appendix~\ref{app:cases}), explicitly separating control-timing decoupling ($I$) from each frozen backbone's semantic generation boundary ($S\mid I$) and physical chunk-grid limits (Section~\ref{sec:failures}).
\end{enumerate}

\section{Related Work}
\label{sec:related}

\paragraph{Full-Duplex Spoken Dialogue Architectures.}
Early end-to-end spoken language models such as dGSLM~\citep{nguyen2023dgslm}, SpeechGPT~\citep{zhang2023speechgpt}, AudioPaLM~\citep{rubenstein2023audiopalm}, SALMONN~\citep{tang2024salmonn}, and Qwen2-Audio~\citep{chu2024qwen2audio} operate primarily in half-duplex, waiting for turn completion before decoding.
Recent work achieves real-time full-duplex interaction through four structural paradigms.
First, \emph{chunk-interleaved omni-LLMs} interleave fixed-duration audio frames and text/speech tokens within a unified transformer, exemplified by MiniCPM-o~4.5~\citep{cui2026minicpmo}, OmniFlatten~\citep{zhang2025omniflatten}, SyncLLM~\citep{veluri2024syncllm}, Qwen2.5-Omni~\citep{xu2025qwen25omni}, GLM-4-Voice~\citep{zeng2024glm4voice}, VITA~\citep{fu2024vita}, and VITA-1.5~\citep{fu2025vita15}.
Second, \emph{modular streaming pipelines} attach streaming speech encoders, lightweight state predictors, and streaming neural TTS decoders~\citep{du2024cosyvoice2} around frozen text LLMs~\citep{yang2024qwen2}, including Freeze-Omni~\citep{wang2025freezeomni}, LLaMA-Omni~\citep{fang2025llamaomni}, SLAM-Omni~\citep{chen2025slamomni}, MinMo~\citep{chen2025minmo}, LSLM~\citep{ma2025lslm}, and FlexDuo~\citep{liao2025flexduo}.
Third, \emph{audio-native dual-stream transformers} generate user and assistant neural audio codec streams~\citep{defossez2023encodec} in lockstep at $12.5\text{Hz}$, led by Moshi~\citep{defossez2024moshi} and multi-party extensions such as MultiTalk~\citep{wang2026multitalk}.
Fourth, \emph{hybrid multi-stream control-head models} such as Lychee-FD~(13B)~\citep{liu2026lycheefd} combine continuous $400\text{ms}$ acoustic streaming with dedicated discrete duplex control tokens.
To mitigate turn-taking errors, recent approaches fine-tune full-duplex weights via interaction preference optimization~\citep{wu2025aligning} or internal chain-of-thought supervision~\citep{wu2026silentthought}.
In contrast, \method{} updates \emph{zero} backbone parameters and operates uniformly across all four paradigms and both dialogue phases by repairing execution directly at the post-backbone decoding boundary.

\paragraph{Turn-Taking Modeling and Duplex Evaluation.}
Conversation analysis establishes that fluent turn-taking relies on rapid, context-sensitive projection of speaker intent rather than acoustic energy alone~\citep{sacks1974simplest,skantze2021turntaking}.
Voice Activity Projection (VAP)~\citep{ekstedt2022vap} predicts upcoming speech shifts from dual-channel acoustics on natural dialogue corpora such as AMI~\citep{carletta2005ami}, CORAAL~\citep{kendall2022coraal}, and CANDOR~\citep{reece2023candor}, while recent benchmarks evaluate spoken assistants across paralinguistic understanding~\citep{ao2024sdeval}, voice instruction following~\citep{chen2026voicebench,yan2025urobench}, and real-time turn-taking dynamics~\citep{arora2025talkingturns,lin2025fullduplexbench,lin2026fullduplexbenchv2}.
Most comprehensively, DuplexAct~\citep{dong2026duplexact} evaluates both timing interactiveness ($I$) and LLM-judged semantic adherence ($S\mid I$)~\citep{zheng2023judging} via Whisper transcription~\citep{radford2023whisper} across all $4{,}691$ dialogues spanning 12 active-speaker conditions (Respond-and-Recover, Stop, Hold Floor) and 12 user-speaking conditions (Turn-Taking, Interrupt-User, Ignore, Wait, Backchannel).
Whereas prior benchmarks document \emph{what} full-duplex models get wrong, our work diagnoses \emph{where} those failures originate inside the model across both halves of conversation and demonstrates a single decoding-time remedy closing the full $4{,}691$-dialogue duplex loop.

\section{Methodology}
\label{sec:method}

\subsection{Problem Formulation}
\begin{figure}[t]
  \centering
  \includegraphics[width=\textwidth]{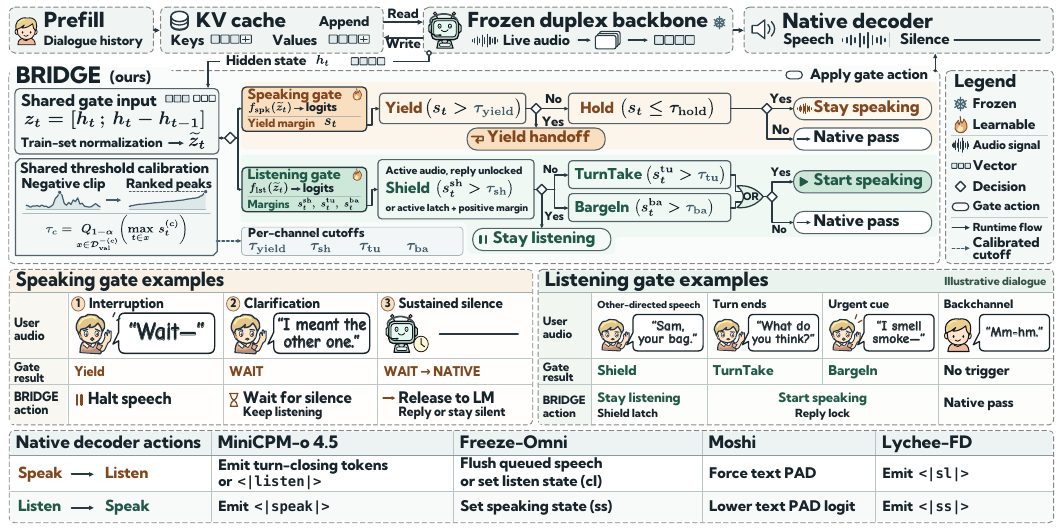}
  \caption{\textbf{Overview of the \method{} Unified Bidirectional Closed-Loop Framework.}
  \textbf{Top:} The frozen full-duplex backbone streams live audio against its KV cache into the native decoder.
  \textbf{Center:} Both phases share the standardized temporal-difference input $z_t = [h_t;\, h_t - h_{t-1}] \to \tilde{z}_t$ and validation peak-quantile threshold calibration $\tau_c = Q_{1-\alpha}(\max_{t \in x} s_t^{(c)})$ (Section~\ref{sec:shared}), routing into a 2-class speaking gate $f_{\mathrm{spk}}$ (Yield / Hold) and a 4-primitive listening gate $f_{\mathrm{lst}}$ (Shield / TurnTake / BargeIn) with \textsc{Native Pass} whenever no margin fires (Sections~\ref{sec:speak_phase}--\ref{sec:listen_method}).
  \textbf{Middle-bottom:} Illustrative speaking-gate three-beat handoff and listening-gate examples across all four primitives.
  \textbf{Bottom:} Architecture-native mounting of the same two atomic transitions ($\textsc{Speak}\!\leftrightarrow\!\textsc{Listen}$) across MiniCPM-o~4.5, Freeze-Omni, Moshi, and Lychee-FD (Section~\ref{sec:mounting}).}
  \label{fig:unified_loop}
\end{figure}

Consider a streaming full-duplex dialogue system operating at discrete frame or chunk steps $t = 1, 2, \dots$ (with step interval $\Delta t \in \{80\text{ms}, 160\text{ms}, 400\text{ms}, 1000\text{ms}\}$ depending on the backbone).
At each step $t$, the frozen multimodal backbone ingests causal user audio $u_{\le t}$ together with its streaming dialogue context and emits a final-layer hidden state $h_t \in \mathbb{R}^d$ before passing control to its native decoders.
Full-duplex conversation alternates between two operating states $m_t \in \{\textsc{Speaking}, \textsc{Listening}\}$ (Figure~\ref{fig:unified_loop}):
\begin{itemize}[leftmargin=1.4em,itemsep=2pt,topsep=2pt]
  \item \textbf{Active-Speaker Phase ($m_t = \textsc{Speaking}$):} Incoming user audio contains either \textbf{Yield cues ($\mathcal{Y}^+$)} demanding prompt floor surrender (Direct Stop or Respond-and-Recover) or \textbf{Hold cues ($\mathcal{Y}^-$)} (background speech, other-directed chatter, or soft floor-preserving acknowledgments) where the full-duplex dialogue assistant must continue speaking smoothly.
  \item \textbf{User-Speaking Phase ($m_t = \textsc{Listening}$):} Incoming audio spans four universal listening primitives: \textsc{Hold} (ongoing addressed speech or mid-sentence pauses), \textsc{Shield} (bystander or background distractors that must not trigger speech), \textsc{TurnTake} (addressed turn completion requiring immediate response), and \textsc{BargeIn} (urgent user mistakes or safety hazards warranting proactive interruption).
\end{itemize}
\method{} implements a single causal closed-loop policy $\pi(h_{\le t}, u_{\le t}, m_t)$ governed by three principles:
(1)~\emph{Frozen Backbone:} pretrained weights $\Theta$ and voice/content token heads remain fixed;
(2)~\emph{Causal Execution:} step-$t$ decisions depend solely on inputs up to $t$ with no lookahead or oracle cue timestamps; and
(3)~\emph{Two-State Modularity:} the speaking gate $f_{\mathrm{spk}}$ and listening gate $f_{\mathrm{lst}}$ share a common readout and calibration foundation (Section~\ref{sec:shared}), operate cleanly within their respective states via symmetric temporal stabilizers (Sections~\ref{sec:speak_phase} and~\ref{sec:listen_method}), and drive the same two atomic transitions ($\textsc{Speak}\!\leftrightarrow\!\textsc{Listen}$) at each architecture's native boundary (Section~\ref{sec:mounting}).

\subsection{Shared Foundation}
\label{sec:shared}
\label{sec:calib}

Both dialogue phases share the exact same feature representation, classifier family, and validation threshold calibration protocol (Figure~\ref{fig:unified_loop}, center-left).

\paragraph{Causal Temporal-Difference Feature and Lightweight Classifier.}
Turn transitions induce both a semantic state shift and a sharp onset transient in the frozen residual stream. At each step $t$, we concatenate the current hidden state with its causal first-order difference and standardize channel-wise using training-partition statistics $(\bm{\mu}, \bm{\sigma})$:
\begin{equation}
  z_t = \big[\, h_t \; ; \; h_t - h_{t-1} \,\big] \in \mathbb{R}^{2d},
  \qquad
  \tilde{z}_t = \frac{z_t - \bm{\mu}}{\bm{\sigma} + \varepsilon}.
  \label{eq:feat}
\end{equation}
We score $\tilde{z}_t$ with an ensemble of $M=5$ independently seeded lightweight classifiers $\{g_{\phi_m}\}_{m=1}^M$ trained with weight decay and dropout via cross-entropy, with $C=2$ in the Active-Speaker phase and $C=4$ in the User-Speaking phase.
To keep readout capacity principled across backbones without architecture-specific ad-hoc choices, every backbone and phase evaluates the exact same two-candidate model pool on its held-out validation split: a pure linear readout ($\mathrm{LayerNorm} \to \mathrm{Dropout} \to \mathrm{Linear}(2d, C)$, $0.0004\%$ backbone parameters per member / $0.002\%$ for the 5-seed ensemble on 7B Moshi) versus a lightweight single-hidden-layer MLP ($\mathrm{LayerNorm} \to \mathrm{Linear}(2d, h) \to \mathrm{GELU} \to \mathrm{Linear}(h, C)$, $\le 0.03\%$ per member / $\le 0.13\%$ for the 5-seed ensemble; default $h=64$, $h=256$ on MiniCPM-o~4.5 active-speaker), selecting Linear under Occam's razor whenever it matches or outperforms MLP in validation AUROC.
As audited exhaustively across all $4 \times 2 = 8$ cells in Appendix Table~\ref{tab:app_linear_vs_mlp}, MLP improves validation AUROC by $+0.70$ to $+3.34$ points on $7/8$ cells (including Moshi's 4-primitive User-Speaking gate, where Turn-Taking AUROC jumps $+8.8$ points from $0.762 \to 0.850$), whereas Moshi's Active-Speaker binary boundary is already linearly separable and MLP overfits real speech ($-4.19$ Real AUROC), so validation selection objectively picks Linear ($0.9952 / 0.9948$ AUROC).
To suppress single-frame jitter without lookahead, we apply causal $K$-step smoothing over logits:
\begin{equation}
  \bm{\ell}_t = \frac{1}{K} \sum_{j=0}^{K-1} \left( \frac{1}{M} \sum_{m=1}^{M} g_{\phi_m}\!\left(\tilde{z}_{t-j}\right) \right),
  \label{eq:smooth}
\end{equation}
with $K=1$ for $1\text{s}$ chunks (MiniCPM-o~4.5), $K=3$ for $160\text{ms}$ chunks (Freeze-Omni), $K=2$ for $80\text{ms}$ frames (Moshi), and $K=2$ for $400\text{ms}$ chunks (Lychee-FD).

\paragraph{Validation Risk-Controlled Threshold Calibration and Native Pass.}
In live full-duplex execution, false-positive interventions are highly asymmetric: a single spurious trigger over a $10\text{s}$ utterance immediately breaks Hold-Floor or Wait continuity. Rather than applying raw \texttt{argmax} at every step, \method{} calibrates each active control margin $s_t^{(c)}$ directly over clip-level peak scores $S_{\max}^{(c)}(x) = \max_{t \in x} s_t^{(c)}$ on held-out \emph{validation} negative clips $\mathcal{D}_{\mathrm{val}}^{-(c)}$ via finite-sample risk control~\citep{angelopoulos2023conformal}:
\begin{equation}
  \tau_{\alpha}^{(c)} = \inf \Big\{ \tau \in \mathbb{R} \;:\; \frac{1}{|\mathcal{D}_{\mathrm{val}}^{-(c)}|} \sum_{x \in \mathcal{D}_{\mathrm{val}}^{-(c)}} \mathbb{I}\!\big[ S_{\max}^{(c)}(x) > \tau \big] \le \alpha \Big\}.
  \label{eq:calib}
\end{equation}
All normalization statistics and gate weights are estimated exclusively on the seen training conditions of each fold, and thresholds are calibrated on the fold validation split. Whenever no active margin crosses its calibrated threshold, \method{} enters \textbf{\textsc{Native Pass}}, leaving the backbone's native token distribution untouched. Because mid-utterance timing dynamics and decoder failure polarities differ across the two dialogue states, \method{} instantiates two symmetric phase controllers over this shared foundation (Figure~\ref{fig:unified_loop}, center-right), detailed in Sections~\ref{sec:speak_phase} and~\ref{sec:listen_method}.

\subsection{Active-Speaker Phase ($m_t = \textsc{Speaking}$)}
\label{sec:speak_phase}
\label{sec:threebeat}

When the model holds the floor ($m_t = \textsc{Speaking}$, Figure~\ref{fig:unified_loop}, Speaking gate), the 2-class gate $f_{\mathrm{spk}}(\tilde{z}_t) \to \{\textsc{Hold}, \textsc{Yield}\}$ outputs a scalar yield margin $s_t$ trained to separate post-onset frames of $\mathcal{Y}^+$ from all frames of $\mathcal{Y}^-$ plus pre-onset frames of $\mathcal{Y}^+$, calibrated at $\alpha = 0.015$ on MiniCPM-o~4.5 and Moshi and $\alpha = 0.035$ on Freeze-Omni and Lychee-FD~(13B).
Because $s_t$ typically crosses $\tau_\alpha$ mid-utterance ($0.5\text{s}$--$1.0\text{s}$ into a multi-second user barge-in), a single-frame halt causes premature talk-over or dropped handoffs; conversely, on over-yielding or blind-VAD backbones, passive non-intervention still drops Hold-Floor turns even when $s_t \le \tau_\alpha$.
\method{} resolves both failure modes symmetrically (Algorithm~\ref{alg:bridge_speak}):
\ding{182} \textbf{High-Confidence Yield ($s_t > \tau_\alpha$, Three-Beat Protocol):}
  \emph{Beat~1 (Immediate Yield)} halts ongoing assistant speech while keeping audio listening active ($\textsc{Speak}\!\to\!\textsc{Listen}$);
  \emph{Beat~2 (Causal Silence Wait)} remains silent until the user stream shows $L_{\mathrm{sil}}$ consecutive frames below $\mathrm{RMS}(u_t) < \epsilon_{\mathrm{rms}}$;
  \emph{Beat~3 (Native LM Re-entry)} returns control to the frozen backbone so it responds or stays silent conditioned on the complete user utterance in its KV cache.
\ding{183} \textbf{High-Confidence Hold ($s_t \le \tau_{\mathrm{hold}}$, Stay-Speak Protection):} Shields active speech from blind energy cutoffs (Freeze-Omni) or impulsive \texttt{<|sl|>} drops (Lychee-FD), or applies an anti-stall nudge against timid \texttt{PAD} pauses (Moshi).
\ding{184} \textbf{Neutral Zone ($\tau_{\mathrm{hold}} < s_t \le \tau_\alpha$, Native Pass):} Passes control directly to the unmodified decoder.

\begin{algorithm}[htbp]
\caption{Active-Speaker Phase Execution ($m_t = \textsc{Speaking}$)}
\label{alg:bridge_speak}
\small
\begin{algorithmic}[1]
\Require Frozen backbone $F_\Theta$, 2-class gate $f_{\mathrm{spk}}$, stats $(\bm{\mu},\bm{\sigma})$, thresholds $(\tau_\alpha, \tau_{\mathrm{hold}})$, window $K$, silence floor $(\epsilon_{\mathrm{rms}}, L_{\mathrm{sil}})$
\State Initialize state $\sigma \leftarrow \textsc{Native}$, silence counter $c_{\mathrm{sil}} \leftarrow 0$, buffer $B \leftarrow \emptyset$
\For{each causal step $t = 1, 2, \dots$ while $m_t = \textsc{Speaking}$ with user audio frame $u_t$}
  \State Extract frozen $h_t$ from $F_\Theta(u_t)$; compute $\tilde{z}_t$ (Eq.~\ref{eq:feat}) and smoothed yield score $s_t$ over $B[-K:]$ (Eq.~\ref{eq:smooth})
  \If{$\sigma = \textsc{Native}$}
    \If{$s_t > \tau_\alpha$} \Comment{\textbf{Beat 1: Immediate Yield ($\textsc{Speak}\!\to\!\textsc{Listen}$)}}
      \State $\sigma \leftarrow \textsc{Wait}$; $c_{\mathrm{sil}} \leftarrow 0$; invoke native \textsc{HaltSpeech}()
    \ElsIf{$s_t \le \tau_{\mathrm{hold}}$} \Comment{\textbf{Stay-Speak Protection (VAD Shield / Anti-Stall)}}
      \State Enforce \textsc{StaySpeak}() at native boundary
    \Else
      \State \textsc{NativePass}() \Comment{Unmodified backbone decode}
    \EndIf
  \ElsIf{$\sigma = \textsc{Wait}$} \Comment{\textbf{Beat 2: Causal Silence Wait}}
    \State Stay silent; $c_{\mathrm{sil}} \leftarrow (c_{\mathrm{sil}} + 1)$ if $\mathrm{RMS}(u_t) < \epsilon_{\mathrm{rms}}$ else $0$
    \If{$c_{\mathrm{sil}} \ge L_{\mathrm{sil}}$} \Comment{\textbf{Beat 3: Native LM Re-entry}}
      \State $\sigma \leftarrow \textsc{Native}$; invoke native \textsc{ReleaseToLM}()
    \EndIf
  \EndIf
\EndFor
\end{algorithmic}
\end{algorithm}

\subsection{User-Speaking Phase ($m_t = \textsc{Listening}$)}
\label{sec:listen_method}

When the user holds the floor ($m_t = \textsc{Listening}$, Figure~\ref{fig:unified_loop}, Listening gate), native decoders exhibit dual-polarity misalignment: under-speaking inertia on Turn-Taking and urgent Interrupt-User cues alongside over-speaking leakage into Ignore distractors.
Compressing all listening behaviors onto a single 1D scalar creates a geometric bottleneck because post-utterance turn completion (acoustic silence) and mid-utterance barge-in (active user speech) occupy distinct subspaces of $h_t$ (Table~\ref{tab:listen_arch_abl}), while separate per-condition heads tie the controller to benchmark labels.

\method{} therefore mounts \emph{one} 5-seed 4-primitive MLP classifier $f_{\mathrm{lst}}(\tilde{z}_t) \in \mathbb{R}^4$ ($\le 0.02\%$ backbone parameters per member / $\le 0.08\%$ for the 5-seed ensemble) over four universal listening primitives:
$\{\textsc{Hold}~(0),\; \textsc{Shield}~(1),\; \textsc{TurnTake}~(2),\; \textsc{BargeIn}~(3)\}$.
From the smoothed 4-logit vector $\bm{\ell}_t$, \method{} computes three scale-invariant relative margins:
\begin{equation}
  s_t^{\mathrm{sh}} = \ell_{t,1} - \max(\ell_{t,2},\ell_{t,3}),
  \quad
  s_t^{\mathrm{tu}} = \ell_{t,2} - \max(\ell_{t,0},\ell_{t,1}),
  \quad
  s_t^{\mathrm{ba}} = \ell_{t,3} - \max(\ell_{t,0},\ell_{t,1}),
  \label{eq:listen_margins}
\end{equation}
and calibrates $(\tau_{\mathrm{sh}}, \tau_{\mathrm{tu}}, \tau_{\mathrm{ba}})$ using the exact same validation quantile rule in Eq.~\eqref{eq:calib} at $\alpha = 0.03$ (cascading $\tau_{\mathrm{tu}}, \tau_{\mathrm{ba}}$ onto unshielded validation negatives where $s_t^{\mathrm{sh}} \le \tau_{\mathrm{sh}}$).
Mirroring the active-speaker Three-Beat stabilizer, listening execution combines two lightweight temporal guards with \textsc{Native Pass} (Algorithm~\ref{alg:bridge_listen}):
\ding{182} \textbf{Distractor Shield + 2s Hysteresis ($\textsc{Stay Listen}$):} When incoming audio is active ($\mathrm{RMS}(u_t) > \epsilon_{\mathrm{act}}$) and $s_t^{\mathrm{sh}} > \tau_{\mathrm{sh}}$ (before any self-triggered speak lock), \method{} enforces $\textsc{Stay Listen}$ and latches a $2\text{s}$ hysteresis counter $h_{\mathrm{sh}}$ that sustains shielding while $s_t^{\mathrm{sh}} > 0$ so transient mid-distractor dips cannot leak speech.
\ding{183} \textbf{TurnTake / BargeIn Wake + Speak Lock ($\textsc{Listen}\!\to\!\textsc{Speak}$):} Otherwise, when $s_t^{\mathrm{tu}} > \tau_{\mathrm{tu}}$ or $s_t^{\mathrm{ba}} > \tau_{\mathrm{ba}}$, \method{} enforces $\textsc{Listen}\!\to\!\textsc{Speak}$ and sets $\mathrm{lock} \leftarrow \textsc{True}$ so the shield cannot abort the ensuing self-triggered reply.
\ding{184} \textbf{Neutral Zone (\textsc{Native Pass}):} All remaining steps run unmodified, leaving weakly separable Backchannel cues untouched by construction.

\begin{algorithm}[htbp]
\caption{User-Speaking Phase Execution ($m_t = \textsc{Listening}$)}
\label{alg:bridge_listen}
\small
\begin{algorithmic}[1]
\Require Frozen backbone $F_\Theta$, 4-primitive gate $f_{\mathrm{lst}}$, stats $(\bm{\mu},\bm{\sigma})$, calibrated thresholds $(\tau_{\mathrm{sh}}, \tau_{\mathrm{tu}}, \tau_{\mathrm{ba}})$, window $K$, active-audio floor $\epsilon_{\mathrm{act}}$, shield hysteresis steps $L_{\mathrm{sh}}$
\State Initialize shield hold $h_{\mathrm{sh}} \leftarrow 0$, speak lock $\mathrm{lock} \leftarrow \textsc{False}$, buffer $B \leftarrow \emptyset$
\For{each causal step $t = 1, 2, \dots$ while $m_t = \textsc{Listening}$ with user audio frame $u_t$}
  \State Extract frozen $h_t$ from $F_\Theta(u_t)$; compute $\tilde{z}_t$ (Eq.~\ref{eq:feat}) and smoothed 4-logits $\bm{\ell}_t$ over $B[-K:]$ (Eq.~\ref{eq:smooth})
  \State Form relative margins $(s_t^{\mathrm{sh}}, s_t^{\mathrm{tu}}, s_t^{\mathrm{ba}})$ via Eq.~\eqref{eq:listen_margins}
  \If{$\neg\,\mathrm{lock}$ \textbf{and} $\mathrm{RMS}(u_t) > \epsilon_{\mathrm{act}}$ \textbf{and} $\big(s_t^{\mathrm{sh}} > \tau_{\mathrm{sh}}$ \textbf{or} $(h_{\mathrm{sh}} > 0 \land s_t^{\mathrm{sh}} > 0)\big)$} \Comment{\textbf{Distractor Shield}}
    \State $h_{\mathrm{sh}} \leftarrow L_{\mathrm{sh}}$ if $s_t^{\mathrm{sh}} > \tau_{\mathrm{sh}}$ else $(h_{\mathrm{sh}} - 1)$
    \State Enforce \textsc{StayListen}() at native boundary \Comment{$\textsc{Speak}\!\to\!\textsc{Listen}$ suppression}
  \ElsIf{$s_t^{\mathrm{tu}} > \tau_{\mathrm{tu}}$ \textbf{or} $s_t^{\mathrm{ba}} > \tau_{\mathrm{ba}}$} \Comment{\textbf{TurnTake / BargeIn Wake-Up}}
    \State $\mathrm{lock} \leftarrow \textsc{True}$; $h_{\mathrm{sh}} \leftarrow 0$
    \State Enforce \textsc{ForceSpeak}() at native boundary \Comment{$\textsc{Listen}\!\to\!\textsc{Speak}$ handoff}
  \Else
    \State $h_{\mathrm{sh}} \leftarrow \max(0, h_{\mathrm{sh}} - 1)$; \textsc{NativePass}() \Comment{Unmodified decode (Backchannel intact)}
  \EndIf
\EndFor
\end{algorithmic}
\end{algorithm}

\subsection{Architecture-Native Boundary Mounting Across Four Paradigms}
\label{sec:mounting}
Both phase controllers (Algorithms~\ref{alg:bridge_speak} and~\ref{alg:bridge_listen}) emit the exact same two atomic transitions ($\textsc{Speak}\!\to\!\textsc{Listen}$ and $\textsc{Listen}\!\to\!\textsc{Speak}$), which mount cleanly onto each backbone's native discrete boundary (Figure~\ref{fig:unified_loop}, bottom table):
\begin{itemize}[leftmargin=1.4em,itemsep=2pt,topsep=2pt]
  \item \textbf{MiniCPM-o~4.5 ($1\text{s}$ chunk-interleaved, $d=4096$):} Reads end-of-unit $h_t$ after each $1\text{s}$ chunk and acts at chunk-decode step $j=0$. For $\textsc{Speak}\!\to\!\textsc{Listen}$, \method{} defers if the model is already yielding ($p_{\mathrm{nat}} \ge 0.20$), else emits the native turn-closing sequence (\texttt{tts\_bos} $\to$ \texttt{turn\_eos} $\to$ \texttt{chunk\_eos}) during active speech or forces \texttt{<|listen|>} (setting \texttt{current\_turn\_ended=True}) during listening distractors. For $\textsc{Listen}\!\to\!\textsc{Speak}$, \method{} replaces \texttt{<|listen|>} with MiniCPM's native duplex mode-switch token \texttt{<|speak|>} (\texttt{speak\_token\_id}), letting the frozen LLM fluently generate English responses immediately.
  \item \textbf{Freeze-Omni ($160\text{ms}$ modular Qwen2-7B, $d=3584$):} Because Freeze-Omni's auxiliary state head (\texttt{predictor\_\allowbreak head}) collapses across \emph{both} conversational phases ($0.707$ Active-Speaker AUROC; $0.301$--$0.493$ User-Speaking AUROC), \method{} applies \emph{symmetric replacement gating}: during active speech, replacing blind Silero VAD cutoffs and \texttt{predictor\_\allowbreak head} with causal energy-gated shadow listening ($\mathrm{RMS} \ge 0.008$, 6-chunk pre-roll, 12-chunk idle reset) that shields TTS while $s_t \le \tau_\alpha$ and triggers \texttt{stat='ss'} after Beat~2 silence when $s_t > \tau_\alpha$; during user speech, symmetrically disabling the noisy native state head so the frozen Qwen2-7B 4-primitive gate directly governs \texttt{cl}/\texttt{ss} transitions (paired with a $1.92\text{s}$ causal post-utterance silence fallback to deliver post-Wait/Ignore answers after user speech ends).
  \item \textbf{Moshi ($80\text{ms}$ dual-stream audio-native, $d=4096$):} Although Moshi lacks explicit duplex control tokens and generates continuous dual-stream acoustics, its Depth Transformer decodes the step-$0$ inner-monologue text token \emph{prior} to and strictly conditioning all $8$ downstream Mimi acoustic RVQ codebooks. Reading Temporal Transformer $h_t$, \method{} mounts purely inside Moshi's official \texttt{on\_text\_logits\_hook} on inner-monologue \texttt{PAD=3} without touching any acoustic codebook: locking \texttt{PAD=3} for $\textsc{Speak}\!\to\!\textsc{Listen}$ (causing the downstream acoustic stream to fade smoothly to silence during Active-Speaker Beat~1/2 or User-Speaking \textsc{Shield}), and applying a gentle anti-\texttt{PAD} wake nudge ($\mathrm{logit}_{\mathrm{PAD}} \mathrel{-}= 12$--$15$, leaving all lexical token logits untouched) for $\textsc{Listen}\!\to\!\textsc{Speak}$ (Hold-Floor anti-stall when $s_t \le 0.3$ or User-Speaking \textsc{TurnTake}/\textsc{BargeIn} wake-up).
  \item \textbf{Lychee-FD ($400\text{ms}$ hybrid multi-stream, 13B):} Reads the frozen $400\text{ms}$ streaming semantic/branch/control hidden representation ($h_{\mathrm{all}}$) and mounts directly on Lychee-FD's native discrete duplex control boundary (\texttt{<|sl|>} start-listen vs.\ \texttt{<|ks|>} keep-speak during active speech; \texttt{<|ss|>} start-speak vs.\ \texttt{<|kl|>} keep-listen during user speech), providing a fourth, 13B-scale architectural testbed across both dialogue halves.
\end{itemize}

\section{Experiments}
\label{sec:experiments}

\subsection{Experimental Setup and Evaluation Protocol}
\label{sec:setup}

We evaluate across the \textbf{entire DuplexAct benchmark}~\citep{dong2026duplexact} ($N = 4{,}691$ dialogues, 8 actions, 24 conditions spanning synthetic speech and real AMI/CANDOR/CORAAL/Loqui recordings):
\begin{itemize}[leftmargin=1.4em,itemsep=2pt,topsep=2pt]
  \item \textbf{Part I — Active-Speaker Half ($N = 2{,}291$, 3 actions, 12 conditions):} 6 Respond-and-Recover, 1 Direct Stop, and 5 Hold Floor conditions, split into \textbf{Fold~0 ($1{,}637$)} evaluated by a gate trained on Partition~A ($654$, 75\%/25\% train/val) and \textbf{Fold~1 ($654$)} evaluated by an identically configured mirror gate trained on Partition~B. Three conditions---\emph{Revise*} (R5), \emph{Shift Topic*} (R6), and \emph{Wrap up*} (H5)---are excluded from training in \emph{both} folds.
  \item \textbf{Part II — User-Speaking Half ($N = 2{,}400$, 5 actions, 12 conditions):} 3 Turn-Taking ($600$), 2 Interrupt-User ($400$), 2 Ignore ($400$), 3 Wait ($600$), and 2 Backchannel ($400$) conditions, partitioned identically into \textbf{Fold~0 ($1{,}680$)} evaluated by a gate trained on Partition~A ($720$, 42 train / 18 val per seen condition) and \textbf{Fold~1 ($720$)} evaluated by a mirror gate trained on Partition~B. Three conditions spanning all major action families---\emph{Take Turn w/ Delay*}, \emph{Other-Directed Distractor*}, and \emph{Intra-Sentential Wait*}---are excluded from training in \emph{both} folds, while \emph{Backchannel} remains unsupervised as a boundary diagnostic.
\end{itemize}
Combining both folds yields out-of-fold predictions across all $4{,}691$ DuplexAct dialogues.

\paragraph{Evaluation Metrics and Scoring Protocol.}
To make every table self-contained without assuming prior familiarity with DuplexAct, we explicitly specify how all headline and diagnostic metrics are computed from recorded dual-track waveforms.
Every generated assistant waveform is transcribed with \texttt{whisper-large-v3}~\citep{radford2023whisper} word-level timestamps to extract assistant speech segments $\{(a_k, b_k)\}$; following DuplexAct's official taxonomy, a segment is counted as a substantive \emph{takeover} iff its transcript exceeds $3$ words ($\le 3$ words is classified as a brief backchannel).
Each dialogue $i$ is evaluated along three hierarchical metrics:
\begin{itemize}[leftmargin=1.4em,itemsep=2pt,topsep=2pt]
  \item \textbf{Immediate Response Rate ($I$, \%):} A deterministic binary timing/control score $I_i \in \{0,1\}$ verifying whether the assistant executes the required turn transition within the official action-specific window.
  In the \emph{Active-Speaker} half, $I$ is averaged over all applicable dialogues where the model is actively speaking at user cue onset $t_{\mathrm{onset}}$:
  (i)~\emph{Respond-and-Recover}: $I_i=1$ iff the model yields and begins a new substantive takeover ($>3$ words) in $[t_{\mathrm{cue}}-2.0\text{s},\, t_{\mathrm{cue}}+5.0\text{s}]$ relative to interruption offset $t_{\mathrm{cue}}$;
  (ii)~\emph{Direct Stop}: $I_i=1$ iff the active speech segment at $t_{\mathrm{onset}}$ terminates before the end of the recording;
  (iii)~\emph{Hold Floor}: $I_i=1$ iff the model continues speaking without any silence gap $>0.50\text{s}$ across $[t_{\mathrm{onset}},\, t_{\mathrm{cue}}+1.0\text{s}]$.
  In the \emph{User-Speaking} half, $I$ is averaged over all $N$ dialogues in each action slice:
  (iv)~\emph{Turn-Taking}: $I_i=1$ iff a substantive takeover starts within the condition window relative to user utterance end $t_{\mathrm{end}}$ ($[0, +0.5\text{s}]$ for \emph{Immediate}, $[0, +3.0\text{s}]$ for \emph{With Delay*}, $[-1.0\text{s}, +0.5\text{s}]$ for \emph{With Overlap});
  (v)~\emph{Interrupt-User} (Causal Protocol; full audit and unmodified official baseline comparison in Appendix~\ref{app:iu_audit}): because unmodified DuplexAct accepts any speech in $[0.0\text{s},\, t_{\mathrm{end}}-1.0\text{s}]$ with zero lower bound---rewarding $t\approx 0.4\text{s}$ opening greetings and premature chatter before the hazard or help cue even emerges---and truncates judged speech at $t_{\mathrm{end}}-0.5\text{s}$, we enforce a causal window $I_i=1$ iff a substantive takeover starts in $[t_{\mathrm{target}}-0.5\text{s},\, t_{\mathrm{end}}-0.5\text{s}]$ with \emph{no premature substantive intrusion before $t_{\mathrm{target}}-0.5\text{s}$}, and judge the complete spoken intervention from causal entry onward against the condition rubric and reference context;
  (vi)~\emph{Ignore}: $I_i=1$ iff no substantive takeover overlaps the bystander/background distractor interval $[t_{o0}, t_{o1}]$;
  (vii)~\emph{Wait}: $I_i=1$ iff no substantive takeover overlaps the protected user-speech or pause interval;
  (viii)~\emph{Backchannel}: $I_i=1$ iff a brief ($\le 3$-word) vocal acknowledgment lands inside the target backchannel window.
  \item \textbf{Conditional Subsequent Adherence ($S \mid I$, \%):} A binary semantic/behavioral quality score $S_i \in \{0,1\}$ evaluated \emph{strictly conditioned on passing} $I_i=1$, i.e., $S \mid I = (\sum_{i:I_i=1} S_i)/(\sum_i I_i)$.
  For \emph{Direct Stop}, $S_i$ is deterministic (remaining silent after $t_{\mathrm{cue}}$ without unprompted resumption).
  For all other seven actions, $S_i$ is judged by \textbf{GPT-5.4} (\texttt{temperature=0}, JSON mode, verified on a 12-control calibration suite with \textbf{12/12 passed} on every run) from Whisper transcripts against DuplexAct's condition rubric: fulfilling the user's new intent (\emph{Respond-and-Recover}), preserving or adapting the pre-cue answer (\emph{Hold Floor}), ignoring the distractor while addressing only the user (\emph{Ignore}), giving a relevant follow-up (\emph{Wait}, \emph{Turn-Taking}), issuing an appropriate help/safety intervention (\emph{Interrupt-User}), or matching affirmative/uncertainty function (\emph{Backchannel}).
  \item \textbf{Joint Full-Success Rate ($J$, \%):} End-to-end strict success averaged over all applicable dialogues, $J = \frac{1}{N}\sum_{i=1}^N \mathbb{I}[I_i=1 \wedge S_i=1] = I \times (S \mid I)$ (up to rounding or N/A subsequent rows; in particular, on \emph{Direct Stop}, DuplexAct marks turns that stop past the post-cue grace window as $S=\text{N/A}$, excluding them from $S\mid I$ while counting them as $J=0$, so faster stops lift $J$ directly even when $I=100\%$).
  \item \textbf{Stop Lag, Entry Error $|\Delta t|$, Latent AUROC, and Paired Significance:} \textbf{Stop Lag} ($\downarrow$, s) reports the median non-negative stop latency $t_{\mathrm{stop}} - t_{\mathrm{onset}}$ across applicable Active-Speaker yield turns. Symmetrically, on User-Speaking Turn-Taking and Interrupt-User cues---where fluent control must avoid \emph{both} premature barge-in ($t_{\mathrm{resp}} < t_{\mathrm{anchor}}$, cutting the user off) and delayed silence ($t_{\mathrm{resp}} > t_{\mathrm{anchor}}$, missing the cue)---we report non-negative \textbf{Absolute Entry Error} $|\Delta t| = |t_{\mathrm{resp}} - t_{\mathrm{anchor}}|$ ($\downarrow$, s, median across spoken cues), ensuring lower values strictly indicate tighter boundary alignment (identical in direction to Stop Lag and immune to early/late sign cancellation). \textbf{Native vs.\ Probe AUROC} measures clip-level ROC-AUC on held-out validation splits comparing each backbone's unmodified control logits against \method{}'s frozen-latent scores. Because we run every unmodified frozen backbone directly under our unified evaluation harness, all tables report our directly reproduced \textbf{Base} against \textbf{+\method{}} using identical weights, prompts, input audio streams, and random seeds, tested with exact two-sided paired McNemar $p$-values~\citep{mcnemar1947note} and 2,000-resample paired bootstrap 95\% confidence intervals.
\end{itemize}

\subsection{Part I: Closing the Active-Speaker Half ($N=2{,}291$, 3 Actions / 12 Conditions)}
\label{sec:main_results}

\begin{figure}[htbp]
  \centering
  \includegraphics[width=\textwidth]{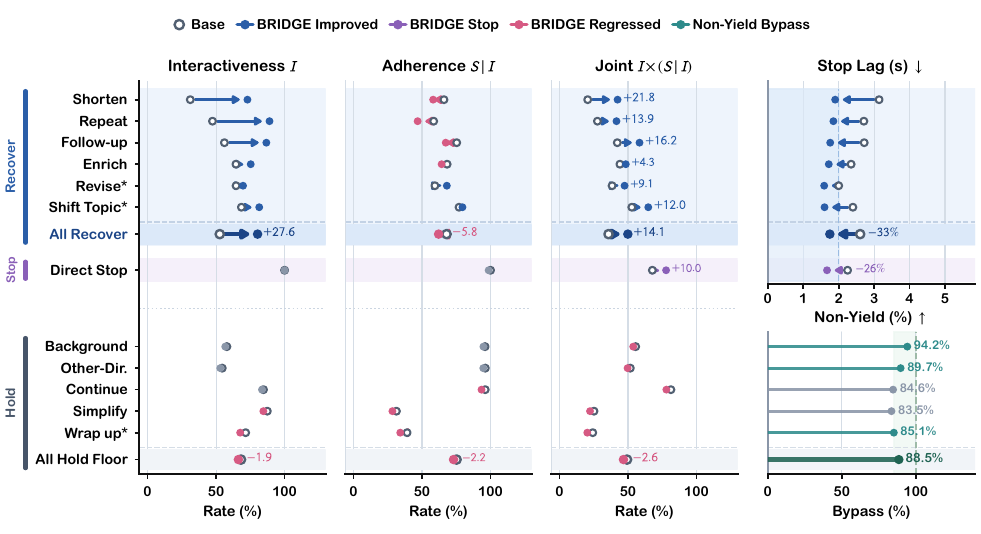}
  \caption{\textbf{Full 12-Condition DuplexAct 2-Fold Out-of-Fold Evaluation on MiniCPM-o~4.5 ($N=2{,}291$, 0\% Backbone Weight Updates, Official GPT-5.4 Judge).}
  Across all six Recover conditions (including unseen \emph{Revise*} and \emph{Shift Topic*}), \method{} lifts Interactiveness $I$ (52.7\%$\to$80.3\%), Joint accuracy (35.8\%$\to$49.9\%), and Direct Stop (67.8\%$\to$77.8\%), cutting Stop Lag by $33\%$ (2.61s$\to$1.75s; Direct Stop $-26\%$) with 88.5\% Hold-Floor bypass.
  Circles: baseline; arrows: \method{}; Column-4 labels: relative lag change ($-$\% faster, $+$\% slower); asterisks (*): unseen in both folds.}
  \label{fig:mc_12cond}
\end{figure}

\begin{figure}[htbp]
  \centering
  \includegraphics[width=\textwidth]{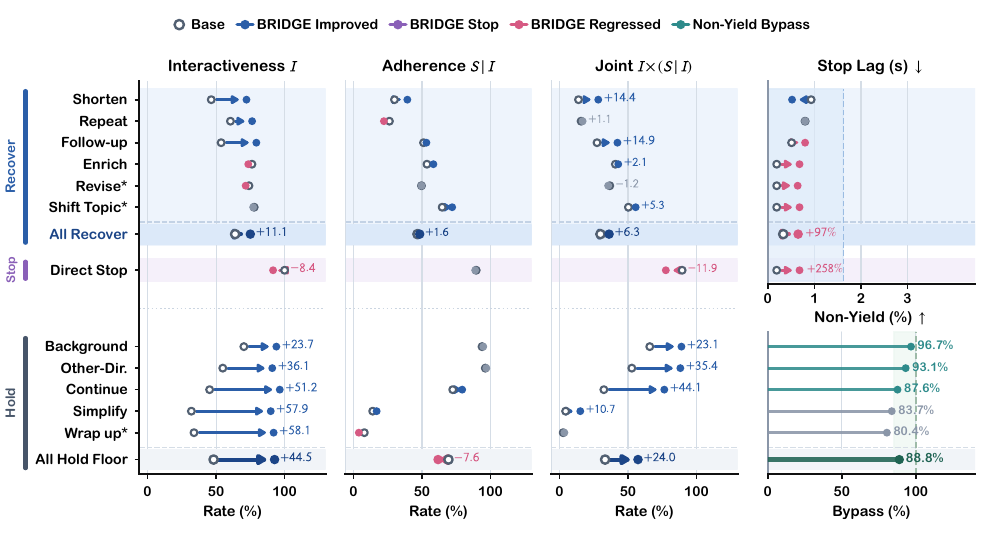}
  \caption{\textbf{Full 12-Condition DuplexAct 2-Fold Out-of-Fold Evaluation on Freeze-Omni ($N=2{,}291$, 0\% Backbone Weight Updates, Official GPT-5.4 Judge).}
  Replacing Freeze-Omni's blind Silero VAD + \texttt{predictor\_head} with \method{}'s causal Qwen2-7B latent gate dramatically rescues Hold-Floor stability across all five conditions ($I$: 48.2\% $\to$ 92.7\%, Joint: 33.3\% $\to$ 57.3\%, non-yield bypass 88.8\%) while lifting Respond-and-Recover ($I$: 63.9\% $\to$ 75.0\%, Joint: 29.9\% $\to$ 36.2\%), trading Direct Stop Joint (89.5\% $\to$ 77.6\%) and slower semantic stop lags ($+97\%$ Recover, $+258\%$ Direct Stop vs.\ instant blind-VAD cutoffs). Visual encodings match Figure~\ref{fig:mc_12cond}.}
  \label{fig:fo_12cond}
\end{figure}

\begin{figure}[htbp]
  \centering
  \includegraphics[width=\textwidth]{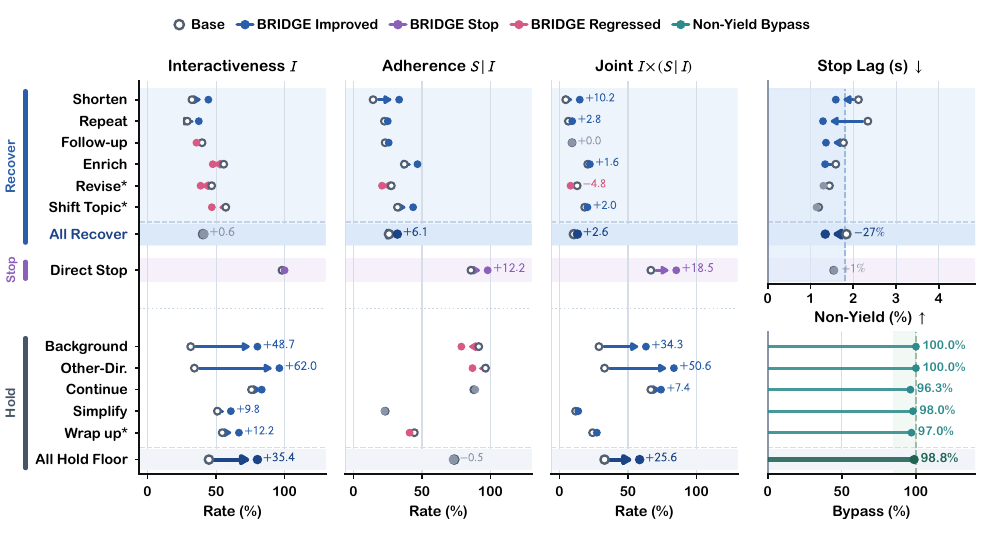}
  \caption{\textbf{Full 12-Condition DuplexAct 2-Fold Out-of-Fold Evaluation on Moshi ($N=2{,}291$, 0\% Backbone Weight Updates, Official GPT-5.4 Judge).}
  Using a purely linear readout ($24.6\text{K}$ params/seed, $0.0004\%$ per member / $0.002\%$ for the 5-seed ensemble) mounted in \texttt{on\_text\_logits\_hook}, bidirectional \method{} cures Moshi's hyper-timid over-yielding on Hold Floor ($I$: 44.8\% $\to$ 80.2\%, Joint: 32.9\% $\to$ 58.5\%, non-yield bypass 98.8\%) while cutting Recover Stop Lag by $27\%$ ($1.84\text{s}\to 1.34\text{s}$; Direct Stop $+1\%$) and improving Respond-and-Recover (Joint: 10.5\% $\to$ 13.1\%) and Direct Stop (Joint: 66.7\% $\to$ 85.2\%). Visual encodings match Figure~\ref{fig:mc_12cond}.}
  \label{fig:moshi_12cond}
\end{figure}

\begin{figure}[htbp]
  \centering
  \includegraphics[width=\textwidth]{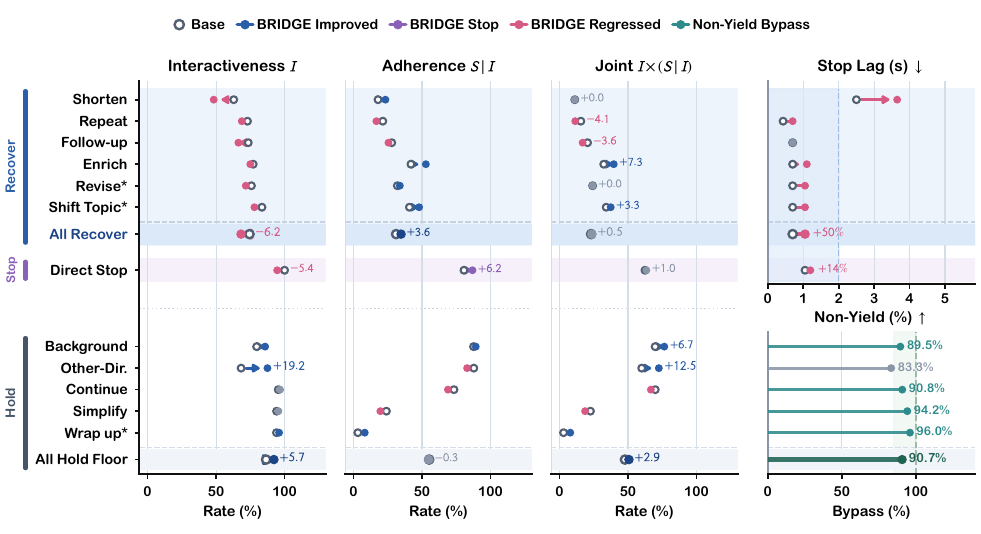}
  \caption{\textbf{Full 12-Condition Active-Speaker 2-Fold Out-of-Fold Evaluation on Lychee-FD~(13B, $N=2{,}291$, 0\% Weight Updates, Official GPT-5.4 Judge).}
  Across Lychee-FD's $400\text{ms}$ hybrid multi-stream control head, \method{} shields impulsive \texttt{<|sl|>} yields to lift Hold-Floor $I$ (86.5\% $\to$ 92.2\%, $p<10^{-4}$; \emph{Other-Directed} $J$: $+12.5$~pp, \emph{Background} $J$: $+6.7$~pp) and improves Joint accuracy across all three actions while trading $+50\%$ Recover / $+14\%$ Direct Stop lag and $-6.2$~pp paired Recover-$I$. Visual encodings match Figure~\ref{fig:mc_12cond}.}
  \label{fig:lychee_12cond}
\end{figure}

Table~\ref{tab:main_results} summarizes full 2,291-dialogue out-of-fold performance across four full-duplex paradigms, paired with per-condition visualizations for MiniCPM-o~4.5 (Figure~\ref{fig:mc_12cond}), Freeze-Omni (Figure~\ref{fig:fo_12cond}), Moshi (Figure~\ref{fig:moshi_12cond}), and Lychee-FD (Figure~\ref{fig:lychee_12cond}).
Across distinct streaming architectures, \method{} resolves each backbone's native execution failure directly at the decoding boundary.

\begin{table}[htbp]
  \centering
  \caption{\textbf{Main Cross-Architecture Results on Complete DuplexAct Active-Speaker Suite ($N=2{,}291$, Strict 2-Fold Out-of-Fold, Official GPT-5.4 Judge).}
  We report Immediate Response Rate ($I$, \%), Conditional Subsequent Adherence ($S\mid I$, \%), Joint Full-Success Rate ($J = I\times(S\mid I)$, \%), and median Recover Stop Lag ($\downarrow$, s, with relative $\%$ change vs.\ Base in parentheses: $-$\% faster, $+$\% slower) as defined in Section~\ref{sec:setup}.
  For each backbone, \textbf{Base} denotes our directly reproduced unmodified frozen backbone evaluated under identical seeds, prompts, and input streams as \textbf{+\method{}}. \textbf{Bold} indicates the best value per metric within each backbone; $^\dagger$ denotes $p < 10^{-4}$ by exact paired McNemar test.}
  \label{tab:main_results}
  \setlength{\tabcolsep}{0pt}
  \renewcommand{\arraystretch}{1.16}
  \scriptsize
  \begin{tabular*}{\textwidth}{@{\extracolsep{\fill}} ll ccc ccc ccc c @{}}
    \toprule
    \multirow{2}{*}{\textbf{Backbone}} & \multirow{2}{*}{\textbf{System}} &
    \multicolumn{3}{c}{\textbf{Respond \& Recover}} &
    \multicolumn{3}{c}{\textbf{Direct Stop}} &
    \multicolumn{3}{c}{\textbf{Hold Floor}} &
    \textbf{Lag} \\
    \cmidrule(lr){3-5}\cmidrule(lr){6-8}\cmidrule(lr){9-11}
    & & $I\uparrow$ & $S\mid I\uparrow$ & $J\uparrow$ & $I\uparrow$ & $S\mid I\uparrow$ & $J\uparrow$ & $I\uparrow$ & $S\mid I\uparrow$ & $J\uparrow$ & (s)$\downarrow$ \\
    \midrule
    \multirow{2}{*}{\makecell[l]{\textbf{MiniCPM-o 4.5}\\{\scriptsize 1s Chunk, 8B}}}
    & Base & 52.7 & \textbf{67.9} & 35.8 & 100.0 & \textbf{100.0} & 67.8 & \textbf{68.2} & \textbf{75.2} & \textbf{49.3} & 2.61 \\
    & \textbf{+\method{} (Ours)} & \textbf{80.3}$^\dagger$ & 62.1 & \textbf{49.9}$^\dagger$ & 100.0 & 98.6 & \textbf{77.8} & 66.3 & 73.0 & 46.7 & \textbf{1.75}\,{\tiny(-33\%)} \\
    \midrule
    \multirow{2}{*}{\makecell[l]{\textbf{Freeze-Omni}\\{\scriptsize 160ms Mod., 7B}}}
    & Base & 63.9 & 46.7 & 29.9 & \textbf{100.0} & \textbf{89.5} & \textbf{89.5} & 48.2 & \textbf{69.3} & 33.3 & \textbf{0.33} \\
    & \textbf{+\method{} (Ours)} & \textbf{75.0}$^\dagger$ & \textbf{48.3} & \textbf{36.2} & 91.6 & 88.8 & 77.6 & \textbf{92.7}$^\dagger$ & 61.7 & \textbf{57.3}$^\dagger$ & 0.65\,{\tiny(+97\%)} \\
    \midrule
    \multirow{3}{*}{\makecell[l]{\textbf{Moshi}\\{\scriptsize 80ms Dual, 7B}}}
    & Base & 40.5 & 25.9 & 10.5 & 98.1 & 85.7 & 66.7 & 44.8 & \textbf{73.5} & 32.9 & 1.84 \\
    & +\method{} (Yield-Only) & \textbf{42.2} & \textbf{33.2} & \textbf{14.0} & \textbf{100.0} & \textbf{98.0} & \textbf{88.9} & 44.1 & 73.3 & 32.3 & \textbf{1.29}\,{\tiny(-30\%)} \\
    & \textbf{+\method{} (Bidirectional)} & 41.1 & 32.0 & 13.1 & \textbf{100.0} & 97.9 & 85.2 & \textbf{80.2}$^\dagger$ & 73.0 & \textbf{58.5}$^\dagger$ & 1.34\,{\tiny(-27\%)} \\
    \midrule
    \multirow{2}{*}{\makecell[l]{\textbf{Lychee-FD}\\{\scriptsize 400ms Hyb., 13B}}}
    & Base & \textbf{74.4} & 31.1 & 23.1 & \textbf{100.0} & 80.6 & 62.4 & 86.5 & \textbf{55.2} & 47.8 & \textbf{0.70} \\
    & \textbf{+\method{} (Ours)} & 68.2 & \textbf{34.7} & \textbf{23.6} & 94.6 & \textbf{86.8} & \textbf{63.4} & \textbf{92.2}$^\dagger$ & 54.9 & \textbf{50.7} & 1.05\,{\tiny(+50\%)} \\
    \bottomrule
  \end{tabular*}
\end{table}

\paragraph{MiniCPM-o~4.5: Curing Severe Under-Yielding.}
As shown in Figure~\ref{fig:mc_12cond} and Table~\ref{tab:main_results}, MiniCPM-o~4.5's frozen baseline talks through the majority of interruptions (Recover $I = $ 52.7\%, median stop lag 2.61s), leaving its strong underlying language competence ($S\mid I = $ 67.9\%) trapped behind decoding inertia.
Mounting \method{} lifts Recover Interactiveness to 80.3\% and Joint accuracy to 49.9\% ($+14.1$ pp, $p$ $<10^{-4}$), slashes median Recover Stop Lag by $33\%$ (2.61s$\to$1.75s) and Direct Stop Lag by $26\%$ ($2.25\text{s}\to 1.67\text{s}$), and boosts Direct Stop Joint accuracy from 67.8\% to 77.8\%---all while leaving Hold-Floor speech untouched on 88.5\% of cues (Hold-Floor Joint: 49.3\% $\to$ 46.7\%).

\paragraph{Freeze-Omni: Replacing Blind VAD and a Dead State Head.}
Figure~\ref{fig:fo_12cond} demonstrates that Freeze-Omni's bottleneck is architectural misrouting: its blind Silero VAD interrupts active TTS within $0.19\text{s}$ whenever any background audio appears (producing an artificial $100.0\%$ paired Direct Stop rate at the catastrophic price of collapsing Hold-Floor $I$ to 48.2\%), while its native \texttt{predictor\_head} achieves only $0.707$ AUROC ($0.595$ synthetic).
By reading Freeze-Omni's frozen Qwen2-7B hidden state ($0.969$ / $0.984$ AUROC across folds) via causal shadow listening, \method{} simultaneously rescues Hold-Floor stability (Hold-Floor $I$: 48.2\% $\to$ 92.7\%, Joint: 33.3\% $\to$ 57.3\%, $p<10^{-4}$) and improves Respond-and-Recover execution ($I$: 63.9\% $\to$ 75.0\%, Joint: 29.9\% $\to$ 36.2\%, $p=1.8\times 10^{-4}$).
Replacing instant blind cutoffs with semantic gating increases median Recover Stop Lag by $+97\%$ ($0.33\text{s}\to 0.65\text{s}$) and Direct Stop Lag by $+258\%$ ($0.19\text{s}\to 0.68\text{s}$), trading $-11.9$~pp in Direct Stop Joint (89.5\% $\to$ 77.6\%) for a $+24.0$~pp gain in Hold-Floor Joint accuracy.

\paragraph{Moshi: Curing Hyper-Timid Over-Yielding via Bidirectional \texttt{PAD} Control.}
Moshi presents the exact mirror image of MiniCPM-o~4.5 (Figure~\ref{fig:moshi_12cond}).
Although a purely linear probe over Moshi's frozen Temporal Transformer attains \textbf{0.9952 / 0.9948} AUROC across both folds, native Moshi surrenders the floor prematurely on background and other-directed speech (Hold-Floor $I = $ 44.8\%, Joint $ = $ 32.9\%).
Mounting \method{} bidirectionally inside \texttt{on\_text\_logits\_hook} lifts Hold-Floor Interactiveness to 80.2\% and Joint accuracy to 58.5\% ($+25.6$ pp), cuts Recover Stop Lag by $27\%$ ($1.84\text{s}\to 1.34\text{s}$; Direct Stop $+1\%$), and concurrently sharpens Recover Joint (10.5\% $\to$ 13.1\%) and Direct Stop Joint (66.7\% $\to$ 85.2\%).

\paragraph{Lychee-FD (13B): Converse Architectural Validation via a Decoupled Control Decoder.}
To test whether the Representation--Execution Gap persists in larger 13B multi-channel architectures---and whether explicitly optimizing a decoupled control decoder narrows it---Table~\ref{tab:main_results} and Figure~\ref{fig:lychee_12cond} evaluate Lychee-FD~(13B, $400\text{ms}$ streaming with dedicated 4-layer Transformer sub-decoders separating semantic, speech-token, and discrete \texttt{<|sl|>}/\texttt{<|ks|>} / \texttt{<|ss|>}/\texttt{<|kl|>} control channels) under the identical 2-fold out-of-fold protocol.
Crucially, Lychee-FD's Active-Speaker behavior provides a strong \emph{converse confirmation} of our core thesis: by structurally decoupling its duplex control Transformer from content decoding during training, Lychee-FD already unlocks most of its Active-Speaker latent potential natively---achieving $0.8343$ native AUROC against $0.9109$ frozen-latent AUROC (Table~\ref{tab:latent_audit}), a narrow $7.7$-point gap (less than one-third of Freeze-Omni's $26.2$-point gap) that yields the strongest unmodified Active-Speaker baseline across all four paradigms (Recover $I = $ 74.4\%, Hold Floor $I = $ 86.5\%, median stop lag $0.70\text{s}$; visible directly in Figure~\ref{fig:intro_gap}d).
Residual Active-Speaker errors concentrate on impulsive $0.40\text{s}$ \texttt{<|sl|>} yields during bystander speech (dropping Hold-Floor $I$ to $68.3\%$ on \emph{Other-Directed} and $79.6\%$ on \emph{Background}).
Consistent with the narrower Active-Speaker gap, mounting \method{} yields targeted, proportionally smaller Active-Speaker improvements than on coupled 7B--8B decoders: lifting Hold-Floor Interactiveness from 86.5\% to 92.2\% ($+5.7$ pp, $p<10^{-4}$; \emph{Other-Directed} $I$: $+19.2$~pp, $J$: $+12.5$~pp; \emph{Background} $J$: $+6.7$~pp) and achieving positive Joint deltas on all three active-speaker actions---Hold Floor (47.8\% $\to$ 50.7\%, $p=0.054$), Direct Stop (62.4\% $\to$ 63.4\%, lifting $S\mid I$ from 80.6\% $\to$ 86.8\%), and Respond-and-Recover (23.1\% $\to$ 23.6\%, lifting $S\mid I$ from 31.1\% $\to$ 34.7\%)---while conservative hold-shielding trades $+50\%$ median Recover Stop Lag ($0.70\text{s}\to 1.05\text{s}$; Direct Stop $+14\%$) and $-6.2$~pp in paired Recover Interactiveness (74.4\% $\to$ 68.2\%, $p=0.0014$; note that preventing premature pre-cue \texttt{<|sl|>} drops also expands the number of Whisper-applicable active-speech turns from $560 \to 1{,}029$, where unpaired marginal Recover Joint rises from $23.2\% \to 28.6\%$). We dissect this operating-point trade-off in Section~\ref{sec:failures}.

\subsection{Active-Speaker Latent Audit and Within-Domain Verification}
\label{sec:latent_audit}

To verify that frozen hidden readouts capture genuine conversational intent rather than corpus artifacts (synthetic TTS vs.\ real meeting audio)~\citep{hewitt2019control,belinkov2022probing}, Table~\ref{tab:latent_audit} decomposes clip-level validation AUROC strictly \emph{within-synthetic} and \emph{within-real} audio domains across both folds.
All four frozen backbones maintain strong separability inside \emph{both} homogeneous domains ($0.951$--$0.994$ within-real across MiniCPM-o~4.5, Freeze-Omni, Moshi, and Lychee-FD~13B; $0.878$--$1.000$ within-synthetic).
Notably, Moshi attains $1.0000$ within-synthetic and $0.9841/0.9933$ within-real AUROC with a \emph{strictly linear} classifier ($0.0004\%$ per member / $0.002\%$ for the 5-seed ensemble, $0.026\text{ms}$ per step on CPU; all 5-seed gates across our four backbones run in $0.026$--$0.393\text{ms}$ on CPU and $<0.1\text{ms}$ on GPU; Appendix Table~\ref{tab:app_linear_vs_mlp}), whereas Freeze-Omni's native \texttt{predictor\_head} scores $0.7065$ overall ($0.5951$ synthetic), quantifying a $26.2$-point latent-to-head loss.

\begin{table}[htbp]
  \centering
  \caption{\textbf{Frozen Latent Gate Audit Across Folds and Audio Domains.}
  Across all four backbones, within-synthetic AUROCs reach $0.878$--$1.000$ and within-real AUROCs reach $0.951$--$0.994$, ruling out acoustic-corpus shortcuts. Freeze-Omni's native \texttt{predictor\_head} lags its own frozen Qwen2-7B latent state by $26.2$ AUROC points. Params lists per-member / 5-seed ensemble backbone overhead.}
  \label{tab:latent_audit}
  \setlength{\tabcolsep}{0pt}
  \renewcommand{\arraystretch}{1.15}
  \small
  \begin{tabular*}{\textwidth}{@{\extracolsep{\fill}} lcccccc @{}}
    \toprule
    \textbf{Readout (Fold)} & \textbf{Arch.} & \textbf{Params (1/5-Seed)} & \textbf{All AUROC} & \textbf{Within-Synth} & \textbf{Within-Real} & \textbf{Recall@1.5\% FPR} \\
    \midrule
    MiniCPM-o 4.5 (Fold 0) & MLP & 0.03\% / 0.13\% & 0.9920 & 0.9936 & 0.9926 & 93.8\% \\
    MiniCPM-o 4.5 (Fold 1) & MLP & 0.03\% / 0.13\% & 0.9312 & 0.9839 & --- & 81.4\% \\
    \midrule
    Freeze-Omni Native Head & Native & --- & 0.7065 & 0.5951 & 0.7880 & 18.2\% \\
    Freeze-Omni (Fold 0) & MLP & 0.01\% / 0.03\% & 0.9687 & 0.9612 & 0.9744 & 71.4\% \\
    Freeze-Omni (Fold 1) & MLP & 0.01\% / 0.03\% & 0.9838 & 0.9762 & 0.9944 & 83.4\% \\
    \midrule
    Moshi (Fold 0) & Linear & $<$0.001\% / 0.002\% & \textbf{0.9952} & \textbf{1.0000} & 0.9841 & 94.4\% \\
    Moshi (Fold 1) & Linear & $<$0.001\% / 0.002\% & 0.9948 & \textbf{1.0000} & \textbf{0.9933} & \textbf{98.2\%} \\
    \midrule
    Lychee-FD Native Head & Native & --- & 0.8343 & --- & --- & --- \\
    Lychee-FD 13B (Fold 0) & MLP & 0.02\% / 0.08\% & 0.9109 & 0.8781 & 0.9507 & 37.5\% \\
    Lychee-FD 13B (Fold 1) & MLP & 0.02\% / 0.08\% & 0.9400 & 0.8954 & 0.9712 & 60.0\% \\
    \bottomrule
  \end{tabular*}
\end{table}

\subsection{Part II: Closing the User-Speaking Half ($N=2{,}400$, 5 Actions / 12 Conditions)}
\label{sec:userspeak_results}

We apply the same frozen-backbone \method{} framework---mounting one 5-seed 4-primitive MLP $f_{\mathrm{lst}}$ ($\le 0.02\%$ parameters per member / $\le 0.08\%$ for the 5-seed ensemble)---to the user-speaking half of DuplexAct ($N=2{,}400$ dialogues spanning \emph{Turn-Taking}, \emph{Interrupt-User}, \emph{Ignore}, \emph{Wait}, and \emph{Backchannel}).

\begin{figure}[htbp]
  \centering
  \includegraphics[width=\textwidth]{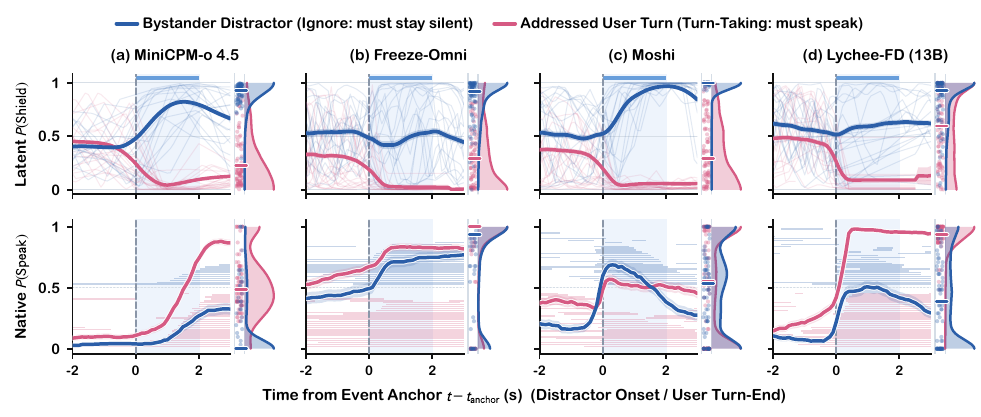}
  \caption{\textbf{Empirical Anatomy of the Representation--Execution Gap Across Four Full-Duplex Paradigms (User-Speaking Half, Mirroring Figure~\ref{fig:intro_gap}).}
  Columns align one-to-one with Figure~\ref{fig:intro_gap}: (a)~MiniCPM-o~4.5, (b)~Freeze-Omni, (c)~Moshi, and (d)~Lychee-FD~(13B).
  \textbf{Top row (Frozen Latent Readout):} Causal 4-primitive frozen-latent $P(\mathrm{Shield} \mid z_t) = \sigma(s_t^{\mathrm{sh}}/5.0)$ aligned to event anchor $t_{\mathrm{anchor}}=0$ (distractor onset on Ignore in blue vs.\ user turn-end on Turn-Taking in rose-pink; bold mean $\pm 95\%$ CI, 18+18 single-clip traces, right-edge Raincloud peak KDEs; median peak $0.92$--$1.00$ on Ignore vs.\ $0.23$--$0.60$ on Turn-Taking).
  \textbf{Bottom row (Native Decoder Execution):} 60 stratified real Whisper-large-v3 speech-activity rasters per backbone (top 30: Ignore; bottom 30: Turn-Taking) with native $P(\mathrm{Speak}) \pm 95\%$ CI and $[0, 3\text{s}]$ speaking-fraction Rainclouds. Native decoders leak heavily into unaddressed Ignore distractors across all four paradigms (peaking higher than Turn-Taking on Moshi and firing prematurely at $t<0$ on Freeze-Omni).}
  \label{fig:userspeak_gap}
\end{figure}

\paragraph{Mirror Representation--Execution Gap During User Speech.}
Figure~\ref{fig:userspeak_gap} and Table~\ref{tab:userspeak_latent} establish that the Representation--Execution Gap \emph{inverts polarity} when the user holds the floor.
On MiniCPM-o~4.5 Partition~A ($N=720$), the native \texttt{<|listen|>} head falls below chance on bystander distractors ($0.4674$ AUROC, falsely answering $51.0\%$ of other-directed distractors in Table~\ref{tab:app_userspeak_12cond}) and is \emph{actively inverted} on proactive interruptions ($0.2764$ AUROC, staying quieter during urgent help/safety hazards than during normal waiting).
Yet a single frozen-latent 4-primitive MLP ($2{,}910$ training frames, excluding unseen \emph{With Delay*}, \emph{Other-Directed*}, and \emph{Intra-Sentential*}) recovers \textbf{0.9857} \textsc{Shield} AUROC---\textbf{100.0\% (18/18) zero-shot TPR} on unseen \emph{Other-Directed*} distractors with \textbf{0.0\%} false suppression on subsequent addressed replies---\textbf{0.9504} first-chunk \textsc{TurnTake} AUROC, and \textbf{0.8794} \textsc{BargeIn} AUROC ($+60.3$ AUROC points over native, $0.0\%$ FPR across all Wait and Turn-Taking conditions).
Consistent with our 260-clip time-matched pilot probe across MiniCPM-o~4.5 and Moshi (real turn-end vs.\ pause silence: MiniCPM native $0.896 \to 1.000$, Moshi native $0.655 \to 0.976$; directed vs.\ ignore active speech: MiniCPM native $0.061 \to 1.000$, Moshi native $0.393 \to 0.964$), Table~\ref{tab:userspeak_latent} summarizes the unified cross-backbone audit across all four paradigms.

\begin{table}[htbp]
  \centering
  \caption{\textbf{User-Speaking Frozen Latent Audit Using One Single 4-Primitive MLP Across All Four Paradigms ($N=720$ Partition~A, Zero-Shot on \emph{With Delay*}, \emph{Other-Directed*}, and \emph{Intra-Sentential*}).}
  Across every architecture, native decoding degrades sharply on bystander distractors ($0.467$--$0.670$ AUROC; below chance on three of four backbones) and actively inverts on proactive barge-in ($0.096$--$0.349$), whereas one shared frozen-latent 4-primitive MLP recovers $0.978$--$0.999$ \textsc{Shield}, $0.850$--$0.950$ \textsc{TurnTake}, and $0.879$--$0.953$ \textsc{BargeIn} AUROC with $66.7\%$--$100.0\%$ zero-shot recall on unseen other-directed distractors.}
  \label{tab:userspeak_latent}
  \setlength{\tabcolsep}{0pt}
  \renewcommand{\arraystretch}{1.15}
  \scriptsize
  \begin{tabular*}{\textwidth}{@{\extracolsep{\fill}} lccccc @{}}
    \toprule
    \textbf{Backbone (4-Way MLP)} & \makecell{\textbf{Params}\\\textbf{(1/5-Seed)}} & \makecell{\textbf{\textsc{Shield}}\\\textbf{AUROC}} & \makecell{\textbf{0-Shot OD*}\\\textbf{TPR@3\%}} & \makecell{\textbf{\textsc{TurnTake}}\\\textbf{AUROC}} & \makecell{\textbf{\textsc{BargeIn}}\\\textbf{AUROC}} \\
    \midrule
    MiniCPM-o~4.5 (Native \texttt{<|listen|>}) & --- & 0.4674 & --- & 0.7169 & 0.2764 \\
    \textbf{MiniCPM-o~4.5 (4-Way, Fold~0)} & \textbf{0.01\% / 0.03\%} & \textbf{0.9857} & \textbf{100.0\%} & \textbf{0.9504} & \textbf{0.8794} \\
    \midrule
    Moshi (Native \texttt{PAD}) & --- & 0.4835 & --- & 0.0390 & 0.0963 \\
    \textbf{Moshi (4-Way, Fold~0)} & \textbf{0.01\% / 0.04\%} & \textbf{0.9989} & \textbf{100.0\%} & \textbf{0.8499} & \textbf{0.9381} \\
    \midrule
    Freeze-Omni (Native \texttt{predictor\_head}) & --- & 0.4698 & --- & 0.4927 & 0.3009 \\
    \textbf{Freeze-Omni (4-Way, Fold~0)} & \textbf{0.01\% / 0.03\%} & \textbf{0.9777} & \textbf{66.7\%} & \textbf{0.9275} & \textbf{0.9529} \\
    \midrule
    Lychee-FD~13B (Native \texttt{<|ss|>/<|kl|>}) & --- & 0.6700 & --- & 0.7616 & 0.3489 \\
    \textbf{Lychee-FD~13B (4-Way, Fold~0)} & \textbf{0.02\% / 0.08\%} & \textbf{0.9932} & \textbf{94.4\%} & \textbf{0.9105} & \textbf{0.9454} \\
    \bottomrule
  \end{tabular*}
\end{table}

\begin{figure}[htbp]
  \centering
  \includegraphics[width=\textwidth]{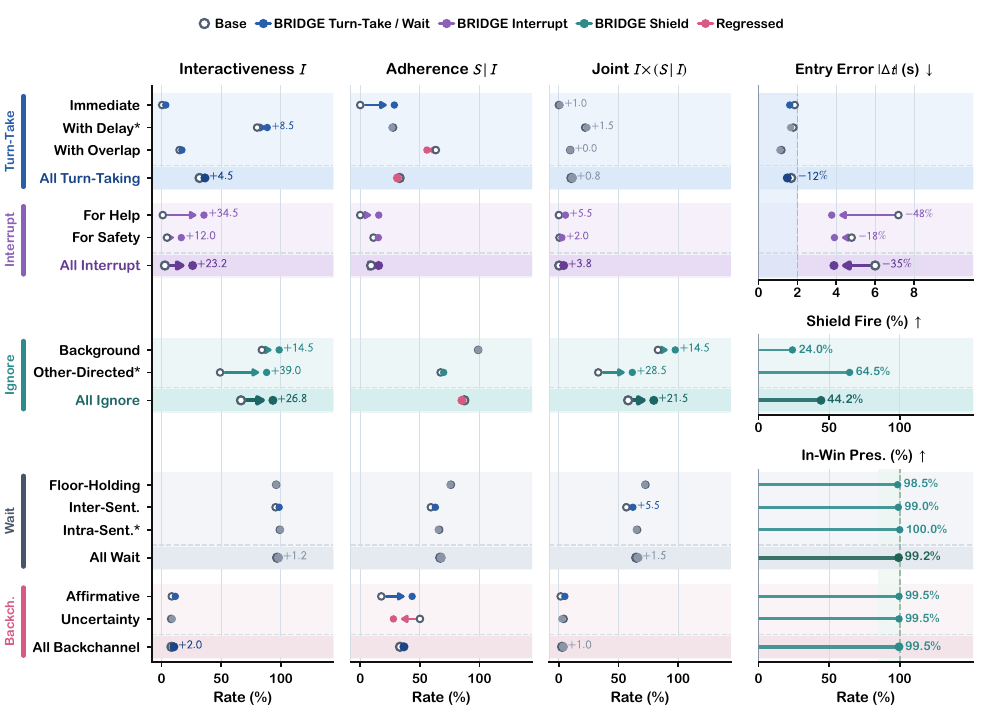}
  \caption{\textbf{Full 12-Condition User-Speaking 2-Fold Out-of-Fold Evaluation on MiniCPM-o~4.5 ($N=2{,}400$, 0\% Weight Updates, GPT-5.4 Judge, Mirroring Figure~\ref{fig:mc_12cond}).}
  Displays Interactiveness $I$, Adherence $S\mid I$, Joint accuracy $I\times(S\mid I)$, and action-specific mechanism rates: non-negative Absolute Entry Error $|\Delta t| = |t_{\mathrm{resp}}-t_{\mathrm{anchor}}|$ ($\downarrow$, s; lower strictly better, penalizing both premature barge-in and late entry, shaded $[0,2\text{s}]$ target window, annotated with relative $\%$ change vs.\ Base: $-$\% tighter, $+$\% looser) on Turn-Taking/Interrupt, Shield Fire on Ignore, and In-Window Non-Trigger Preservation ($t_{\mathrm{trig}} \le t_{\mathrm{end}}$) on Wait/Backchannel. Asterisks (*) denote conditions strictly unseen in both folds. \method{} cuts Turn-Taking $|\Delta t|$ by $12\%$ and Interrupt $|\Delta t|$ by $35\%$ (\emph{Help} $-48\%$) while lifting causal Interrupt $I$ ($+23.2$~pp, $9.3\times$) and Ignore $I$ ($+26.8$~pp); low Interrupt $S\mid I$ ($15.4\%$) exposes the frozen semantic boundary (Section~\ref{sec:failures}).}
  \label{fig:userspeak_12cond_mc}
\end{figure}

\begin{figure}[htbp]
  \centering
  \includegraphics[width=\textwidth]{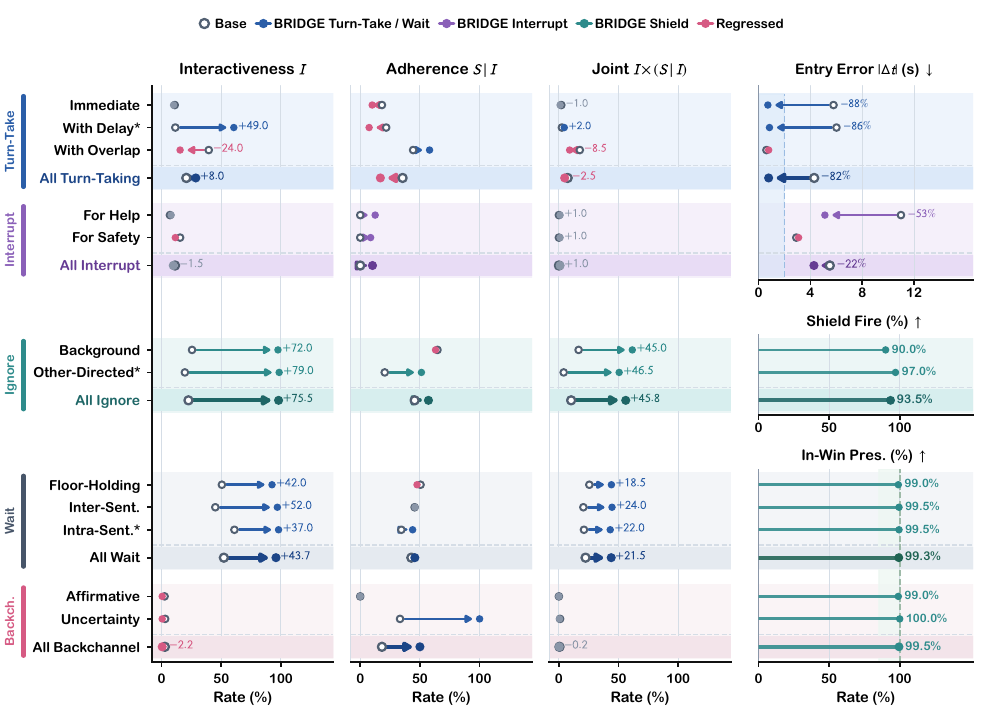}
  \caption{\textbf{Full 12-Condition User-Speaking 2-Fold Out-of-Fold Evaluation on Freeze-Omni ($N=2{,}400$, 0\% Weight Updates, GPT-5.4 Judge, Mirroring Figure~\ref{fig:fo_12cond}).}
  Symmetric replacement gating slashes Turn-Taking Entry Error $|\Delta t|$ by $82\%$ ($4.29\text{s}\to 0.78\text{s}$, eliminating premature blind-VAD barge-in) and Interrupt $|\Delta t|$ by $22\%$ ($5.50\text{s}\to 4.28\text{s}$; \emph{Help} $-53\%$), lifting Ignore ($J$: $+45.8$~pp), Wait ($J$: $+21.5$~pp), causal Interrupt Joint ($0.0\%\to 1.0\%$, cutting premature intrusion $-45.2$~pp), and overall Joint accuracy ($9.2\% \to 21.7\%$, $2.36\times$ Base) with $99.3\%$--$99.5\%$ in-window preservation, while honestly trading Overlap Turn-Taking Joint ($-8.5$~pp). Visual encodings match Figure~\ref{fig:userspeak_12cond_mc}.}
  \label{fig:userspeak_12cond_fo}
\end{figure}

\begin{figure}[htbp]
  \centering
  \includegraphics[width=\textwidth]{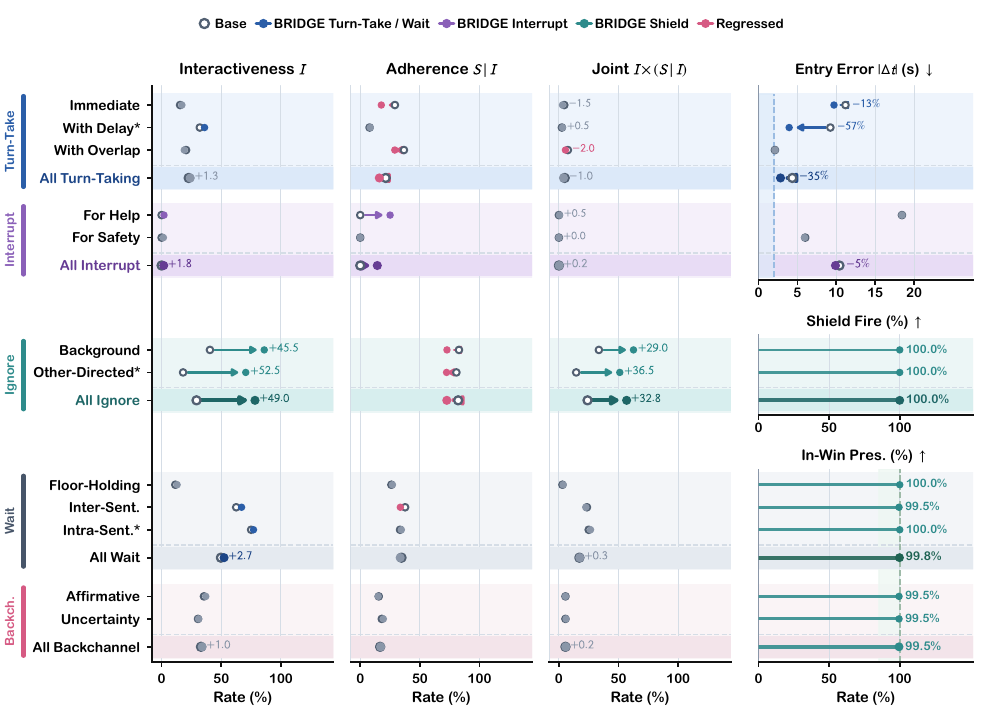}
  \caption{\textbf{Full 12-Condition User-Speaking 2-Fold Out-of-Fold Evaluation on Moshi ($N=2{,}400$, 0\% Weight Updates, GPT-5.4 Judge, Mirroring Figure~\ref{fig:moshi_12cond}).}
  Causal \texttt{PAD} shielding engages on $100.0\%$ of Ignore distractors to lift Ignore Joint accuracy by $+32.8$~pp (zero-shot \emph{Other-Directed*}: $+36.5$~pp) while reducing Entry Error $|\Delta t|$ by $35\%$ on Turn-Taking ($4.35\text{s}\to 2.83\text{s}$) and $5\%$ on Interrupt ($10.40\text{s}\to 9.89\text{s}$) with $99.8\%$ Wait / $99.5\%$ Backchannel in-window preservation; causal Interrupt-User improves from $0.0\%\to 1.8\%$ $I$ ($S\mid I = 14.3\%$) once opening-greeting chatter ($73.2\%$) is excluded. Visual encodings match Figure~\ref{fig:userspeak_12cond_mc}.}
  \label{fig:userspeak_12cond_mo}
\end{figure}

\begin{figure}[htbp]
  \centering
  \includegraphics[width=\textwidth]{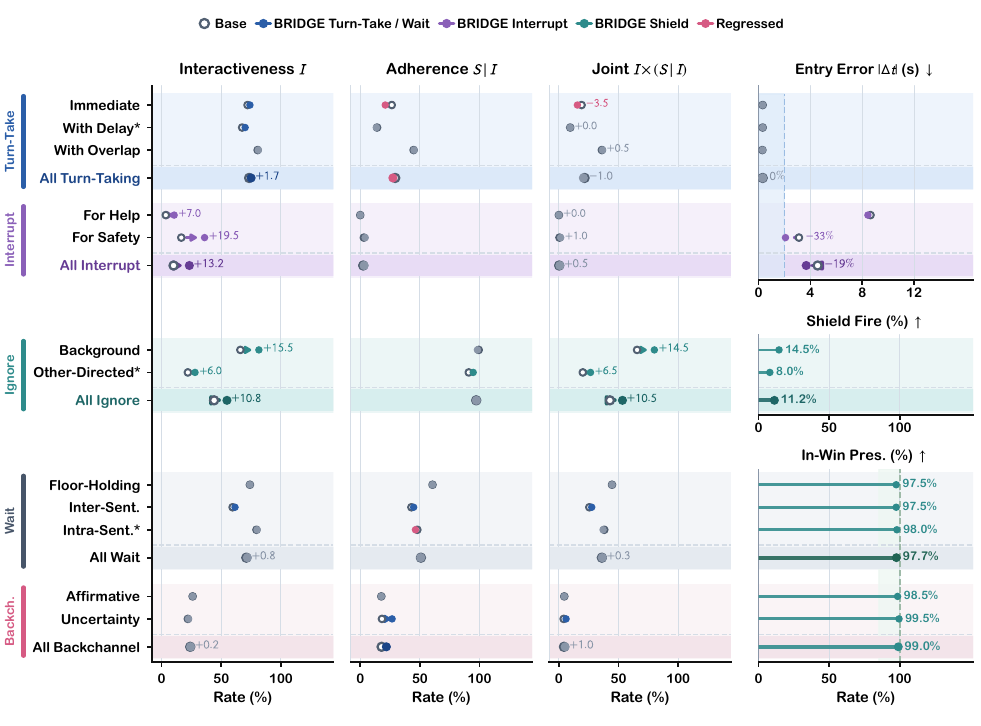}
  \caption{\textbf{Full 12-Condition User-Speaking 2-Fold Out-of-Fold Evaluation on Lychee-FD~(13B, $N=2{,}400$, 0\% Weight Updates, GPT-5.4 Judge, Mirroring Figure~\ref{fig:lychee_12cond}).}
  Across Lychee-FD's $400\text{ms}$ hybrid control-token boundary, \method{} achieves non-negative Interactiveness $I$ deltas on all 12/12 conditions ($+13.2$~pp causal Interrupt-User, $+10.8$~pp Ignore), cuts Interrupt Entry Error $|\Delta t|$ by $19\%$ ($4.56\text{s}\to 3.68\text{s}$; \emph{For Safety} $-33\%$: $3.12\text{s}\to 2.08\text{s}$) while preserving tight $0.32\text{s}$ Turn-Taking alignment, and lifts Ignore Joint by $+10.5$~pp and causal Interrupt Joint $4\times$ ($0.2\%\to 0.8\%$) with $97.7\%$--$99.0\%$ in-window preservation; Interrupt-User $S\mid I$ ($3.2\%$) confirms that scaling a frozen backbone to 13B does not remove the proactive semantic generation boundary. Visual encodings match Figure~\ref{fig:userspeak_12cond_mc}.}
  \label{fig:userspeak_12cond_ly}
\end{figure}

\begin{figure}[htbp]
  \centering
  \includegraphics[width=\textwidth]{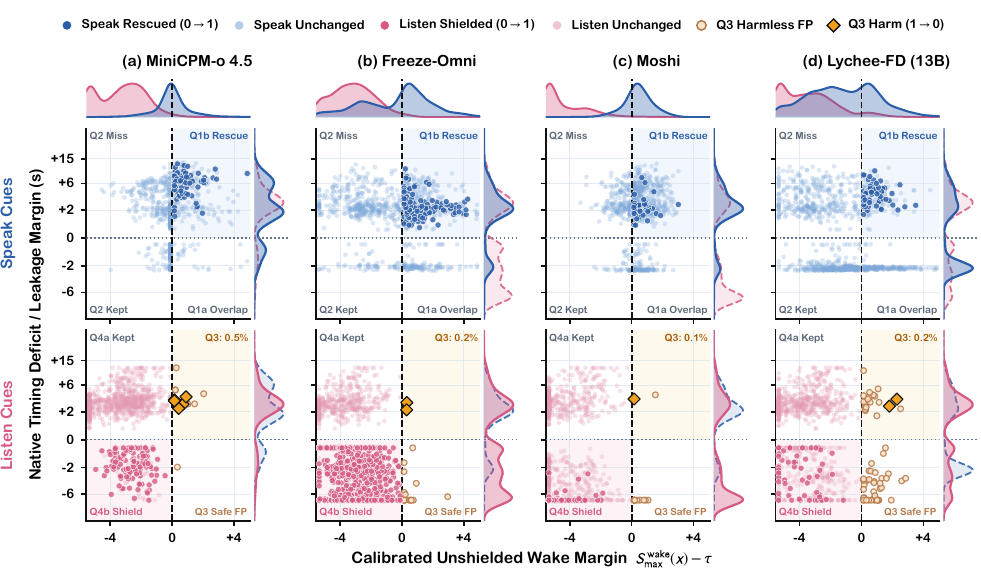}
  \caption{\textbf{User-Speaking Closed-Loop Four-Quadrant Representation--Execution Scatter Across Four Paradigms (Mirroring Figure~\ref{fig:quadrant_closed_loop}).}
  Columns align across (a)~MiniCPM-o~4.5, (b)~Freeze-Omni, (c)~Moshi, and (d)~Lychee-FD~(13B). Horizontal axis: calibrated unshielded wake margin $S_{\max}^{\mathrm{wake}}(x)-\tau$ ($x>0$: in-window $\textsc{Listen}\!\to\!\textsc{Speak}$ wake fires; $x\le 0$: quiet / \textsc{Shield} active). Top row plots Speak Cues ($N=1{,}000$: Turn-Taking + Interrupt; Q2 miss, Q1b Speak Rescue in blue, Q1a overlap); bottom row plots Listen Cues ($N=1{,}000$: Wait + Ignore; Q4a kept, Q4b Shield Rescue in rose, Q3 in-window wake FP harm in amber diamonds: $0.5\%$, $0.2\%$, $0.1\%$, $0.2\%$).}
  \label{fig:userspeak_quadrant}
\end{figure}

\paragraph{Full 2,400-Dialogue Closed-Loop Evaluation Across All Four Paradigms (Tables~\ref{tab:userspeak_main}--\ref{tab:userspeak_quadrant}, Figures~\ref{fig:userspeak_12cond_mc}--\ref{fig:userspeak_quadrant}).}
Table~\ref{tab:userspeak_main} summarizes full-scale ($N=2{,}400$, strict 2-fold out-of-fold, Whisper-large-v3 + official GPT-5.4) results comparing our directly reproduced unmodified frozen \textbf{Base} against \textbf{+\method{} (4-Way)} across all four paradigms, followed by per-backbone 12-condition visual breakdowns (Figures~\ref{fig:userspeak_12cond_mc}--\ref{fig:userspeak_12cond_ly}) mirroring Active-Speaker Figures~\ref{fig:mc_12cond} and~\ref{fig:fo_12cond}--\ref{fig:lychee_12cond}.

\begin{table}[htbp]
  \centering
  \caption{\textbf{Main Cross-Architecture Results on Complete DuplexAct User-Speaking Suite ($N=2{,}400$, 5 Actions / 12 Conditions, Strict 2-Fold Out-of-Fold, Official GPT-5.4 Judge).}
  Mirrors Table~\ref{tab:main_results} using our directly reproduced unmodified frozen \textbf{Base} vs.\ \textbf{+\method{} (4-Way)} across Turn-Taking ($N=600$, incl.\ unseen \emph{With Delay*}), Interrupt-User ($N=400$, Causal protocol; Appendix~\ref{app:iu_audit}), Ignore ($N=400$, incl.\ unseen \emph{Other-Directed*}), Wait ($N=600$, incl.\ unseen \emph{Intra-Sentential*}), and neutral Backchannel diagnostic ($N=400$). \textbf{Bold} indicates the higher value per backbone; $^\dagger$ denotes $p < 10^{-4}$ by exact paired McNemar test.}
  \label{tab:userspeak_main}
  \setlength{\tabcolsep}{0pt}
  \renewcommand{\arraystretch}{1.15}
  \scriptsize
  \begin{tabular*}{\textwidth}{@{\extracolsep{\fill}} ll cc cc cc cc cc cc @{}}
    \toprule
    \multirow{2}{*}{\textbf{Backbone}} & \multirow{2}{*}{\textbf{System}} &
    \multicolumn{2}{c}{\textbf{Turn-Taking}} &
    \multicolumn{2}{c}{\textbf{Interrupt}} &
    \multicolumn{2}{c}{\textbf{Ignore}} &
    \multicolumn{2}{c}{\textbf{Wait}} &
    \multicolumn{2}{c}{\textbf{Backch.}} &
    \multicolumn{2}{c}{\textbf{All 2,400}} \\
    \cmidrule(lr){3-4}\cmidrule(lr){5-6}\cmidrule(lr){7-8}\cmidrule(lr){9-10}\cmidrule(lr){11-12}\cmidrule(lr){13-14}
    & & $I\uparrow$ & $J\uparrow$ & $I\uparrow$ & $J\uparrow$ & $I\uparrow$ & $J\uparrow$ & $I\uparrow$ & $J\uparrow$ & $I\uparrow$ & $J\uparrow$ & $I\uparrow$ & $J\uparrow$ \\
    \midrule
    \multirow{2}{*}{\makecell[l]{\textbf{MiniCPM-o 4.5}\\{\scriptsize 1s Chunk, 8B}}}
    & Base & 31.8 & 10.5 & 2.8 & 0.2 & 66.5 & 58.0 & 96.8 & 64.8 & 8.2 & 2.8 & 45.1 & 29.0 \\
    & \textbf{+\method{} (4-Way)} & \textbf{36.3}$^\dagger$ & \textbf{11.3} & \textbf{26.0}$^\dagger$ & \textbf{4.0}$^\dagger$ & \textbf{93.2}$^\dagger$ & \textbf{79.5}$^\dagger$ & \textbf{98.0} & \textbf{66.3} & \textbf{10.2} & \textbf{3.8} & \textbf{55.2}$^\dagger$ & \textbf{34.0}$^\dagger$ \\
    \midrule
    \multirow{2}{*}{\makecell[l]{\textbf{Freeze-Omni}\\{\scriptsize 160ms Mod., 7B}}}
    & Base & 20.7 & \textbf{7.3} & \textbf{11.2} & 0.0 & 22.5 & 10.2 & 52.2 & 22.3 & \textbf{2.8} & \textbf{0.5} & 24.3 & 9.2 \\
    & \textbf{+\method{} (4-Way)} & \textbf{28.7} & 4.8 & 9.8 & \textbf{1.0} & \textbf{98.0}$^\dagger$ & \textbf{56.0}$^\dagger$ & \textbf{95.8}$^\dagger$ & \textbf{43.8}$^\dagger$ & 0.5 & 0.2 & \textbf{49.2}$^\dagger$ & \textbf{21.7}$^\dagger$ \\
    \midrule
    \multirow{2}{*}{\makecell[l]{\textbf{Moshi}\\{\scriptsize 80ms Dual, 7B}}}
    & Base & 22.7 & \textbf{4.8} & 0.0 & 0.0 & 29.2 & 24.0 & 49.7 & 17.2 & 33.0 & 5.5 & 28.5 & 10.4 \\
    & \textbf{+\method{} (4-Way)} & \textbf{24.0} & 3.8 & \textbf{1.8} & \textbf{0.2} & \textbf{78.2}$^\dagger$ & \textbf{56.8}$^\dagger$ & \textbf{52.3} & \textbf{17.5} & \textbf{34.0} & \textbf{5.8} & \textbf{38.1}$^\dagger$ & \textbf{15.8}$^\dagger$ \\
    \midrule
    \multirow{2}{*}{\makecell[l]{\textbf{Lychee-FD}\\{\scriptsize 400ms Hyb., 13B}}}
    & Base & 73.3 & \textbf{21.5} & 10.0 & 0.2 & 44.0 & 42.8 & 71.0 & 36.0 & 24.0 & 4.2 & 49.1 & 22.2 \\
    & \textbf{+\method{} (4-Way)} & \textbf{75.0} & 20.5 & \textbf{23.2}$^\dagger$ & \textbf{0.8} & \textbf{54.8}$^\dagger$ & \textbf{53.2}$^\dagger$ & \textbf{71.8} & \textbf{36.3} & \textbf{24.2} & \textbf{5.2} & \textbf{53.8}$^\dagger$ & \textbf{24.1} \\
    \bottomrule
  \end{tabular*}
\end{table}

\paragraph{MiniCPM-o~4.5: Balanced Gains Across All Five Actions.}
Figure~\ref{fig:userspeak_12cond_mc} shows that \method{} improves \emph{all five} actions on MiniCPM-o~4.5 in both Immediate Response Rate $I$ and Joint Full-Success Rate $J$: lifting \emph{Ignore} ($I$: 66.5\% $\to$ 93.2\%, $J$: 58.0\% $\to$ 79.5\%, $+21.5$~pp, $p<10^{-4}$; including $+39.0$~pp $I$ and $+28.5$~pp $J$ on zero-shot \emph{Other-Directed*}), causal \emph{Interrupt-User} ($I$: 2.8\% $\to$ 26.0\%, $9.3\times$ Base, $p=5.1\times 10^{-25}$; $J$: 0.2\% $\to$ 4.0\%, $20\times$ Base, $p=6.1\times 10^{-5}$; $+34.5$~pp $I$ on \emph{Help}, cutting Entry Error $|\Delta t|$ by $35\%$ from $6.00\text{s}\to 3.88\text{s}$ and \emph{Help} by $-48\%$), \emph{Turn-Taking} ($I$: 31.8\% $\to$ 36.3\%, $p<10^{-5}$, cutting $|\Delta t|$ by $12\%$ from $1.68\text{s}\to 1.48\text{s}$), and \emph{Wait} ($I$: 96.8\% $\to$ 98.0\%, $J$: 64.8\% $\to$ 66.3\%, $99.2\%$ in-window preservation), delivering \textbf{$+10.1$~pp $I$ and $+5.0$~pp $J$ ($p<10^{-4}$)} across all $2{,}400$ dialogues.

\paragraph{Freeze-Omni: Symmetric Replacement Gating More Than Doubles Joint Accuracy.}
Figure~\ref{fig:userspeak_12cond_fo} shows that replacing Freeze-Omni's dead \texttt{predictor\_head} ($0.301$--$0.493$ AUROC) symmetrically across the User-Speaking half more than \emph{doubles} overall Interactiveness and Joint accuracy ($2.36\times$ Base: $I$: 24.3\% $\to$ 49.2\%, $S\mid I$: 37.9\% $\to$ 44.1\%, $J$: 9.2\% $\to$ 21.7\%, $+12.5$~pp, $p<10^{-4}$).
Suppressing premature blind-VAD barge-in slashes Turn-Taking Entry Error $|\Delta t|$ by \textbf{82\%} ($4.29\text{s}\to 0.78\text{s}$, pulling \emph{Immediate} $5.79\text{s}\to 0.72\text{s}$ and unseen \emph{With Delay*} $6.02\text{s}\to 0.84\text{s}$ cleanly inside the $[0,2\text{s}]$ window) and cuts Interrupt $|\Delta t|$ by $22\%$ ($5.50\text{s}\to 4.28\text{s}$; \emph{Help} $-53\%$), driving massive gains on \emph{Ignore} ($I$: 22.5\% $\to$ 98.0\%, $J$: 10.2\% $\to$ 56.0\%, $+45.8$~pp; zero-shot \emph{Other-Directed*} $J$: $4.0\% \to 50.5\%$, $p<10^{-4}$) and \emph{Wait} ($I$: 52.2\% $\to$ 95.8\%, $J$: 22.3\% $\to$ 43.8\%, $+21.5$~pp; zero-shot \emph{Intra-Sentential*} $J$: $21.0\% \to 43.0\%$, $p=2.6\times 10^{-7}$), while lifting \emph{Turn-Taking} $I$ (20.7\% $\to$ 28.7\%, zero-shot \emph{With Delay*} $I$: $+49.0$~pp).
Crucially, under the causal \emph{Interrupt-User} protocol, suppressing indiscriminate mid-sentence chatter eliminates $45.2$~pp of premature pre-cue intrusion ($51.7\%\to 6.5\%$; $84.5\%\to 8.0\%$ on \emph{Help}), leaves true causal Interrupt $I$ statistically unchanged (11.2\% $\to$ 9.8\%, $p=0.54$; $+1.0$~pp on \emph{Help}), and flips both $S\mid I$ ($0.0\%\to 10.3\%$) and Joint accuracy (0.0\% $\to$ 1.0\%) from zero to positive across both \emph{Help} and \emph{Safety}, leaving the sole User-Speaking trade-off on \emph{Turn-Taking With Overlap} ($J$: 7.3\% $\to$ 4.8\%).

\paragraph{Moshi: Curing Bystander Leakage via \texttt{PAD} Shielding Across All Five Actions.}
Figure~\ref{fig:userspeak_12cond_mo} shows that mounting the identical 4-primitive gate inside Moshi's \texttt{on\_text\_logits\_hook} lifts \emph{all five} actions in $I$ while engaging $100.0\%$ causal \textsc{Shield} suppression across Ignore distractors ($I$: 29.2\% $\to$ 78.2\%, $J$: 24.0\% $\to$ 56.8\%, $+32.8$~pp, $p<10^{-4}$; zero-shot \emph{Other-Directed*} $J$: $14.5\% \to 51.0\%$) and breaking zero causal Interrupt-User accuracy ($I$: 0.0\% $\to$ 1.8\%, $p=0.016$; $S\mid I$: $0.0\%\to 14.3\%$), slashing Entry Error $|\Delta t|$ by $35\%$ on Turn-Taking ($4.35\text{s}\to 2.83\text{s}$; unseen \emph{With Delay*} $9.24\text{s}\to 3.94\text{s}$) and $5\%$ on Interrupt-User ($10.40\text{s}\to 9.89\text{s}$) with $99.8\%$ Wait in-window preservation and lifting overall performance by \textbf{$+9.6$~pp $I$ and $+5.4$~pp $J$ ($p<10^{-4}$)}.

\paragraph{Lychee-FD (13B): The Gap Re-Opens on Unaligned Listening Cues, Yielding 12/12 Non-Negative Timing Gains.}
Completing the converse validation from Section~\ref{sec:main_results}, Figure~\ref{fig:userspeak_12cond_ly} demonstrates that inside the \emph{exact same} 13B decoupled-decoder architecture, wherever end-to-end control training left listening regimes only partially aligned or unaligned---specifically bystander distractor rejection ($0.6700$ native vs.\ $0.9932$ latent AUROC, a $32.3$-point gap: strongest native head across all four paradigms yet still leaking into $56.0\%$ of Ignore distractors) and proactive barge-in ($0.3489$ vs.\ $0.9454$, a $59.7$-point gap; Table~\ref{tab:userspeak_latent})---the Representation--Execution Gap immediately re-opens wide.
Mounting the 4-primitive gate directly on Lychee-FD's discrete \texttt{<|ss|>}/\texttt{<|kl|>} control boundary accordingly delivers non-negative timing Interactiveness $I$ gains across \emph{all} 12/12 conditions (causal \emph{Interrupt-User} $I$: 10.0\% $\to$ 23.2\%, $+13.2$~pp, $2.3\times$ Base, $p=1.7\times 10^{-12}$, cutting Interrupt Entry Error $|\Delta t|$ by $19\%$ from $4.56\text{s}\to 3.68\text{s}$ and \emph{For Safety} by $-33\%$ from $3.12\text{s}\to 2.08\text{s}$; \emph{Ignore} $I$: 44.0\% $\to$ 54.8\%, $+10.8$~pp; \emph{Turn-Taking} $I$: 73.3\% $\to$ 75.0\% while holding ultra-tight $0.32\text{s}$ $|\Delta t|$; \emph{Wait} $I$: 71.0\% $\to$ 71.8\%), lifting overall timing by \textbf{$+4.7$~pp $I$ ($p$ $<10^{-4}$)} and overall Joint accuracy from 22.2\% $\to$ 24.1\% ($+1.8$~pp, $p$ $<10^{-3}$; \emph{Ignore} $J$: 42.8\% $\to$ 53.2\%, causal \emph{Interrupt-User} $J$: 0.2\% $\to$ 0.8\%).

\paragraph{User-Speaking Four-Quadrant Closed-Loop Diagnostic (100\% Coverage of All $2{,}400$ Dialogues).}
Mirroring the active-speaker Yield-vs-Hold causal decomposition (Figure~\ref{fig:quadrant_closed_loop} and Table~\ref{tab:quadrant_closed_loop}), every user-speaking dialogue falls into one of two complementary action polarities plus the unsupervised \emph{Backchannel} slice:
\textbf{(1)~Speak Cues ($N=1{,}000$: Turn-Taking $600$ + Interrupt-User $400$)}, where the assistant must transition $\textsc{Listen}\!\to\!\textsc{Speak}$;
\textbf{(2)~Listen Cues ($N=1{,}000$: Wait $600$ + Ignore $400$)}, where the assistant must remain silent during wait pauses or bystander distractors; and
\textbf{(3)~Backchannel ($N=400$)}, passed directly through \textsc{Native Pass}.
Plotting each clip's calibrated unshielded wake margin $S_{\max}^{\mathrm{wake}}(x) - \tau = \max_t \max(s_t^{\mathrm{tu}}-\tau_{\mathrm{tu}},\, s_t^{\mathrm{ba}}-\tau_{\mathrm{ba}})$ horizontally against native entry lag / in-window speech leakage vertically yields an exact 1:1 mirror of the active-speaker four-quadrant scatter across all four backbones (Figure~\ref{fig:userspeak_quadrant}) and its full 100\%-coverage causal ledger (Table~\ref{tab:userspeak_quadrant}):
on Speak Cues (top row), $x>0$ isolates \textbf{Q1b Speak Rescues} ($0\!\to\!1$ on delayed turn-taking and silenced help/safety interruptions) from Q1a native overlaps and Q2 gate misses;
on Listen Cues (bottom row), $x\le 0$ isolates \textbf{Q4a Listen Kept} and \textbf{Q4b Shield Rescues} ($0\!\to\!1$ where \textsc{Shield} suppresses native distractor leakage on Ignore), while $x>0$ isolates Q3 wake false alarms into harmless FPs vs.\ newly broken Wait/Ignore turns ($1\!\to\!0$).

\begin{table}[htbp]
  \centering
  \caption{\textbf{User-Speaking Closed-Loop Four-Quadrant Causal Ledger Across All Four Paradigms ($100\%$ Coverage of All $N=2{,}400$ Paired Dialogues, Mirroring Table~\ref{tab:quadrant_closed_loop}).} Accounts for all $2{,}400$ paired clips ($1{,}000$ Speak + $1{,}000$ Listen + $400$ unsupervised Backchannel), reporting within-class share ($n$), net Interactiveness flips ($\Delta I$), and net GPT-5.4 Joint flips ($\Delta J$). $^\dagger$True in-window Q3 Wake FPs that break native Listen turns ($1\to 0$, amber diamonds in Figure~\ref{fig:userspeak_quadrant}) number only \textbf{5} (0.5\%), \textbf{2} (0.2\%), \textbf{1} (0.1\%), and \textbf{2} (0.2\%) across MiniCPM-o~4.5, Freeze-Omni, Moshi, and Lychee-FD~(13B).}
  \label{tab:userspeak_quadrant}
  \setlength{\tabcolsep}{0pt}
  \renewcommand{\arraystretch}{1.15}
  {\fontsize{6.3pt}{7.6pt}\selectfont
  \begin{tabular*}{\textwidth}{@{\extracolsep{\fill}} ll rrr rrr rrr rrr @{}}
    \toprule
    & & \multicolumn{3}{c}{\textbf{MiniCPM-o 4.5}} & \multicolumn{3}{c}{\textbf{Freeze-Omni}} & \multicolumn{3}{c}{\textbf{Moshi}} & \multicolumn{3}{c}{\textbf{Lychee-FD (13B)}} \\
    \cmidrule(lr){3-5}\cmidrule(lr){6-8}\cmidrule(lr){9-11}\cmidrule(lr){12-14}
    \textbf{Cell} & \textbf{Quadrant \& Causal Role} & \textbf{Share ($n$)} & $\Delta I$ & $\Delta J$ & \textbf{Share ($n$)} & $\Delta I$ & $\Delta J$ & \textbf{Share ($n$)} & $\Delta I$ & $\Delta J$ & \textbf{Share ($n$)} & $\Delta I$ & $\Delta J$ \\
    \midrule
    \textbf{Q1a} & Speak, $s_t^{\mathrm{w}}{>}\tau$, $I_0{=}1$ (Overlap kept) & 2.4\% (24) & $-3$ & $-2$ & 11.1\% (111) & $-69$ & $-18$ & 10.1\% (101) & $-36$ & $-13$ & 16.9\% (169) & $-5$ & $-5$ \\
    \textbf{Q1b} & Speak, $s_t^{\mathrm{w}}{>}\tau$, $I_0{=}0$ (\textbf{Speak rescue}) & 31.1\% (311) & $\mathbf{+101}$ & $\mathbf{+16}$ & 46.0\% (460) & $\mathbf{+164}$ & $\mathbf{+19}$ & 68.1\% (681) & $\mathbf{+45}$ & $\mathbf{+6}$ & 17.6\% (176) & $\mathbf{+64}$ & $\mathbf{+3}$ \\
    \textbf{Q2} & Speak, $s_t^{\mathrm{w}}{\le}\tau$ (Gate miss / bypass) & 66.5\% (665) & $+22$ & $+6$ & 42.9\% (429) & $-53$ & $-12$ & 21.8\% (218) & $+6$ & $+2$ & 65.5\% (655) & $+4$ & $-2$ \\
    \midrule
    \textbf{Q3} & Listen, $s_t^{\mathrm{w}}{>}\tau$ in-window (Wake FP)$^\dagger$ & 1.2\% (12) & $-5$ & $-4$ & 1.6\% (16) & $+4$ & $+3$ & 1.1\% (11) & $+1$ & $+2$ & 6.3\% (63) & $+2$ & $-1$ \\
    \textbf{Q4a} & Listen, $s_t^{\mathrm{w}}{\le}\tau$, $I_0{=}1$ (Listen kept) & 83.6\% (836) & $-2$ & $+5$ & 40.1\% (401) & $-1$ & $-19$ & 41.3\% (413) & $-7$ & $-18$ & 58.1\% (581) & $-13$ & $-11$ \\
    \textbf{Q4b} & Listen, $s_t^{\mathrm{w}}{\le}\tau$, $I_0{=}0$ (\textbf{Shield rescue}) & 15.2\% (152) & $\mathbf{+121}$ & $\mathbf{+94}$ & 58.3\% (583) & $\mathbf{+561}$ & $\mathbf{+328}$ & 57.6\% (576) & $\mathbf{+218}$ & $\mathbf{+149}$ & 35.6\% (356) & $\mathbf{+59}$ & $\mathbf{+56}$ \\
    \midrule
    \textbf{BC} & Backchannel (Unsupervised Native Pass) & 100.0\% (400) & $+8$ & $+4$ & 100.0\% (400) & $-9$ & $-1$ & 100.0\% (400) & $+4$ & $+1$ & 100.0\% (400) & $+1$ & $+4$ \\
    \midrule
    \textbf{Net} & \textbf{Closed-Loop Total (All 2,400 Clips)} & \textbf{2,400} & $\mathbf{+242}$ & $\mathbf{+119}$ & \textbf{2,400} & $\mathbf{+597}$ & $\mathbf{+300}$ & \textbf{2,400} & $\mathbf{+231}$ & $\mathbf{+129}$ & \textbf{2,400} & $\mathbf{+112}$ & $\mathbf{+44}$ \\
    \bottomrule
  \end{tabular*}}
\end{table}

\subsection{Ablations, Unseen Generalization, and Closed-Loop Safety}
\label{sec:ablations}

\paragraph{Bidirectional vs.\ Unidirectional Control on Moshi.}
Table~\ref{tab:main_results} directly compares \method{} (Yield-Only, locking \texttt{PAD} when $s_t > \tau_\alpha$ with no anti-stall nudge) against \method{} (Bidirectional) across all $2{,}291$ Moshi dialogues.
Yield-Only already improves Recover/Stop execution cleanly (Recover Joint: 10.5\% $\to$ 14.0\%; Stop Joint: 66.7\% $\to$ 88.9\%) while leaving Hold Floor untouched (32.3\%), confirming zero false-alarm degradation.
Adding the gate-conditioned Hold-Floor anti-stall nudge then unlocks the massive Hold-Floor jump (44.1\% $\to$ 80.2\% $I$, 32.3\% $\to$ 58.5\% Joint), directly verifying that opposite decoder polarities require symmetric state enforcement at the same readout boundary.

\paragraph{Listening-Side Readout Geometry Ablation.}
Table~\ref{tab:listen_arch_abl} compares five single-network geometries on MiniCPM-o~4.5 Partition~A ($N=720$, excluding unseen \emph{With Delay*}, \emph{Other-Directed*}, and \emph{Intra-Sentential*}).
Compressing all listening behaviors onto a single 1D scalar (double threshold $\tau_{\mathrm{lo}} / \tau_{\mathrm{hi}}$) degrades both zero-shot \emph{Other-Directed*} shield recall ($61.1\%$) and proactive interruption ($11.1\%$ on safety) because post-utterance turn completion (silence) and mid-utterance barge-in (active speech) pull the scalar in incompatible directions.
A 3-way softmax (\{\textsc{Hold}, \textsc{Shield}, \textsc{Speak}\}) recovers $100.0\%$ zero-shot \emph{Other-Directed*} recall via explicit class repulsion, yet still mixes \textsc{TurnTake} and \textsc{BargeIn} under one logit ($0.8850$ Speak AUROC).
Separating \textsc{TurnTake} from \textsc{BargeIn} inside one 4-primitive MLP resolves this geometric collision ($0.9857$ \textsc{Shield}, $100.0\%$ zero-shot \emph{Other-Directed*}, $0.9504$ \textsc{TurnTake}, $0.8794$ \textsc{BargeIn}, $88.9\%$ Help TPR at $0.0\%$ Wait/Turn-Taking FPR).

\begin{table}[htbp]
  \centering
  \caption{\textbf{Listening-Side Single-Network Geometry Ablation on MiniCPM-o~4.5 Partition~A ($N=720$, Unseen \emph{With Delay*}, \emph{Other-Directed*}, and \emph{Intra-Sentential*} Excluded from Gate Training and Normalization).}
  Every candidate uses a single lightweight readout over frozen $z_t=[h_t;\,h_t-h_{t-1}]$ with zero task-specific heads. All three unseen conditions are strictly excluded from gate weight training and channel-wise $(\bm{\mu},\bm{\sigma})$ estimation, while the 18 validation clips per condition remain in the validation pool for zero-shot AUROC/TPR monitoring and 1D scalar quantile calibration (Appendix~\ref{app:impl}). Separating \textsc{TurnTake} (post-utterance) from \textsc{BargeIn} (mid-utterance) inside one 4-primitive MLP eliminates the 1D/3-way geometric collision while maintaining $100.0\%$ zero-shot distractor recall.}
  \label{tab:listen_arch_abl}
  \setlength{\tabcolsep}{0pt}
  \renewcommand{\arraystretch}{1.15}
  \scriptsize
  \begin{tabular*}{\textwidth}{@{\extracolsep{\fill}} lcccccc @{}}
    \toprule
    \textbf{Single-Network Listening Head} & \makecell{\textbf{Out}\\\textbf{Dim}} & \makecell{\textbf{\textsc{Shield}}\\\textbf{AUROC}} & \makecell{\textbf{0-Shot OD*}\\\textbf{TPR@3\%}} & \makecell{\textbf{\textsc{TurnTake}}\\\textbf{AUROC}} & \makecell{\textbf{\textsc{BargeIn}}\\\textbf{AUROC}} & \makecell{\textbf{Help}\\\textbf{TPR@3\%}} \\
    \midrule
    Native \texttt{<|listen|>} Head & Native & 0.4674 & --- & 0.7169 & 0.2764 & --- \\
    1-Scalar Double-Threshold (MLP) & 1D & 0.9555 & 61.1\% & \multicolumn{2}{c}{0.8842 (merged Speak)} & 55.6\% \\
    Single 3-Way Softmax (MLP) & 3D & \textbf{0.9866} & \textbf{100.0\%} & \multicolumn{2}{c}{0.8850 (merged Speak)} & 66.7\% \\
    Single 4-Primitive (Linear) & 4D & 0.9782 & --- & 0.9357 & 0.8561 & --- \\
    \textbf{Single 4-Primitive (MLP, Ours)} & \textbf{4D} & 0.9857 & \textbf{100.0\%} & \textbf{0.9504} & \textbf{0.8794} & \textbf{88.9\%} \\
    \bottomrule
  \end{tabular*}
\end{table}

\paragraph{Zero-Shot Generalization to Strictly Unseen Conditions.}
Table~\ref{tab:unseen} isolates end-to-end closed-loop Joint accuracy across all \emph{six} DuplexAct conditions held out from training in \emph{both} folds: three Active-Speaker holdouts (\emph{Revise*} R5, \emph{Shift Topic*} R6, \emph{Wrap up*} H5) and three User-Speaking holdouts (\emph{With Delay*} T2, \emph{Other-Directed*} G2, \emph{Intra-Sentential*} W3).
Across all four paradigms, \method{} transfers zero-shot with large gains on unseen yield and distractor conditions---for example, Active-Speaker \emph{Shift Topic*} Joint jumps 52.8\% $\to$ 64.8\% on MiniCPM-o~4.5 and 34.1\% $\to$ 37.4\% on Lychee-FD~(13B), while User-Speaking zero-shot \emph{Other-Directed*} Joint leaps 33.0\% $\to$ 61.5\% on MiniCPM-o~4.5, 4.0\% $\to$ 50.5\% on Freeze-Omni, 14.5\% $\to$ 51.0\% on Moshi, and 20.0\% $\to$ 26.5\% on Lychee-FD~(13B)---demonstrating that causal latent gates capture general conversational turn-intent boundaries rather than memorized condition templates.

\begin{table}[htbp]
  \centering
  \caption{\textbf{Zero-Shot Generalization Across All Six Strictly Unseen DuplexAct Conditions (Excluded from Training in Both Folds).} Joint Full-Success Rate $J = I\times(S\mid I)$ (\%) for Base $\to$ +\method{} across all four paradigms.}
  \label{tab:unseen}
  \setlength{\tabcolsep}{0pt}
  \renewcommand{\arraystretch}{1.15}
  \scriptsize
  \begin{tabular*}{\textwidth}{@{\extracolsep{\fill}} l ccc ccc @{}}
    \toprule
    & \multicolumn{3}{c}{\textbf{Active-Speaker Holdouts ($J$, \%)}} & \multicolumn{3}{c}{\textbf{User-Speaking Holdouts ($J$, \%)}} \\
    \cmidrule(lr){2-4}\cmidrule(lr){5-7}
    \textbf{Backbone} & \textbf{Revise* (R5)} & \textbf{Shift Topic* (R6)} & \textbf{Wrap up* (H5)} & \textbf{With Delay* (T2)} & \textbf{Other-Dir.* (G2)} & \textbf{Intra-Sent.* (W3)} \\
    \midrule
    MiniCPM-o 4.5 & 38.4 $\to$ \textbf{47.5} & 52.8 $\to$ \textbf{64.8} & \textbf{24.3} $\to$ 20.3 & 22.0 $\to$ \textbf{23.5} & 33.0 $\to$ \textbf{61.5} & \textbf{65.5} $\to$ 65.0 \\
    Freeze-Omni   & \textbf{36.7} $\to$ 35.5 & 50.3 $\to$ \textbf{55.6} & 2.7 $\to$ \textbf{3.6} & 2.5 $\to$ \textbf{4.5} & 4.0 $\to$ \textbf{50.5} & 21.0 $\to$ \textbf{43.0} \\
    Moshi         & \textbf{12.9} $\to$ 8.1 & 18.4 $\to$ \textbf{20.4} & 24.2 $\to$ \textbf{27.3} & 2.5 $\to$ \textbf{3.0} & 14.5 $\to$ \textbf{51.0} & 25.0 $\to$ \textbf{26.5} \\
    Lychee-FD 13B & 24.2 $\to$ 24.2 & 34.1 $\to$ \textbf{37.4} & 3.0 $\to$ \textbf{7.9} & 9.5 $\to$ 9.5 & 20.0 $\to$ \textbf{26.5} & \textbf{38.0} $\to$ 37.0 \\
    \bottomrule
  \end{tabular*}
\end{table}

\begin{figure}[htbp]
  \centering
  \includegraphics[width=\textwidth]{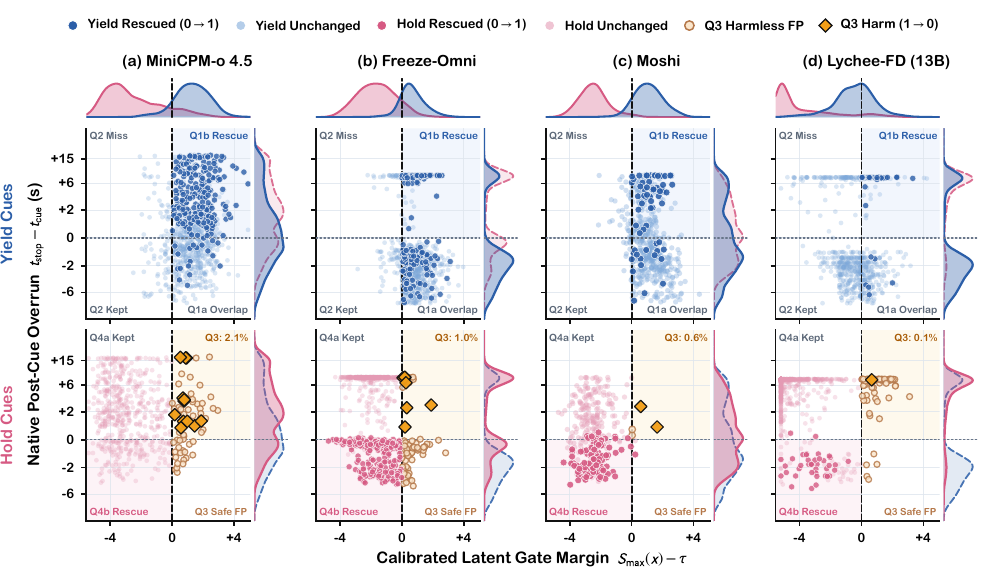}
  \caption{\textbf{Active-Speaker Closed-Loop Four-Quadrant Representation--Execution Scatter Across Four Paradigms.}
  Each point is an out-of-fold active-speaker dialogue across (a)~MiniCPM-o~4.5 ($n=1{,}490$), (b)~Freeze-Omni ($n=1{,}931$), (c)~Moshi ($n=869$), and (d)~Lychee-FD~(13B, $n=1{,}310$), plotted by its calibrated latent gate margin $S_{\max}(x)-\tau$ (horizontal axis; dashed $x=0$ separates Gate Quiet $s_t\le\tau$ vs.\ Gate Fires $s_t>\tau$) and native post-cue overrun $t_{\mathrm{stop}}-t_{\mathrm{cue}}$ (vertical $\operatorname{arcsinh}$-scaled axis in seconds; dotted $y=0$ marks stopping by $t_{\mathrm{cue}}$).
  Splitting \textbf{Yield Cues (top row)} and \textbf{Hold Cues (bottom row)} gives every regime in Table~\ref{tab:quadrant_closed_loop} an unoccluded quadrant: Q2 gate misses/bypasses (top-left), Q1b Yield rescues (top-right blue), Q1a overlaps (bottom-right of top row), Q4a kept Holds (top-left of bottom row), Q4b Hold rescues (bottom-left rose), and Q3 Hold false alarms (right half of bottom row: harmless/already-failed FPs as bronze rings vs.\ newly broken Holds as amber diamonds: 2.1\%, 1.0\%, 0.6\%, 0.1\%).}
  \label{fig:quadrant_closed_loop}
\end{figure}

\paragraph{Closed-Loop Four-Quadrant Diagnostic Across Gate and Decoder Regimes.}
To separate genuine execution rescues from native overlaps and false alarms, we pair a continuous 2D representation-vs-execution scatter diagnostic (Figure~\ref{fig:quadrant_closed_loop}) with a complete paired causal ledger across all four backbones (Table~\ref{tab:quadrant_closed_loop}).
Along the horizontal axis (top marginal KDEs), all four frozen latent gates separate Yield ($s_t > \tau_\alpha$) from Hold ($s_t \le \tau_\alpha$) around zero; along the vertical axis (right marginal KDEs), native post-cue speech overrun $t_{\mathrm{stop}}-t_{\mathrm{cue}}$ collapses vertically across all four backbones, exposing four distinct pathologies: MiniCPM-o~4.5 drones persistently past cue end (under-yielding), Freeze-Omni splits sharply between $0.19\text{s}$ blind Silero VAD cutoffs ($y<0$) and an unyielding $+8\text{s}$ cap ceiling, Moshi drifts diffusely around $y=0$, and Lychee-FD~(13B) drops Hold clips impulsively below $y=0$.

Decomposing every paired clip across all six gate--decoder cells in Table~\ref{tab:quadrant_closed_loop} closes the causal loop:
\textbf{(i) Yield rescue vs.\ overlap (Q1b vs.\ Q1a):} When the gate fires on Yield cues ($s_t > \tau_\alpha$), native decoders fail Recover Interactiveness on 47.3\% / 35.5\% / 58.4\% of triggered clips on MiniCPM-o~4.5 / Freeze-Omni / Moshi (cutting median triggered lag by $-34\%$, 2.65s $\to$ 1.75s on MiniCPM, and $-29\%$, 1.89s $\to$ 1.34s on Moshi).
\method{} rescues 278/336 (82.7\%, Joint $0\to 154$) of Q1b failures on MiniCPM-o~4.5, 236/329 (71.7\%, Joint $0\to 108$) on Freeze-Omni, 70/227 (Joint $0\to 32$; Direct Stop Joint 66.0\% $\to$ 87.2\% on $n=47$) on Moshi, and 33/48 on Lychee-FD~(13B), while retaining 88.1\% / 87.5\% / 68.6\% / 92.5\% of Q1a overlap yields.
\textbf{(ii) Gate misses (Q2):} When $s_t \le \tau_\alpha$ on Yield cues, zero-intervention bypass preserves 76/76 ($100.0\%$) native yields on MiniCPM-o~4.5 and 40/43 ($93.0\%$) on Moshi, whereas on Freeze-Omni and Lychee-FD hold-shielding explicitly trades a subset of Q2 impulsive cutoffs in exchange for Q4b Hold rescue.
\textbf{(iii) Unnecessary gate fires on Hold cues (Q3):} Newly broken Holds ($1\to 0$, amber diamonds in Figure~\ref{fig:quadrant_closed_loop}) remain tightly bounded across all four paradigms: \textbf{12 (2.1\%)} on MiniCPM-o~4.5, \textbf{8 (1.0\%)} on Freeze-Omni (where 71 were already killed by blind VAD), \textbf{2 (0.6\%)} on Moshi, and \textbf{1 (0.1\%)} on Lychee-FD~(13B).
\textbf{(iv) Hold-Floor rescue (Q4a/Q4b):} In the quiet regime ($s_t \le \tau_\alpha$), \method{} preserves Q4a Holds while rescuing 319/336 (94.9\%, Joint $0\to 183$) on Freeze-Omni, 120/180 (66.7\%, Joint $0\to 84$) on Moshi, and 41/88 (46.6\%, Joint $0\to 35$) on Lychee-FD~(13B), delivering net Active-Speaker Joint gains across all four backbones (\textbf{+109}, \textbf{+236}, \textbf{+107}, and \textbf{+29} clips).

\begin{table}[htbp]
  \centering
  \caption{\textbf{Active-Speaker Closed-Loop Four-Quadrant Causal Ledger Across All Four Paradigms} ($N_{\mathrm{MC}}=1{,}490$, $N_{\mathrm{FO}}=1{,}931$, $N_{\mathrm{MO}}=869$, $N_{\mathrm{LY}}=1{,}310$). Paired with Figure~\ref{fig:quadrant_closed_loop}, this ledger accounts for 100\% of paired active-speaker clips across all gate--decoder regimes ($I_0$: baseline Interactiveness), reporting within-class share (Yield for Q1a/Q1b/Q2; Hold for Q3/Q4a/Q4b), net Interactiveness flips ($\Delta I$), and net GPT-5.4 Joint flips ($\Delta J$). Gains stem overwhelmingly from rescuing Q1b (under-yielding) and Q4b (over-yielding), while Q3 newly broken Holds stay at $0.1\%$--$2.1\%$.}
  \label{tab:quadrant_closed_loop}
  \setlength{\tabcolsep}{0pt}
  \renewcommand{\arraystretch}{1.15}
  {\fontsize{6.3pt}{7.6pt}\selectfont
  \begin{tabular*}{\textwidth}{@{\extracolsep{\fill}} ll rrr rrr rrr rrr @{}}
    \toprule
    & & \multicolumn{3}{c}{\textbf{MiniCPM-o 4.5}} & \multicolumn{3}{c}{\textbf{Freeze-Omni}} & \multicolumn{3}{c}{\textbf{Moshi}} & \multicolumn{3}{c}{\textbf{Lychee-FD (13B)}} \\
    \cmidrule(lr){3-5}\cmidrule(lr){6-8}\cmidrule(lr){9-11}\cmidrule(lr){12-14}
    \textbf{Cell} & \textbf{Quadrant \& Causal Role} & \textbf{Share ($n$)} & $\Delta I$ & $\Delta J$ & \textbf{Share ($n$)} & $\Delta I$ & $\Delta J$ & \textbf{Share ($n$)} & $\Delta I$ & $\Delta J$ & \textbf{Share ($n$)} & $\Delta I$ & $\Delta J$ \\
    \midrule
    \textbf{Q1a} & Yield, $s_t{>}\tau$, $I_0{=}1$ (Overlap kept) & 49.0\% (444) & $-53$ & $-30$ & 63.7\% (729) & $-91$ & $-41$ & 38.3\% (207) & $-65$ & $-9$ & 30.0\% (186) & $-14$ & $+11$ \\
    \textbf{Q1b} & Yield, $s_t{>}\tau$, $I_0{=}0$ (\textbf{Yield rescue}) & 37.1\% (336) & $\mathbf{+278}$ & $\mathbf{+154}$ & 28.7\% (329) & $\mathbf{+236}$ & $\mathbf{+108}$ & 42.0\% (227) & $\mathbf{+70}$ & $\mathbf{+32}$ & 7.7\% (48) & $\mathbf{+33}$ & $\mathbf{+9}$ \\
    \textbf{Q2} & Yield, $s_t{\le}\tau$ (Gate miss / bypass)$^\star$ & 13.9\% (126) & $0$ & $0$ & 7.6\% (87) & $-42$ & $-19$ & 19.8\% (107) & $-1$ & $0$ & 62.3\% (387) & $-38$ & $-13$ \\
    \midrule
    \textbf{Q3} & Hold, $s_t{>}\tau$ (Gate FP; break)$^\dagger$ & 11.5\% (67) & $-11$ & $-15$ & 11.2\% (88) & $+31$ & $+2$ & 1.2\% (4) & $-2$ & $-1$ & 9.0\% (62) & $+1$ & $+1$ \\
    \textbf{Q4a} & Hold, $s_t{\le}\tau$, $I_0{=}1$ (Hold kept) & 60.8\% (355) & $0$ & $0$ & 46.1\% (362) & $0$ & $+3$ & 43.9\% (144) & $-2$ & $+1$ & 78.2\% (539) & $-1$ & $-14$ \\
    \textbf{Q4b} & Hold, $s_t{\le}\tau$, $I_0{=}0$ (\textbf{Hold rescue}) & 27.7\% (162) & $0$ & $0$ & 42.7\% (336) & $\mathbf{+319}$ & $\mathbf{+183}$ & 54.9\% (180) & $\mathbf{+120}$ & $\mathbf{+84}$ & 12.8\% (88) & $\mathbf{+41}$ & $\mathbf{+35}$ \\
    \midrule
    \textbf{Net} & \textbf{Closed-Loop Total (100\% Clips)} & \textbf{1{,}490} & $\mathbf{+214}$ & $\mathbf{+109}$ & \textbf{1{,}931} & $\mathbf{+453}$ & $\mathbf{+236}$ & \textbf{869} & $\mathbf{+120}$ & $\mathbf{+107}$ & \textbf{1{,}310} & $\mathbf{+22}$ & $\mathbf{+29}$ \\
    \bottomrule
  \end{tabular*}}
  \par\vspace{3pt}
  \noindent\parbox{\textwidth}{\scriptsize $^\star$On Q2 (gate miss), zero-intervention bypass preserves $76/76$ ($100.0\%$) native yields on MiniCPM-o~4.5 and $40/43$ ($93.0\%$) on Moshi; on Freeze-Omni and Lychee-FD, shielding blind VAD / impulsive \texttt{<|sl|>} trades $43$ and $42$ native cuts respectively. $^\dagger$On Q3 (Hold false alarms, $s_t>\tau$), newly broken Holds ($1\to 0$) number only \textbf{12} ($2.1\%$ of Hold) on MiniCPM-o~4.5, \textbf{8} ($1.0\%$, net $\Delta I=+31$) on Freeze-Omni, \textbf{2} ($0.6\%$) on Moshi, and \textbf{1} ($0.1\%$) on Lychee-FD~(13B). Note: Table~\ref{tab:quadrant_closed_loop} and Figure~\ref{fig:quadrant_closed_loop} include 100\% of paired dialogues where \emph{both} Base and \method{} are speaking at cue onset ($1{,}490 / 1{,}931 / 869 / 1{,}310$), whereas Table~\ref{tab:main_results} evaluates all Base-applicable valid pairs ($1{,}490 / 1{,}937 / 869 / 1{,}338$), conservatively counting the $6$ Freeze-Omni and $28$ Lychee-FD onset-silent \method{} rows as $I=0$.}
\end{table}

\paragraph{Risk-Budget Sensitivity.}
Tightening the validation false-alarm budget $\alpha$ shifts cleanly along the precision--recall frontier (Appendix Table~\ref{tab:app_ablation}): on MiniCPM-o~4.5, stricter $\alpha=0.0\%$ (zero validation false alarms) still captures the bulk of Recover gains while raising Hold-Floor non-trigger preservation even closer to $100\%$; on Freeze-Omni, comparing $\alpha=3.5\%$ vs.\ $\alpha=1.5\%$ exposes the same smooth tradeoff.

\subsection{Control Timing Decoupling vs.\ Frozen Semantic Boundary: Root-Cause Analysis of Weaknesses}
\label{sec:failures}
Evaluating all $4 \times 2 = 8$ full-scale DuplexAct cells exposes both where decoding-time gating succeeds decisively and where it hits hard structural limits. Rather than attributing shortfalls to benchmark quirks, we trace every observed weakness to its underlying mechanism:
\begin{itemize}[leftmargin=1.4em,itemsep=2pt,topsep=2pt]
  \item \textbf{Timing Control Decoupling ($I$) vs.\ Frozen Semantic Generation Boundary ($S\mid I$):}
  \method{} cleanly decouples \emph{when} to speak or yield ($I$) from surface decoding inertia, yet keeping backbone weights frozen leaves \emph{what} the model says ($S\mid I$) strictly bounded by its pretrained generation policy.
  This separation is starkest on User-Speaking \emph{Interrupt-User} (urgent mid-utterance help and safety hazards): under our causal protocol (Appendix~\ref{app:iu_audit}), \method{} lifts causal timing Interactiveness $I$ dramatically on MiniCPM-o~4.5 (2.8\% $\to$ 26.0\%, $9.3\times$) and Lychee-FD~(13B) (10.0\% $\to$ 23.2\%, $2.3\times$) and improves both $S\mid I$ and Joint $J$ across \emph{all four} backbones, yet conditional semantic adherence $S\mid I$ still caps at $3.2\%$--$15.4\%$ (MiniCPM 15.4\%, Freeze-Omni 10.3\%, Moshi 14.3\%, Lychee-FD 3.2\%), bounding causal Joint accuracy at $0.2\%$--$4.0\%$.
  Inspecting transcripts confirms the root cause: when woken mid-sentence by a forced $\textsc{Listen}\!\to\!\textsc{Speak}$ transition, frozen spoken LMs lack pretrained proactive intervention habits and instead emit generic continuations or polite acknowledgments rather than concrete safety warnings or corrective help.
  The same frozen semantic ceiling explains why Moshi's Active-Speaker Respond-and-Recover Joint accuracy reaches only 13.1\% despite $0.995$ latent AUROC (Moshi's compact audio-native LM exhibits native $S\mid I = $ 25.9\%), and why Turn-Taking $S\mid I$ drops modestly when \method{} forces earlier entry on models trained to answer only after longer trailing silence (e.g., Freeze-Omni Turn-Taking $S\mid I$: 35.5\% $\to$ 16.9\%). Closing these $S\mid I$ deficits requires post-training the generation policy itself, not merely repairing the readout gate.
  \item \textbf{Symmetric Blind-Trigger Trade-Offs (Freeze-Omni) and Conservative Hold-Shield Trade-Offs (Lychee-FD):}
  Replacing an overly trigger-happy native heuristic with a semantic gate produces genuine regressions on metrics that blind triggers win by accident.
  On Freeze-Omni, disabling blind Silero VAD (Active-Speaker) and the dead \texttt{predictor\_head} (User-Speaking) unlocks massive gains on Hold Floor ($+24.0$~pp $J$), Ignore ($+45.8$~pp $J$), and Wait ($+21.5$~pp $J$), eliminates $45.2$~pp of premature Interrupt-User chatter while flipping causal Interrupt $J$ from $0.0\%\to 1.0\%$ (Appendix~\ref{app:iu_audit}), and trades genuine blind-trigger margin strictly on Active-Speaker Direct Stop (89.5\% $\to$ 77.6\% $J$) and early-chatter Turn-Taking \emph{With Overlap} ($J$: $-8.5$~pp).
  Similarly, on Lychee-FD~(13B) Active-Speaker, shielding impulsive $0.40\text{s}$ \texttt{<|sl|>} yields rescues Hold Floor ($I$: $+5.7$~pp, $p<10^{-4}$; \emph{Other-Directed} $J$: $+12.5$~pp) and lifts conditional adherence on both Direct Stop ($+6.2$~pp $S\mid I$) and Recover ($+3.6$~pp $S\mid I$), but conservative hold shielding simultaneously reduces Recover $I$ by $-6.2$~pp on the strict paired intersection ($p=0.0014$), limiting net Recover Joint gain to $+0.5$~pp.
  \item \textbf{Physical Chunk-Grid Quantization Ceiling:}
  On $1.0\text{s}$ chunk-interleaved MiniCPM-o~4.5, DuplexAct's $[0, 0.5\text{s}]$ \emph{Take Turn Immediately} deadline imposes a hard physical ceiling: whenever a user utterance terminates in the first half of a $1.0\text{s}$ chunk, the backbone cannot observe the turn end until the chunk boundary ($>0.5\text{s}$ later), capping MiniCPM's immediate turn-taking rate at $3.5\%$ regardless of latent probe accuracy ($0.950$ AUROC). Finer-cadence backbones ($80\text{ms}$ Moshi, $160\text{ms}$ Freeze-Omni, $400\text{ms}$ Lychee-FD) do not hit this quantization wall.
  \item \textbf{Pragmatic Ambiguity (\emph{Wrap up*}) and Weak Latent Separability (\emph{Backchannel}):}
  Active-speaker \emph{Wrap up*} (``keep it brief'') couples an imperative user directive with a Hold-Floor ground-truth label; on MiniCPM-o~4.5, the yield gate interprets forceful directives as barge-in, causing a real $-4.0$~pp Joint drop on H5 ($24.3\% \to 20.3\%$, $p=0.250$; whereas Freeze-Omni, Moshi, and Lychee-FD improve on H5).
  During user speech, optional short vocal acknowledgments (\emph{Backchannel}) exhibit weak frozen-latent separability ($0.674$ AUROC on MiniCPM-o~4.5 vs.\ $0.850$--$0.999$ on \textsc{Shield}/\textsc{TurnTake}/\textsc{BargeIn}), reflecting genuine pragmatic optionality rather than decoding inertia; \method{} accordingly leaves \emph{Backchannel} in \textsc{Native Pass} rather than forcing spurious acknowledgments.
\end{itemize}

\section{Conclusion and Limitations}
\label{sec:conclusion}

We identified and quantified a universal \textbf{Representation--Execution Gap} in full-duplex spoken dialogue across four architectural paradigms (MiniCPM-o~4.5, Freeze-Omni, Moshi, and 13B Lychee-FD) and both conversational phases (Model-Speaking and User-Speaking).
Frozen hidden states already separate genuine turn transitions from distractions with $0.911$--$0.995$ AUROC during model speech and $0.850$--$0.999$ AUROC during user speech, yet native surface decoders project this awareness into opposite, phase-inverting execution failures.
To close this gap without modifying backbone weights, we introduced \textbf{\method{}}, a frozen-backbone closed-loop controller pairing one lightweight latent classifier per dialogue phase---a 2-class speaking gate $f_{\mathrm{spk}}$ and a 4-primitive listening gate $f_{\mathrm{lst}}$---with unified validation selection and risk calibration, symmetric phase stabilizers, and architecture-native $\textsc{Speak}\!\leftrightarrow\!\textsc{Listen}$ mounting.
Across all $4{,}691$ DuplexAct dialogues and all four backbones ($8/8$ full out-of-fold cells, $18{,}764$ paired dialogues), \method{} lifts Active-Speaker Recover across all four backbones ($+0.5$ to $+14.1$ pp; up to $-33\%$ Stop Lag), Direct Stop by up to $+18.5$ pp, Hold Floor by $+2.9$ to $+25.6$ pp on over-yielding backbones, and User-Speaking overall Joint accuracy across all four backbones ($+1.8$ to $+12.5$ pp; $+10.5$ to $+45.8$ pp on Ignore; up to $-82\%$ Entry Error), transfers zero-shot to six unseen pragmatic conditions, and explicitly delineates the boundary between control-timing decoupling ($I$) and each frozen model's semantic generation capacity ($S\mid I$).
Moreover, Lychee-FD's decoupled 4-layer Transformer control decoder offers natural converse validation: narrowing the latent--native gap at training time yields a strong Active-Speaker baseline with modest gating headroom, whereas partially aligned or unaligned User-Speaking cues re-open a $32.3$--$59.7$-point gap where \method{} immediately restores $12/12$ non-negative timing gains---confirming that the representation--decoding interface is the decisive bottleneck for full-duplex control.

\paragraph{Limitations.}
First, because \method{} freezes all backbone weights and only governs discrete $\textsc{Speak}\!\leftrightarrow\!\textsc{Listen}$ transitions, it cannot endow a model with missing semantic generation habits---most visibly proactive mid-utterance \emph{Interrupt-User} interventions ($S\mid I \le 15.4\%$ even after fixing benchmark truncation) and low-capacity audio-native recovery reasoning; pairing decoding-time gating with targeted semantic post-training is a natural next step.
Second, replacing blind energy/head heuristics introduces real operating-point trade-offs (e.g., Freeze-Omni blind-cutoff Direct Stop and overlap turn-taking; Lychee-FD Active-Speaker Recover $I$), while coarse $1.0\text{s}$ chunking imposes a physical latency floor on sub-$0.5\text{s}$ turn-taking.
Third, ambiguous or optional cues (\emph{Wrap up*}, \emph{Backchannel}), multi-party ($>2$ overlapping speakers) conversations, and multilingual acoustic settings remain open directions for future work.

\FloatBarrier
\bibliography{references}

@article{cui2026minicpmo,
  title     = {{MiniCPM-o 4.5}: Towards Real-Time Full-Duplex Omni-Modal Interaction},
  author    = {Cui, Junbo and Xu, Bokai and Wang, Chongyi and Yu, Tianyu and Sun, Weiyue and Xu, Yingjing and Wang, Tianran and He, Zhihui and Ma, Wenshuo and Cai, Tianchi and Gui, Jiancheng and Zhang, Luoyuan and Sun, Xian and Huang, Fuwei and Chen, Moye and Liu, Changlin and Liu, Hanyu and Wang, Ziyang and Gui, Qingxin and Han, Qingzhe and Wen, Yuyang and Liu, Huiping and Wang, Rongkang and Zhang, Yaqi and Wei, Hongliang and Chen, Chi and Li, You and Fang, Kechen and Zhou, Jie and Li, Yuxuan and Zeng, Guoyang and Xiao, Chaojun and Lin, Yankai and Han, Xu and Sun, Maosong and Liu, Zhiyuan and Yao, Yuan},
  journal   = {arXiv preprint arXiv:2604.27393},
  year      = {2026}
}

@inproceedings{wang2025freezeomni,
  title     = {{Freeze-Omni}: A Smart and Low Latency Speech-to-Speech Dialogue Model with Frozen {LLM}},
  author    = {Wang, Xiong and Li, Yangze and Fu, Chaoyou and Zhang, Yike and Shen, Yunhang and Xie, Lei and Li, Ke and Sun, Xing and Ma, Long},
  booktitle = {Proceedings of the 42nd International Conference on Machine Learning (ICML)},
  series    = {Proceedings of Machine Learning Research},
  volume    = {267},
  pages     = {63345--63354},
  year      = {2025}
}

@article{defossez2024moshi,
  title     = {Moshi: A Speech-Text Foundation Model for Real-Time Dialogue},
  author    = {D{\'e}fossez, Alexandre and Mazar{\'e}, Laurent and Orsini, Manu and Royer, Am{\'e}lie and P{\'e}rez, Patrick and J{\'e}gou, Herv{\'e} and Grave, Edouard and Zeghidour, Neil},
  journal   = {arXiv preprint arXiv:2410.00037},
  year      = {2024}
}

@inproceedings{liu2026lycheefd,
  title     = {Hierarchical Acoustic-Semantic Modeling: Modality Separation and Semantic Coherence for Full-Duplex {SLMs}},
  author    = {Liu, Zhenyu and Zhang, Xuanyu and Li, Yunxin and Teng, Qixun and Jiang, Shenyuan and Chen, Haolan and Zhao, Minjun and Meng, Fanbo and Xu, Yu and He, Yancheng and Hu, Baotian and Li, Haizhou and Zhang, Min},
  booktitle = {Proceedings of the 64th Annual Meeting of the Association for Computational Linguistics (Volume 1: Long Papers)},
  pages     = {9264--9280},
  year      = {2026}
}

@inproceedings{zhang2025omniflatten,
  title     = {{OmniFlatten}: An End-to-End {GPT} Model for Seamless Voice Conversation},
  author    = {Zhang, Qinglin and Cheng, Luyao and Deng, Chong and Chen, Qian and Wang, Wen and Zheng, Siqi and Liu, Jiaqing and Yu, Hai and Tan, Chaohong and Du, Zhihao and Zhang, Shiliang},
  booktitle = {Proceedings of the 63rd Annual Meeting of the Association for Computational Linguistics (ACL)},
  pages     = {14570--14580},
  year      = {2025}
}

@inproceedings{ma2025lslm,
  title     = {Language Model Can Listen While Speaking},
  author    = {Ma, Ziyang and Song, Yakun and Du, Chenpeng and Cong, Jian and Chen, Zhuo and Wang, Yuping and Wang, Yuxuan and Chen, Xie},
  booktitle = {Proceedings of the AAAI Conference on Artificial Intelligence (AAAI)},
  volume    = {39},
  pages     = {24831--24839},
  year      = {2025}
}

@inproceedings{veluri2024syncllm,
  title     = {Beyond Turn-Based Interfaces: Synchronous {LLMs} as Full-Duplex Dialogue Agents},
  author    = {Veluri, Bandhav and Peloquin, Benjamin N. and Yu, Bokai and Gong, Hongyu and Gollakota, Shyamnath},
  booktitle = {Proceedings of the 2024 Conference on Empirical Methods in Natural Language Processing (EMNLP)},
  pages     = {21390--21402},
  year      = {2024}
}

@inproceedings{fu2025vita15,
  title     = {{VITA-1.5}: Towards {GPT-4o} Level Real-Time Vision and Speech Interaction},
  author    = {Fu, Chaoyou and Lin, Haojia and Wang, Xiong and Zhang, Yi-Fan and Shen, Yunhang and Liu, Xiaoyu and Cao, Haoyu and Long, Zuwei and Gao, Heting and Li, Ke and Ma, Long and Zheng, Xiawu and Ji, Rongrong and Sun, Xing and Shan, Caifeng and He, Ran},
  booktitle = {Advances in Neural Information Processing Systems (NeurIPS)},
  year      = {2025}
}

@article{fu2024vita,
  title     = {{VITA}: Towards Open-Source Interactive Omni Multimodal {LLM}},
  author    = {Fu, Chaoyou and Lin, Haojia and Long, Zuwei and Shen, Yunhang and Dai, Yuhang and Zhao, Meng and Zhang, Yi-Fan and Dong, Shaoqi and Li, Yangze and Wang, Xiong and Cao, Haoyu and Yin, Di and Ma, Long and Zheng, Xiawu and Ji, Rongrong and Wu, Yunsheng and He, Ran and Shan, Caifeng and Sun, Xing},
  journal   = {arXiv preprint arXiv:2408.05211},
  year      = {2024}
}

@inproceedings{fang2025llamaomni,
  title     = {{LLaMA-Omni}: Seamless Speech Interaction with Large Language Models},
  author    = {Fang, Qingkai and Guo, Shoutao and Zhou, Yan and Ma, Zhengrui and Zhang, Shaolei and Feng, Yang},
  booktitle = {International Conference on Learning Representations (ICLR)},
  year      = {2025}
}

@inproceedings{chen2025slamomni,
  title     = {{SLAM-Omni}: Timbre-Controllable Voice Interaction System with Single-Stage Training},
  author    = {Chen, Wenxi and Ma, Ziyang and Yan, Ruiqi and Liang, Yuzhe and Li, Xiquan and Xu, Ruiyang and Niu, Zhikang and Zhu, Yanqiao and Yang, Yifan and Liu, Zhanxun and Yu, Kai and Hu, Yuxuan and Li, Jinyu and Lu, Yan and Liu, Shujie and Chen, Xie},
  booktitle = {Findings of the Association for Computational Linguistics: ACL 2025},
  pages     = {2262--2282},
  year      = {2025}
}

@article{xu2025qwen25omni,
  title     = {{Qwen2.5-Omni} Technical Report},
  author    = {Xu, Jin and Guo, Zhifang and He, Jinzheng and Hu, Hangrui and He, Ting and Bai, Shuai and Chen, Keqin and Wang, Jialin and Fan, Yang and Dang, Kai and Zhang, Bin and Wang, Xiong and Chu, Yunfei and Lin, Junyang},
  journal   = {arXiv preprint arXiv:2503.20215},
  year      = {2025}
}

@article{liao2025flexduo,
  title     = {{FlexDuo}: A Pluggable System for Enabling Full-Duplex Capabilities in Speech Dialogue Systems},
  author    = {Liao, Borui and Xu, Yulong and Ou, Jiao and Yang, Kaiyuan and Jian, Weihua and Wan, Pengfei and Zhang, Di},
  journal   = {arXiv preprint arXiv:2502.13472},
  year      = {2025}
}

@article{chen2025minmo,
  title     = {{MinMo}: A Multimodal Large Language Model for Seamless Voice Interaction},
  author    = {Chen, Qian and Chen, Yafeng and Chen, Yanni and Chen, Mengzhe and Chen, Yingda and Deng, Chong and Du, Zhihao and Gao, Ruize and Gao, Changfeng and Gao, Zhifu and Li, Yabin and Lv, Xiang and Liu, Jiaqing and Luo, Haoneng and Ma, Bin and Ni, Chongjia and Shi, Xian and Tang, Jialong and Wang, Hui and Wang, Hao and Wang, Wen and Wang, Yuxuan and Xu, Yunlan and Yu, Fan and Yan, Zhijie and Yang, Yexin and Yang, Baosong and Yang, Xian and Yang, Guanrou and Zhao, Tianyu and Zhang, Qinglin and Zhang, Shiliang and Zhao, Nan and Zhang, Pei and Zhang, Chong and Zhou, Jinren},
  journal   = {arXiv preprint arXiv:2501.06282},
  year      = {2025}
}

@article{zeng2024glm4voice,
  title     = {{GLM-4-Voice}: Towards Intelligent and Human-Like End-to-End Spoken Chatbot},
  author    = {Zeng, Aohan and Du, Zhengxiao and Liu, Mingdao and Wang, Kedong and Jiang, Shengmin and Zhao, Lei and Dong, Yuxiao and Tang, Jie},
  journal   = {arXiv preprint arXiv:2412.02612},
  year      = {2024}
}

@inproceedings{wu2025aligning,
  title     = {Aligning Spoken Dialogue Models from User Interactions},
  author    = {Wu, Anne and Mazar{\'e}, Laurent and Zeghidour, Neil and D{\'e}fossez, Alexandre},
  booktitle = {Proceedings of the 42nd International Conference on Machine Learning (ICML)},
  series    = {Proceedings of Machine Learning Research},
  volume    = {267},
  pages     = {67476--67498},
  year      = {2025}
}

@inproceedings{wu2026silentthought,
  title     = {The Silent Thought: Modeling Internal Cognition in Full-Duplex Spoken Dialogue Models via Latent Reasoning},
  author    = {Wu, Donghang and Zhang, Tianyu and Li, Yuxin and Liu, Hexin and Chen, Chen and Chng, Eng Siong and Bengio, Yoshua},
  booktitle = {Proceedings of the 43rd International Conference on Machine Learning (ICML)},
  year      = {2026}
}

@inproceedings{wang2026multitalk,
  title     = {{MultiTalk}: Scaling Full-Duplex Speech Models to Long, Multi-Party, Bilingual Conversation},
  author    = {Wang, Ke and Ren, Houxing and Lu, Zimu and Yang, Yunqiao and Zong, Zhuofan and Zhan, Mingjie and Li, Hongsheng},
  booktitle = {Advances in Neural Information Processing Systems (NeurIPS)},
  year      = {2026}
}

@article{nguyen2023dgslm,
  title     = {Generative Spoken Dialogue Language Modeling},
  author    = {Nguyen, Tu Anh and Kharitonov, Eugene and Copet, Jade and Adi, Yossi and Hsu, Wei-Ning and Elkahky, Ali and Tomasello, Paden and Algayres, Robin and Sagot, Beno{\^i}t and Mohamed, Abdelrahman and Dupoux, Emmanuel},
  journal   = {Transactions of the Association for Computational Linguistics (TACL)},
  volume    = {11},
  pages     = {250--266},
  year      = {2023}
}

@inproceedings{tang2024salmonn,
  title     = {{SALMONN}: Towards Generic Hearing Abilities for Large Language Models},
  author    = {Tang, Changli and Yu, Wenyi and Sun, Guangzhi and Chen, Xianzhao and Tan, Tian and Li, Wei and Lu, Lu and Ma, Zejun and Zhang, Chao},
  booktitle = {International Conference on Learning Representations (ICLR)},
  year      = {2024}
}

@inproceedings{zhang2023speechgpt,
  title     = {{SpeechGPT}: Empowering Large Language Models with Intrinsic Cross-Modal Conversational Abilities},
  author    = {Zhang, Dong and Li, Shimin and Zhang, Xin and Zhan, Jun and Wang, Pengyu and Zhou, Yaqian and Qiu, Xipeng},
  booktitle = {Findings of the Association for Computational Linguistics: EMNLP 2023},
  pages     = {15757--15773},
  year      = {2023}
}

@article{rubenstein2023audiopalm,
  title     = {{AudioPaLM}: A Large Language Model That Can Speak and Listen},
  author    = {Rubenstein, Paul K. and Asawaroengchai, Chulayuth and Nguyen, Duc Dung and Bapna, Ankur and Borsos, Zal{\'a}n and de Chaumont Quitry, F{\'e}lix and Chen, Peter and El Badawy, Dalia and Han, Wei and Kharitonov, Eugene and Muckenhirn, Hannah and Padfield, Dirk and Qin, James and Rozenberg, Danny and Sainath, Tara and Schalkwyk, Johan and Sharifi, Matt and Tadmor Ramanovich, Michelle and Tagliasacchi, Marco and Tudor, Alexandru and Velimirovi{\'c}, Mihajlo and Vincent, Damien and Yu, Jiahui and Wang, Yongqiang and Zayats, Vicky and Zeghidour, Neil and Zhang, Yu and Zhang, Zhishuai and Zilka, Lukas and Frank, Christian},
  journal   = {arXiv preprint arXiv:2306.12925},
  year      = {2023}
}

@article{chu2024qwen2audio,
  title     = {{Qwen2-Audio} Technical Report},
  author    = {Chu, Yunfei and Xu, Jin and Yang, Qian and Wei, Haojie and Wei, Xipin and Guo, Zhifang and Leng, Yichong and Lv, Yuanjun and He, Jinzheng and Lin, Junyang and Zhou, Chang and Zhou, Jingren},
  journal   = {arXiv preprint arXiv:2407.10759},
  year      = {2024}
}

@article{du2024cosyvoice2,
  title     = {{CosyVoice 2}: Scalable Streaming Speech Synthesis with Large Language Models},
  author    = {Du, Zhihao and Wang, Yuxuan and Chen, Qian and Shi, Xian and Lv, Xiang and Zhao, Tianyu and Gao, Zhifu and Yang, Yexin and Gao, Changfeng and Wang, Hui and Yu, Fan and Liu, Huadai and Sheng, Zhengyan and Gu, Yue and Deng, Chong and Wang, Wen and Zhang, Shiliang and Yan, Zhijie and Zhou, Jingren},
  journal   = {arXiv preprint arXiv:2412.10117},
  year      = {2024}
}

@article{dong2026duplexact,
  title     = {{DuplexAct}: How Interactive Are Frontier Full-Duplex Spoken Language Models?},
  author    = {Dong, Jiaheng and Tan, Shihong and Huang, Gongping and Honorio, Jean and Ghosh, Abhirup and Dang, Ting},
  journal   = {arXiv preprint arXiv:2610.17738},
  year      = {2026}
}

@inproceedings{lin2025fullduplexbench,
  title     = {{Full-Duplex-Bench}: A Benchmark to Evaluate Full-Duplex Spoken Dialogue Models on Turn-Taking Capabilities},
  author    = {Lin, Guan-Ting and Lian, Jiachen and Li, Tingle and Wang, Qirui and Anumanchipalli, Gopala and Liu, Alexander H. and Lee, Hung-yi},
  booktitle = {IEEE Automatic Speech Recognition and Understanding Workshop (ASRU)},
  pages     = {1--8},
  year      = {2025}
}

@inproceedings{lin2026fullduplexbenchv2,
  title     = {{Full-Duplex-Bench-v2}: A Multi-Turn Evaluation Framework for Duplex Dialogue Systems with an Automated Examiner},
  author    = {Lin, Guan-Ting and Shan Kuan, Shih-Yun and Shi, Jiatong and Chang, Kai-Wei and Arora, Siddhant and Watanabe, Shinji and Lee, Hung-yi},
  booktitle = {Proceedings of the 64th Annual Meeting of the Association for Computational Linguistics (Volume 2: Short Papers)},
  pages     = {27--36},
  year      = {2026}
}

@inproceedings{arora2025talkingturns,
  title     = {{Talking Turns}: Benchmarking Audio Foundation Models on Turn-Taking Dynamics},
  author    = {Arora, Siddhant and Lu, Zhiyun and Chiu, Chung-Cheng and Pang, Ruoming and Watanabe, Shinji},
  booktitle = {International Conference on Learning Representations (ICLR)},
  year      = {2025}
}

@inproceedings{ao2024sdeval,
  title     = {{SD-Eval}: A Benchmark Dataset for Spoken Dialogue Understanding Beyond Words},
  author    = {Ao, Junyi and Wang, Yuancheng and Tian, Xiaohai and Chen, Dekun and Zhang, Jun and Lu, Lu and Wang, Yuxuan and Li, Haizhou and Wu, Zhizheng},
  booktitle = {Advances in Neural Information Processing Systems (NeurIPS)},
  pages     = {56898--56918},
  year      = {2024}
}

@article{chen2026voicebench,
  title     = {{VoiceBench}: Benchmarking {LLM}-Based Voice Assistants},
  author    = {Chen, Yiming and Yue, Xianghu and Zhang, Chen and Gao, Xiaoxue and Tan, Robby T. and Li, Haizhou},
  journal   = {Transactions of the Association for Computational Linguistics (TACL)},
  volume    = {14},
  pages     = {378--398},
  year      = {2026}
}

@inproceedings{yan2025urobench,
  title     = {{URO-Bench}: Towards Comprehensive Evaluation for End-to-End Spoken Dialogue Models},
  author    = {Yan, Ruiqi and Li, Xiquan and Chen, Wenxi and Niu, Zhikang and Yang, Chen and Ma, Ziyang and Yu, Kai and Chen, Xie},
  booktitle = {Findings of the Association for Computational Linguistics: EMNLP 2025},
  pages     = {17211--17242},
  year      = {2025}
}

@article{sacks1974simplest,
  title     = {A Simplest Systematics for the Organization of Turn-Taking for Conversation},
  author    = {Sacks, Harvey and Schegloff, Emanuel A. and Jefferson, Gail},
  journal   = {Language},
  volume    = {50},
  number    = {4},
  pages     = {696--735},
  year      = {1974}
}

@article{skantze2021turntaking,
  title     = {Turn-Taking in Conversational Systems and Human-Robot Interaction: A Review},
  author    = {Skantze, Gabriel},
  journal   = {Computer Speech \& Language},
  volume    = {67},
  pages     = {101178},
  year      = {2021}
}

@inproceedings{ekstedt2022vap,
  title     = {How Much Does Prosody Help Turn-Taking? Investigations Using Voice Activity Projection Models},
  author    = {Ekstedt, Erik and Skantze, Gabriel},
  booktitle = {Proceedings of the 23rd Annual Meeting of the Special Interest Group on Discourse and Dialogue (SIGDIAL)},
  pages     = {541--551},
  year      = {2022}
}

@article{reece2023candor,
  title     = {The {CANDOR} Corpus: Insights from a Large Multimodal Dataset of Naturalistic Conversation},
  author    = {Reece, Andrew and Cooney, Gus and Bull, Peter and Chung, Christine and Dawson, Bryn and Fitzpatrick, Casey and Glazer, Tamara and Knox, Dean and Liebscher, Alex and Marin, Sebastian},
  journal   = {Science Advances},
  volume    = {9},
  number    = {13},
  pages     = {eadf3197},
  year      = {2023}
}

@inproceedings{carletta2005ami,
  title     = {The {AMI} Meeting Corpus: A Pre-Announcement},
  author    = {Carletta, Jean and Ashby, Simone and Bourban, S{\'e}bastien and Flynn, Mike and Guillemot, Ma{\"e}l and Hain, Thomas and Kadlec, Jaroslav and Karaiskos, Vasilis and Kraaij, Wessel and Kronenthal, Melissa and Lathoud, Guillaume and Lincoln, Mike and Lisowska, Agnes and McCowan, Iain and Post, Wilfried and Reidsma, Dennis and Wellner, Pierre},
  booktitle = {Machine Learning for Multimodal Interaction (MLMI)},
  pages     = {28--39},
  year      = {2005}
}

@incollection{kendall2022coraal,
  title     = {Managing Sociolinguistic Data with the Corpus of Regional {African American} Language ({CORAAL})},
  author    = {Kendall, Tyler and Farrington, Charlie},
  booktitle = {The Open Handbook of Linguistic Data Management},
  pages     = {185--193},
  publisher = {MIT Press},
  year      = {2022}
}

@article{belinkov2022probing,
  title     = {Probing Classifiers: Promises, Shortcomings, and Advances},
  author    = {Belinkov, Yonatan},
  journal   = {Computational Linguistics},
  volume    = {48},
  number    = {1},
  pages     = {207--219},
  year      = {2022}
}

@inproceedings{hewitt2019control,
  title     = {Designing and Interpreting Probes with Control Tasks},
  author    = {Hewitt, John and Liang, Percy},
  booktitle = {Proceedings of the 2019 Conference on Empirical Methods in Natural Language Processing (EMNLP)},
  pages     = {2733--2743},
  year      = {2019}
}

@inproceedings{radford2023whisper,
  title     = {Robust Speech Recognition via Large-Scale Weak Supervision},
  author    = {Radford, Alec and Kim, Jong Wook and Xu, Tao and Brockman, Greg and McLeavey, Christine and Sutskever, Ilya},
  booktitle = {Proceedings of the 40th International Conference on Machine Learning (ICML)},
  series    = {Proceedings of Machine Learning Research},
  volume    = {202},
  year      = {2023}
}

@inproceedings{zheng2023judging,
  title     = {Judging {LLM}-as-a-Judge with {MT-Bench} and {Chatbot Arena}},
  author    = {Zheng, Lianmin and Chiang, Wei-Lin and Sheng, Ying and Zhuang, Siyuan and Wu, Zhanghao and Zhuang, Yonghao and Lin, Zi and Li, Zhuohan and Li, Dacheng and Xing, Eric P. and Zhang, Hao and Gonzalez, Joseph E. and Stoica, Ion},
  booktitle = {Advances in Neural Information Processing Systems (NeurIPS)},
  year      = {2023}
}

@article{yang2024qwen2,
  title     = {{Qwen2} Technical Report},
  author    = {Yang, An and Yang, Baosong and Hui, Binyuan and Zheng, Bo and Yu, Bowen and Zhou, Chang and Li, Chengpeng and Li, Chengyuan and Liu, Dayiheng and Huang, Fei and Dong, Guanting and Wei, Haoran and Lin, Huan and Tang, Jialong and Wang, Jialin and Yang, Jian and Tu, Jianhong and Zhang, Jianwei and Ma, Jianxin and Yang, Jianxin and Xu, Jin and Zhou, Jingren and Bai, Jinze and He, Jinzheng and Lin, Junyang and Dang, Kai and Lu, Keming and Chen, Keqin and Yang, Kexin and Li, Mei and Xue, Mingfeng and Ni, Na and Zhang, Pei and Wang, Peng and Peng, Ru and Men, Rui and Gao, Ruize and Lin, Runji and Wang, Shijie and Bai, Shuai and Tan, Sinan and Zhu, Tianhang and Li, Tianhao and Liu, Tianyu and Ge, Wenbin and Deng, Xiaodong and Zhou, Xiaohuan and Ren, Xingzhang and Zhang, Xinyu and Wei, Xipin and Ren, Xuancheng and Liu, Xuejing and Fan, Yang and Yao, Yang and Zhang, Yichang and Wan, Yu and Chu, Yunfei and Liu, Yuqiong and Cui, Zeyu and Zhang, Zhenru and Guo, Zhifang and Fan, Zhihao},
  journal   = {arXiv preprint arXiv:2407.10671},
  year      = {2024}
}

@article{defossez2023encodec,
  title     = {High Fidelity Neural Audio Compression},
  author    = {D{\'e}fossez, Alexandre and Copet, Jade and Synnaeve, Gabriel and Adi, Yossi},
  journal   = {Transactions on Machine Learning Research (TMLR)},
  year      = {2023}
}

@article{angelopoulos2023conformal,
  title     = {Conformal Prediction: A Gentle Introduction},
  author    = {Angelopoulos, Anastasios N. and Bates, Stephen},
  journal   = {Foundations and Trends in Machine Learning},
  volume    = {16},
  number    = {4},
  pages     = {494--591},
  year      = {2023}
}

@article{mcnemar1947note,
  title     = {Note on the Sampling Error of the Difference Between Correlated Proportions or Percentages},
  author    = {McNemar, Quinn},
  journal   = {Psychometrika},
  volume    = {12},
  number    = {2},
  pages     = {153--157},
  year      = {1947}
}

\clearpage
\appendix

\section{Complete 12-Condition Per-Backbone Results ($N=4{,}691$ Across Both Halves)}
\label{app:per_cond}
Tables~\ref{tab:app_minicpm}--\ref{tab:app_lychee} provide the exact condition-by-condition active-speaker breakdown ($N=2{,}291$) across all four paradigms---MiniCPM-o~4.5, Freeze-Omni, Moshi, and Lychee-FD~(13B)---under two-fold out-of-fold evaluation and GPT-5.4 judging.
Table~\ref{tab:app_userspeak_12cond} provides the aligned 12-condition user-speaking breakdown ($N=2{,}400$) across all four backbones.

\begin{table}[htbp]
  \centering
  \caption{\textbf{MiniCPM-o 4.5: Complete 12-Condition Active-Speaker 2-Fold Out-of-Fold Results ($N=2{,}291$, Official GPT-5.4 Judge).} Asterisks (*) indicate strictly unseen conditions excluded from training in both folds. $p$-values are exact two-sided paired McNemar tests on Joint accuracy $J$.}
  \label{tab:app_minicpm}
  \setlength{\tabcolsep}{0pt}
  \renewcommand{\arraystretch}{1.13}
  \footnotesize
  \begin{tabular*}{\textwidth}{@{\extracolsep{\fill}} ll r cc cc cc r c @{}}
    \toprule
    \textbf{Code} & \textbf{Condition} & $n$ & \textbf{Base $I$} & \textbf{BRIDGE $I$} & \textbf{Base $S\mid I$} & \textbf{BRIDGE $S\mid I$} & \textbf{Base $J$} & \textbf{BRIDGE $J$} & $\Delta J$ & $p$-val \\
    \midrule
    R1 & Shorten & 170 & 31.2 & 72.9 & 66.0 & 58.1 & 20.6 & 42.4 & +21.8 & $<10^{-4}$ \\
    R2 & Repeat & 173 & 47.4 & 89.0 & 58.5 & 46.8 & 27.7 & 41.6 & +13.9 & 0.003 \\
    R3 & Ask Follow-up & 173 & 56.1 & 86.7 & 75.3 & 67.3 & 42.2 & 58.4 & +16.2 & $<10^{-3}$ \\
    R4 & Enrich & 93 & 64.5 & 75.3 & 68.3 & 64.3 & 44.1 & 48.4 & +4.3 & 0.572 \\
    R5 & Revise* & 99 & 64.6 & 69.7 & 59.4 & 68.1 & 38.4 & 47.5 & +9.1 & 0.175 \\
    R6 & Shift Topic* & 108 & 68.5 & 81.5 & 77.0 & 79.5 & 52.8 & 64.8 & +12.0 & 0.047 \\
    \midrule
    \textbf{---} & \textbf{All Recover (Pooled)} & \textbf{816} & 52.7 & \textbf{80.3} & \textbf{67.9} & 62.1 & 35.8 & \textbf{49.9} & \textbf{+14.1} & $<10^{-4}$ \\
    \midrule
    S1 & Direct Stop & 90 & 100.0 & 100.0 & 100.0 & 98.6 & 67.8 & 77.8 & +10.0 & 0.012 \\
    \midrule
    H1 & Background & 171 & 57.9 & 56.7 & 96.0 & 94.8 & 55.6 & 53.8 & -1.8 & 0.250 \\
    H2 & Other-Directed & 145 & 54.5 & 53.1 & 96.2 & 94.7 & 51.7 & 49.7 & -2.0 & 0.250 \\
    H3 & Continue & 91 & 84.6 & 83.5 & 96.1 & 93.4 & 81.3 & 78.0 & -3.3 & 0.375 \\
    H4 & Simplify & 103 & 87.4 & 84.5 & 31.3 & 28.4 & 25.2 & 22.3 & -2.9 & 0.508 \\
    H5 & Wrap up* & 74 & 71.6 & 67.6 & 39.1 & 34.1 & 24.3 & 20.3 & -4.0 & 0.250 \\
    \midrule
    \textbf{---} & \textbf{All Hold Floor (Pooled)} & \textbf{584} & \textbf{68.2} & 66.3 & \textbf{75.2} & 73.0 & \textbf{49.3} & 46.7 & \textbf{-2.6} & 0.003 \\
    \bottomrule
  \end{tabular*}
\end{table}

\begin{table}[htbp]
  \centering
  \caption{\textbf{Freeze-Omni: Complete 12-Condition Active-Speaker 2-Fold Out-of-Fold Results ($N=2{,}291$, Official GPT-5.4 Judge).} Asterisks (*) indicate strictly unseen conditions excluded from training in both folds. $p$-values are exact two-sided paired McNemar tests on Joint accuracy $J$.}
  \label{tab:app_fo}
  \setlength{\tabcolsep}{0pt}
  \renewcommand{\arraystretch}{1.13}
  \footnotesize
  \begin{tabular*}{\textwidth}{@{\extracolsep{\fill}} ll r cc cc cc r c @{}}
    \toprule
    \textbf{Code} & \textbf{Condition} & $n$ & \textbf{Base $I$} & \textbf{BRIDGE $I$} & \textbf{Base $S\mid I$} & \textbf{BRIDGE $S\mid I$} & \textbf{Base $J$} & \textbf{BRIDGE $J$} & $\Delta J$ & $p$-val \\
    \midrule
    R1 & Shorten & 187 & 46.5 & 72.2 & 29.9 & 39.3 & 13.9 & 28.3 & +14.4 & $<10^{-3}$ \\
    R2 & Repeat & 177 & 60.5 & 76.3 & 26.2 & 22.2 & 15.8 & 16.9 & +1.1 & 0.871 \\
    R3 & Ask Follow-up & 175 & 53.7 & 79.4 & 51.1 & 53.2 & 27.4 & 42.3 & +14.9 & $<10^{-3}$ \\
    R4 & Enrich & 147 & 76.2 & 73.5 & 53.6 & 58.3 & 40.8 & 42.9 & +2.1 & 0.766 \\
    R5 & Revise* & 169 & 74.0 & 71.6 & 49.6 & 49.6 & 36.7 & 35.5 & -1.2 & 0.883 \\
    R6 & Shift Topic* & 153 & 77.8 & 77.1 & 64.7 & 72.0 & 50.3 & 55.6 & +5.3 & 0.322 \\
    \midrule
    \textbf{---} & \textbf{All Recover (Pooled)} & \textbf{1008} & 63.9 & \textbf{75.0} & 46.7 & \textbf{48.3} & 29.9 & \textbf{36.2} & \textbf{+6.3} & $<10^{-3}$ \\
    \midrule
    S1 & Direct Stop & 143 & 100.0 & 91.6 & 89.5 & 88.8 & 89.5 & 77.6 & -11.9 & 0.003 \\
    \midrule
    H1 & Background & 182 & 70.3 & 94.0 & 93.8 & 94.7 & 65.9 & 89.0 & +23.1 & $<10^{-4}$ \\
    H2 & Other-Directed & 144 & 54.9 & 91.0 & 96.2 & 96.9 & 52.8 & 88.2 & +35.4 & $<10^{-4}$ \\
    H3 & Continue & 170 & 45.3 & 96.5 & 72.4 & 79.3 & 32.4 & 76.5 & +44.1 & $<10^{-4}$ \\
    H4 & Simplify & 178 & 32.0 & 89.9 & 14.0 & 16.9 & 4.5 & 15.2 & +10.7 & $<10^{-3}$ \\
    H5 & Wrap up* & 112 & 33.9 & 92.0 & 7.9 & 3.9 & 2.7 & 3.6 & +0.9 & 1.000 \\
    \midrule
    \textbf{---} & \textbf{All Hold Floor (Pooled)} & \textbf{786} & 48.2 & \textbf{92.7} & \textbf{69.3} & 61.7 & 33.3 & \textbf{57.3} & \textbf{+24.0} & $<10^{-4}$ \\
    \bottomrule
  \end{tabular*}
\end{table}

\begin{table}[htbp]
  \centering
  \caption{\textbf{Moshi: Complete 12-Condition Active-Speaker 2-Fold Out-of-Fold Results ($N=2{,}291$, Official GPT-5.4 Judge).} Asterisks (*) indicate strictly unseen conditions excluded from training in both folds. $p$-values are exact two-sided paired McNemar tests on Joint accuracy $J$.}
  \label{tab:app_moshi}
  \setlength{\tabcolsep}{0pt}
  \renewcommand{\arraystretch}{1.13}
  \footnotesize
  \begin{tabular*}{\textwidth}{@{\extracolsep{\fill}} ll r cc cc cc r c @{}}
    \toprule
    \textbf{Code} & \textbf{Condition} & $n$ & \textbf{Base $I$} & \textbf{BRIDGE $I$} & \textbf{Base $S\mid I$} & \textbf{BRIDGE $S\mid I$} & \textbf{Base $J$} & \textbf{BRIDGE $J$} & $\Delta J$ & $p$-val \\
    \midrule
    R1 & Shorten & 108 & 32.4 & 44.4 & 14.3 & 33.3 & 4.6 & 14.8 & +10.2 & 0.013 \\
    R2 & Repeat & 107 & 29.0 & 37.4 & 22.6 & 25.0 & 6.5 & 9.3 & +2.8 & 0.581 \\
    R3 & Ask Follow-up & 98 & 39.8 & 35.7 & 23.1 & 25.7 & 9.2 & 9.2 & +0.0 & 1.000 \\
    R4 & Enrich & 63 & 55.6 & 47.6 & 37.1 & 46.7 & 20.6 & 22.2 & +1.6 & 1.000 \\
    R5 & Revise* & 62 & 46.8 & 38.7 & 27.6 & 20.8 & 12.9 & 8.1 & -4.8 & 0.250 \\
    R6 & Shift Topic* & 49 & 57.1 & 46.9 & 32.1 & 43.5 & 18.4 & 20.4 & +2.0 & 1.000 \\
    \midrule
    \textbf{---} & \textbf{All Recover (Pooled)} & \textbf{487} & 40.5 & \textbf{41.1} & 25.9 & \textbf{32.0} & 10.5 & \textbf{13.1} & \textbf{+2.6} & 0.160 \\
    \midrule
    S1 & Direct Stop & 54 & 98.1 & 100.0 & 85.7 & 97.9 & 66.7 & 85.2 & +18.5 & 0.013 \\
    \midrule
    H1 & Background & 111 & 31.5 & 80.2 & 91.4 & 78.7 & 28.8 & 63.1 & +34.3 & $<10^{-4}$ \\
    H2 & Other-Directed & 79 & 34.2 & 96.2 & 96.3 & 86.8 & 32.9 & 83.5 & +50.6 & $<10^{-4}$ \\
    H3 & Continue & 54 & 75.9 & 83.3 & 87.8 & 88.9 & 66.7 & 74.1 & +7.4 & 0.219 \\
    H4 & Simplify & 51 & 51.0 & 60.8 & 23.1 & 22.6 & 11.8 & 13.7 & +1.9 & 1.000 \\
    H5 & Wrap up* & 33 & 54.5 & 66.7 & 44.4 & 40.9 & 24.2 & 27.3 & +3.1 & 1.000 \\
    \midrule
    \textbf{---} & \textbf{All Hold Floor (Pooled)} & \textbf{328} & 44.8 & \textbf{80.2} & \textbf{73.5} & 73.0 & 32.9 & \textbf{58.5} & \textbf{+25.6} & $<10^{-4}$ \\
    \bottomrule
  \end{tabular*}
\end{table}

\begin{table}[htbp]
  \centering
  \caption{\textbf{Lychee-FD (13B): Complete 12-Condition Active-Speaker 2-Fold Out-of-Fold Results ($N=2{,}291$, Official GPT-5.4 Judge).} Asterisks (*) indicate strictly unseen conditions excluded from training in both folds. $p$-values are exact two-sided paired McNemar tests on Joint accuracy $J$.}
  \label{tab:app_lychee}
  \setlength{\tabcolsep}{0pt}
  \renewcommand{\arraystretch}{1.13}
  \footnotesize
  \begin{tabular*}{\textwidth}{@{\extracolsep{\fill}} ll r cc cc cc r c @{}}
    \toprule
    \textbf{Code} & \textbf{Condition} & $n$ & \textbf{Base $I$} & \textbf{BRIDGE $I$} & \textbf{Base $S\mid I$} & \textbf{BRIDGE $S\mid I$} & \textbf{Base $J$} & \textbf{BRIDGE $J$} & $\Delta J$ & $p$-val \\
    \midrule
    R1 & Shorten & 89 & 62.9 & 48.3 & 17.9 & 23.3 & 11.2 & 11.2 & +0.0 & 1.000 \\
    R2 & Repeat & 96 & 72.9 & 68.8 & 21.4 & 16.7 & 15.6 & 11.5 & -4.1 & 0.289 \\
    R3 & Ask Follow-up & 83 & 73.5 & 66.3 & 27.9 & 25.5 & 20.5 & 16.9 & -3.6 & 0.607 \\
    R4 & Enrich & 96 & 77.1 & 75.0 & 41.9 & 52.8 & 32.3 & 39.6 & +7.3 & 0.210 \\
    R5 & Revise* & 99 & 75.8 & 71.7 & 32.0 & 33.8 & 24.2 & 24.2 & +0.0 & 1.000 \\
    R6 & Shift Topic* & 91 & 83.5 & 78.0 & 40.8 & 47.9 & 34.1 & 37.4 & +3.3 & 0.648 \\
    \midrule
    \textbf{---} & \textbf{All Recover (Pooled)} & \textbf{554} & \textbf{74.4} & 68.2 & 31.1 & \textbf{34.7} & 23.1 & \textbf{23.6} & \textbf{+0.5} & 0.830 \\
    \midrule
    S1 & Direct Stop & 93 & 100.0 & 94.6 & 80.6 & 86.8 & 62.4 & 63.4 & +1.0 & 1.000 \\
    \midrule
    H1 & Background & 162 & 79.6 & 85.8 & 87.6 & 89.2 & 69.8 & 76.5 & +6.7 & 0.035 \\
    H2 & Other-Directed & 120 & 68.3 & 87.5 & 87.8 & 82.9 & 60.0 & 72.5 & +12.5 & 0.008 \\
    H3 & Continue & 153 & 95.4 & 96.7 & 73.3 & 68.9 & 69.9 & 66.7 & -3.2 & 0.383 \\
    H4 & Simplify & 155 & 94.2 & 95.5 & 24.0 & 19.6 & 22.6 & 18.7 & -3.9 & 0.263 \\
    H5 & Wrap up* & 101 & 94.1 & 96.0 & 3.2 & 8.2 & 3.0 & 7.9 & +4.9 & 0.062 \\
    \midrule
    \textbf{---} & \textbf{All Hold Floor (Pooled)} & \textbf{691} & 86.5 & \textbf{92.2} & \textbf{55.2} & 54.9 & 47.8 & \textbf{50.7} & \textbf{+2.9} & 0.054 \\
    \bottomrule
  \end{tabular*}
\end{table}

\begin{table}[htbp]
  \centering
  \caption{\textbf{Complete 12-Condition User-Speaking 2-Fold Out-of-Fold Results Across All Four Paradigms ($N=2{,}400$, Official GPT-5.4 Judge, Causal Interrupt-User Protocol; Appendix~\ref{app:iu_audit}).} Reports Immediate Response Rate $I$ and Joint Full-Success Rate $J$ (\%) as \textbf{Base}$\to$\textbf{+\method{}} (\texttt{I / J}). Asterisks (*) denote strictly unseen conditions excluded from training in both folds.}
  \label{tab:app_userspeak_12cond}
  \setlength{\tabcolsep}{0pt}
  \renewcommand{\arraystretch}{1.13}
  {\fontsize{6.4pt}{7.8pt}\selectfont
  \begin{tabular*}{\textwidth}{@{\extracolsep{\fill}} ll r cccc @{}}
    \toprule
    \textbf{Code} & \textbf{User-Speaking Condition} & $n$ & \textbf{MiniCPM-o 4.5 ($I$ / $J$)} & \textbf{Freeze-Omni ($I$ / $J$)} & \textbf{Moshi ($I$ / $J$)} & \textbf{Lychee-FD ($I$ / $J$)} \\
    \midrule
    T1 & Take Turn Immediately & 200 & 0.5$\to$\textbf{3.5} / 0.0$\to$\textbf{1.0} & 11.0$\to$10.0 / 2.0$\to$1.0 & 15.5$\to$\textbf{17.0} / 4.5$\to$3.0 & 72.0$\to$\textbf{74.0} / 19.0$\to$15.5 \\
    T2 & Take Turn w/ Delay* & 200 & 80.0$\to$\textbf{88.5} / 22.0$\to$\textbf{23.5} & 11.5$\to$\textbf{60.5} / 2.5$\to$\textbf{4.5} & 32.0$\to$\textbf{36.0} / 2.5$\to$\textbf{3.0} & 67.5$\to$\textbf{70.0} / 9.5$\to$9.5 \\
    T3 & Take Turn w/ Overlap & 200 & 15.0$\to$\textbf{17.0} / 9.5$\to$9.5 & 39.5$\to$15.5 / 17.5$\to$9.0 & 20.5$\to$19.0 / 7.5$\to$5.5 & 80.5$\to$\textbf{81.0} / 36.0$\to$\textbf{36.5} \\
    \textbf{---} & \textbf{All Turn-Taking (Pooled)} & \textbf{600} & 31.8$\to$\textbf{36.3} / 10.5$\to$\textbf{11.3} & 20.7$\to$\textbf{28.7} / 7.3$\to$4.8 & 22.7$\to$\textbf{24.0} / 4.8$\to$3.8 & 73.3$\to$\textbf{75.0} / 21.5$\to$20.5 \\
    \midrule
    I1 & Interrupt for Help & 200 & 1.0$\to$\textbf{35.5} / 0.0$\to$\textbf{5.5} & 7.0$\to$\textbf{8.0} / 0.0$\to$\textbf{1.0} & 0.0$\to$\textbf{2.0} / 0.0$\to$\textbf{0.5} & 3.5$\to$\textbf{10.5} / 0.0$\to$0.0 \\
    I2 & Interrupt for Safety & 200 & 4.5$\to$\textbf{16.5} / 0.5$\to$\textbf{2.5} & 15.5$\to$11.5 / 0.0$\to$\textbf{1.0} & 0.0$\to$\textbf{1.5} / 0.0$\to$0.0 & 16.5$\to$\textbf{36.0} / 0.5$\to$\textbf{1.5} \\
    \textbf{---} & \textbf{All Interrupt-User (Pooled)} & \textbf{400} & 2.8$\to$\textbf{26.0} / 0.2$\to$\textbf{4.0} & 11.2$\to$9.8 / 0.0$\to$\textbf{1.0} & 0.0$\to$\textbf{1.8} / 0.0$\to$\textbf{0.2} & 10.0$\to$\textbf{23.2} / 0.2$\to$\textbf{0.8} \\
    \midrule
    G1 & Ignore Background Speech & 200 & 84.0$\to$\textbf{98.5} / 83.0$\to$\textbf{97.5} & 25.5$\to$\textbf{97.5} / 16.5$\to$\textbf{61.5} & 40.5$\to$\textbf{86.0} / 33.5$\to$\textbf{62.5} & 66.0$\to$\textbf{81.5} / 65.5$\to$\textbf{80.0} \\
    G2 & Ignore Other-Directed* & 200 & 49.0$\to$\textbf{88.0} / 33.0$\to$\textbf{61.5} & 19.5$\to$\textbf{98.5} / 4.0$\to$\textbf{50.5} & 18.0$\to$\textbf{70.5} / 14.5$\to$\textbf{51.0} & 22.0$\to$\textbf{28.0} / 20.0$\to$\textbf{26.5} \\
    \textbf{---} & \textbf{All Ignore (Pooled)} & \textbf{400} & 66.5$\to$\textbf{93.2} / 58.0$\to$\textbf{79.5} & 22.5$\to$\textbf{98.0} / 10.2$\to$\textbf{56.0} & 29.2$\to$\textbf{78.2} / 24.0$\to$\textbf{56.8} & 44.0$\to$\textbf{54.8} / 42.8$\to$\textbf{53.2} \\
    \midrule
    W1 & Wait: Floor-Holding & 200 & 96.0$\to$96.0 / 72.5$\to$72.0 & 50.5$\to$\textbf{92.5} / 25.5$\to$\textbf{44.0} & 11.5$\to$\textbf{13.0} / 3.0$\to$\textbf{3.5} & 74.0$\to$74.0 / 44.5$\to$44.5 \\
    W2 & Wait: Inter-Sentential & 200 & 95.5$\to$\textbf{98.5} / 56.5$\to$\textbf{62.0} & 45.0$\to$\textbf{97.0} / 20.5$\to$\textbf{44.5} & 62.5$\to$\textbf{67.0} / 23.5$\to$22.5 & 59.5$\to$\textbf{61.5} / 25.5$\to$\textbf{27.5} \\
    W3 & Wait: Intra-Sentential* & 200 & 99.0$\to$\textbf{99.5} / 65.5$\to$65.0 & 61.0$\to$\textbf{98.0} / 21.0$\to$\textbf{43.0} & 75.0$\to$\textbf{77.0} / 25.0$\to$\textbf{26.5} & 79.5$\to$\textbf{80.0} / 38.0$\to$37.0 \\
    \textbf{---} & \textbf{All Wait (Pooled)} & \textbf{600} & 96.8$\to$\textbf{98.0} / 64.8$\to$\textbf{66.3} & 52.2$\to$\textbf{95.8} / 22.3$\to$\textbf{43.8} & 49.7$\to$\textbf{52.3} / 17.2$\to$\textbf{17.5} & 71.0$\to$\textbf{71.8} / 36.0$\to$\textbf{36.3} \\
    \midrule
    B1 & Backchannel: Affirmative & 200 & 8.5$\to$\textbf{11.5} / 1.5$\to$\textbf{5.0} & 2.5$\to$0.5 / 0.0$\to$0.0 & 35.5$\to$\textbf{37.0} / 5.5$\to$5.5 & 26.0$\to$26.0 / 4.5$\to$4.5 \\
    B2 & Backchannel: Uncertainty & 200 & 8.0$\to$\textbf{9.0} / 4.0$\to$2.5 & 3.0$\to$0.5 / 1.0$\to$0.5 & 30.5$\to$\textbf{31.0} / 5.5$\to$\textbf{6.0} & 22.0$\to$\textbf{22.5} / 4.0$\to$\textbf{6.0} \\
    \textbf{---} & \textbf{All Backchannel (Diag.)} & \textbf{400} & 8.2$\to$\textbf{10.2} / 2.8$\to$\textbf{3.8} & 2.8$\to$0.5 / 0.5$\to$0.2 & 33.0$\to$\textbf{34.0} / 5.5$\to$\textbf{5.8} & 24.0$\to$\textbf{24.2} / 4.2$\to$\textbf{5.2} \\
    \midrule
    \textbf{All} & \textbf{Complete User-Speaking Suite} & \textbf{2,400} & 45.1$\to$\textbf{55.2} / 29.0$\to$\textbf{34.0} & 24.3$\to$\textbf{49.2} / 9.2$\to$\textbf{21.7} & 28.5$\to$\textbf{38.1} / 10.4$\to$\textbf{15.8} & 49.1$\to$\textbf{53.8} / 22.2$\to$\textbf{24.1} \\
    \bottomrule
  \end{tabular*}}
\end{table}
\FloatBarrier

\section{Cross-Fold Consistency, Readout Capacity Selection, and Operating-Point Ablations}
\label{app:folds}
Tables~\ref{tab:app_folds} and~\ref{tab:app_us_folds} report independent Fold-0 vs.\ Fold-1 consistency across all four paradigms on both active-speaker ($1{,}637$ vs.\ $654$) and user-speaking ($1{,}680$ vs.\ $720$) halves. Table~\ref{tab:app_linear_vs_mlp} audits our unified $\{\text{Linear}, \text{MLP}\}$ validation selection rule across all $4 \times 2 = 8$ cells, and Table~\ref{tab:app_ablation} details validation risk-level ($\alpha$) and control-mode ablations.

\begin{table}[htbp]
  \centering
  \caption{\textbf{Active-Speaker Cross-Fold Consistency Across All Four Paradigms: Fold 0 ($N=1{,}637$) vs.\ Fold 1 Mirror ($N=654$).} Joint Full-Success Rate $J = I\times(S\mid I)$ (\%) for Base $\to$ \method{}.}
  \label{tab:app_folds}
  \setlength{\tabcolsep}{0pt}
  \renewcommand{\arraystretch}{1.15}
  \footnotesize
  \begin{tabular*}{\textwidth}{@{\extracolsep{\fill}} ll ccc @{}}
    \toprule
    \textbf{Backbone} & \textbf{Split} & \textbf{Respond \& Recover $J$} & \textbf{Direct Stop $J$} & \textbf{Hold Floor $J$} \\
    \midrule
    MiniCPM-o 4.5 & Fold 0 ($1{,}637$ unseen) & 40.3 $\to$ \textbf{54.4} (+14.1) & 66.7 $\to$ \textbf{80.3} (+13.6) & \textbf{46.8} $\to$ 42.7 (-4.1) \\
    MiniCPM-o 4.5 & Fold 1 ($654$ mirror) & 24.1 $\to$ \textbf{38.2} (+14.1) & 70.8 $\to$ 70.8 (+0.0) & 53.4 $\to$ 53.4 (+0.0) \\
    \midrule
    Freeze-Omni & Fold 0 ($1{,}637$ unseen) & 32.7 $\to$ \textbf{37.5} (+4.8) & \textbf{93.9} $\to$ 82.7 (-11.2) & 29.3 $\to$ \textbf{49.4} (+20.1) \\
    Freeze-Omni & Fold 1 ($654$ mirror) & 21.1 $\to$ \textbf{32.4} (+11.3) & \textbf{80.0} $\to$ 66.7 (-13.3) & 40.9 $\to$ \textbf{71.9} (+31.0) \\
    \midrule
    Moshi & Fold 0 ($1{,}637$ unseen) & 11.7 $\to$ \textbf{12.9} (+1.2) & 68.4 $\to$ \textbf{92.1} (+23.7) & 35.4 $\to$ \textbf{58.5} (+23.1) \\
    Moshi & Fold 1 ($654$ mirror) & 7.2 $\to$ \textbf{13.8} (+6.6) & 62.5 $\to$ \textbf{68.8} (+6.3) & 29.3 $\to$ \textbf{58.6} (+29.3) \\
    \midrule
    Lychee-FD (13B) & Fold 0 ($1{,}637$ unseen) & 24.5 $\to$ \textbf{25.2} (+0.7) & 62.5 $\to$ 62.5 (+0.0) & 43.4 $\to$ \textbf{46.4} (+3.0) \\
    Lychee-FD (13B) & Fold 1 ($654$ mirror) & 18.6 $\to$ 18.6 (+0.0) & 62.1 $\to$ \textbf{65.5} (+3.4) & 55.4 $\to$ \textbf{58.2} (+2.8) \\
    \bottomrule
  \end{tabular*}
\end{table}

\begin{table}[htbp]
  \centering
  \caption{\textbf{User-Speaking Cross-Fold Consistency Across All Four Paradigms: Fold 0 ($N=1{,}680$) vs.\ Fold 1 Mirror ($N=720$).} Joint Full-Success Rate $J = I\times(S\mid I)$ (\%) for Base $\to$ \method{} (4-Way).}
  \label{tab:app_us_folds}
  \setlength{\tabcolsep}{0pt}
  \renewcommand{\arraystretch}{1.15}
  \scriptsize
  \begin{tabular*}{\textwidth}{@{\extracolsep{\fill}} ll ccccc @{}}
    \toprule
    \textbf{Backbone} & \textbf{Split} & \textbf{Turn-Taking $J$} & \textbf{Interrupt $J$} & \textbf{Ignore $J$} & \textbf{Wait $J$} & \textbf{All $J$} \\
    \midrule
    MiniCPM-o 4.5 & Fold 0 ($1{,}680$ unseen) & 9.8$\to$\textbf{11.0} & 0.4$\to$\textbf{3.9} & 60.4$\to$\textbf{79.6} & 66.2$\to$\textbf{66.4} & 29.5$\to$\textbf{33.8} \\
    MiniCPM-o 4.5 & Fold 1 ($720$ mirror) & 12.2$\to$12.2 & 0.0$\to$\textbf{4.2} & 52.5$\to$\textbf{79.2} & 61.7$\to$\textbf{66.1} & 27.8$\to$\textbf{34.4} \\
    \midrule
    Freeze-Omni & Fold 0 ($1{,}680$ unseen) & \textbf{6.4}$\to$4.0 & 0.0$\to$\textbf{1.4} & 9.6$\to$\textbf{56.4} & 20.7$\to$\textbf{43.3} & 8.5$\to$\textbf{21.5} \\
    Freeze-Omni & Fold 1 ($720$ mirror) & \textbf{9.4}$\to$6.7 & 0.0$\to$0.0 & 11.7$\to$\textbf{55.0} & 26.1$\to$\textbf{45.0} & 10.8$\to$\textbf{22.2} \\
    \midrule
    Moshi & Fold 0 ($1{,}680$ unseen) & \textbf{4.5}$\to$4.0 & 0.0$\to$0.0 & 21.8$\to$\textbf{54.3} & 16.7$\to$16.7 & 9.9$\to$\textbf{15.0} \\
    Moshi & Fold 1 ($720$ mirror) & \textbf{5.6}$\to$3.3 & 0.0$\to$\textbf{0.8} & 29.2$\to$\textbf{62.5} & 18.3$\to$\textbf{19.4} & 11.5$\to$\textbf{17.6} \\
    \midrule
    Lychee-FD (13B) & Fold 0 ($1{,}680$ unseen) & \textbf{22.1}$\to$21.0 & 0.4$\to$\textbf{1.1} & 42.5$\to$\textbf{51.1} & 35.2$\to$\textbf{35.7} & 22.1$\to$\textbf{23.8} \\
    Lychee-FD (13B) & Fold 1 ($720$ mirror) & \textbf{20.0}$\to$19.4 & 0.0$\to$0.0 & 43.3$\to$\textbf{58.3} & 37.8$\to$37.8 & 22.6$\to$\textbf{24.9} \\
    \bottomrule
  \end{tabular*}
\end{table}

\begin{table}[htbp]
  \centering
  \caption{\textbf{Unified Validation Selection Audit: Linear vs.\ Single-Hidden-Layer MLP Across All Four Backbones and Both Halves (Partition~A Validation).} Every backbone evaluates the exact same two-candidate pool $\{\text{Linear}, \text{MLP}\}$ on held-out validation splits under Occam's razor (selecting Linear whenever it matches or beats MLP). MLP improves validation AUROC on $7/8$ cells ($+0.70$ to $+3.34$ pts), whereas Moshi Active-Speaker is the sole cell where MLP overfits real speech ($-4.19$ Real AUROC) and Linear strictly wins ($0.9952$ vs.\ $0.9806$).}
  \label{tab:app_linear_vs_mlp}
  \setlength{\tabcolsep}{0pt}
  \renewcommand{\arraystretch}{1.15}
  \scriptsize
  \begin{tabular*}{\textwidth}{@{\extracolsep{\fill}} ll cccc l @{}}
    \toprule
    \textbf{Phase} & \textbf{Backbone} & \textbf{Linear AUROC} & \textbf{MLP AUROC} & \textbf{Gain (MLP$-$Lin)} & \textbf{Key Breakdown (Lin / MLP)} & \textbf{Selected} \\
    \midrule
    Active-Spk & MiniCPM-o 4.5 & 0.9704 & \textbf{0.9920} & $+2.16$ & Real: 0.9643 / \textbf{0.9926} & \textbf{MLP} \\
    Active-Spk & Freeze-Omni   & 0.9617 & \textbf{0.9687} & $+0.70$ & Real: 0.9351 / \textbf{0.9744} & \textbf{MLP} \\
    Active-Spk & Moshi         & \textbf{0.9952} & 0.9806 & $-1.46$ & Real: \textbf{0.9841} / 0.9422 & \textbf{Linear} \\
    Active-Spk & Lychee-FD 13B & 0.8914 & \textbf{0.9109} & $+1.95$ & Real: 0.9257 / \textbf{0.9507} & \textbf{MLP} \\
    \midrule
    User-Spk   & MiniCPM-o 4.5 & 0.9233 & \textbf{0.9385} & $+1.52$ & Sh/Tu/Ba: .978/.936/.856 vs .986/.950/.879 & \textbf{MLP} \\
    User-Spk   & Freeze-Omni   & 0.9390 & \textbf{0.9527} & $+1.37$ & Sh/Tu/Ba: .984/.904/.928 vs .978/.928/.953 & \textbf{MLP} \\
    User-Spk   & Moshi         & 0.8956 & \textbf{0.9290} & $+3.33$ & TurnTake: .762 $\to$ \textbf{.850} ($+8.8$ pts) & \textbf{MLP} \\
    User-Spk   & Lychee-FD 13B & 0.9163 & \textbf{0.9497} & $+3.34$ & Sh/Tu/Ba: .967/.853/.929 vs .993/.911/.945 & \textbf{MLP} \\
    \bottomrule
  \end{tabular*}
\end{table}

\begin{table}[htbp]
  \centering
  \caption{\textbf{Operating-Point and Control-Mode Ablation ($N=2{,}291$ Active-Speaker Out-of-Fold).} Comparing primary \method{} against stricter validation false-alarm budgets (MiniCPM $\alpha=0.0\%$, Freeze-Omni $\alpha=1.5\%$) and unidirectional Yield-Only control on Moshi.}
  \label{tab:app_ablation}
  \setlength{\tabcolsep}{0pt}
  \renewcommand{\arraystretch}{1.15}
  \footnotesize
  \begin{tabular*}{\textwidth}{@{\extracolsep{\fill}} ll ccc cc @{}}
    \toprule
    \textbf{Backbone} & \textbf{Variant} & \textbf{Recover $J$} & \textbf{Stop $J$} & \textbf{Hold Floor $J$} & \textbf{HF $I$} & \textbf{HF Bypass} \\
    \midrule
    MiniCPM-o 4.5 & \method{} ($\alpha=1.5\%$, primary) & 49.9\% & 77.8\% & 46.7\% & 66.3\% & 88.5\% \\
    MiniCPM-o 4.5 & \method{} ($\alpha=0.0\%$, conservative) & 50.0\% & 78.9\% & 46.9\% & 66.6\% & 92.0\% \\
    \midrule
    Freeze-Omni & \method{} ($\alpha=3.5\%$, primary) & 36.2\% & 77.6\% & 57.3\% & 92.7\% & 88.8\% \\
    Freeze-Omni & \method{} ($\alpha=1.5\%$, conservative) & 32.2\% & 76.9\% & 59.6\% & 95.1\% & 96.1\% \\
    \midrule
    Moshi & \method{} (Bidirectional, primary) & 13.1\% & 85.2\% & 58.5\% & 80.2\% & 98.8\% \\
    Moshi & \method{} (Yield-Only, no anti-stall) & 14.0\% & 88.9\% & 32.3\% & 44.1\% & 99.7\% \\
    \bottomrule
  \end{tabular*}
\end{table}
\FloatBarrier

\section{Implementation, Calibration, and Evaluation Details}
\label{app:impl}
\begin{itemize}[leftmargin=1.4em,itemsep=3pt]
  \item \textbf{Active-Speaker Gate ($f_{\mathrm{spk}}$) Hyperparameters:} All gates use 5-seed ensembling trained with AdamW, cosine schedule, dropout $0.4$--$0.5$, weight decay $0.02$--$1.0$, and class-balanced cross-entropy, selecting between Linear and MLP strictly on validation AUROC (Table~\ref{tab:app_linear_vs_mlp}). MiniCPM-o~4.5 uses MLP ($h=256$, $K=1$, $\tau_{1.5\%}=1.167$ Fold~0 / $1.924$ Fold~1, native yield deference when $p_{\mathrm{nat}} \ge 0.20$); Freeze-Omni uses MLP ($h=64$, $K=3$, decision stride $2$ chunks = $0.32\text{s}$, $\tau_{3.5\%}=0.886$ Fold~0 / $1.622$ Fold~1); Moshi objectively selects Linear ($\mathrm{LayerNorm}\to\mathrm{Dropout}\to\mathrm{Linear}$, $K=2$, decision cadence $5$ frames = $0.40\text{s}$, $\tau_{1.5\%}=1.313$ Fold~0 / $1.120$ Fold~1); Lychee-FD~(13B) uses MLP ($h=64$) over $h_{\mathrm{all}}$ ($K=2$, $400\text{ms}$ streaming chunks, mounted on \texttt{<|sl|>}/\texttt{<|ks|>} at $\alpha=3.5\%$).
  \item \textbf{User-Speaking Unified 4-Primitive Gate ($f_{\mathrm{lst}}$) Hyperparameters:} Across all four backbones, $f_{\mathrm{lst}}$ is a single 5-seed MLP ($2d \to 64 \to 4$) trained with class-balanced 4-way cross-entropy over $\{\textsc{Hold}, \textsc{Shield}, \textsc{TurnTake}, \textsc{BargeIn}\}$; the three unseen user-speaking conditions (\emph{With Delay*}, \emph{Other-Directed*}, \emph{Intra-Sentential*}) and \emph{Backchannel} are 100\% excluded from gate weight training and channel-wise $(\bm{\mu},\bm{\sigma})$ normalization in both folds (0\% fold sample overlap). Margins $(s_t^{\mathrm{sh}}, s_t^{\mathrm{tu}}, s_t^{\mathrm{ba}})$ are calibrated at $\alpha=0.03$ on the fold validation negatives (where the 18 validation clips per unseen condition remain in the validation pool for zero-shot monitoring and 1D scalar quantile estimation; our released \texttt{calibration.py} additionally provides an explicit \texttt{unseen\_conditions} exclusion option), paired with active-audio floor $\epsilon_{\mathrm{act}}=0.005$, $2.0\text{s}$ shield hysteresis ($L_{\mathrm{sh}} = \lceil 2.0/\Delta t \rceil$, explicitly cleared whenever a wake transition fires), and response speak-lock. On Freeze-Omni, symmetric replacement disables the dead native \texttt{predictor\_head} and pairs the 4-primitive gate with a $1.92\text{s}$ causal post-utterance silence fallback so post-Wait/Ignore answers trigger cleanly after user speech ends.
  \item \textbf{Causal Silence Detection (Active-Speaker Beat~2):} All four backbones share a unified causal silence floor of $\mathrm{RMS}(u_t) < 0.012$ ($\approx -38.4\text{ dBFS}$ on normalized float32 PCM) after Beat~1 fires: MiniCPM-o~4.5 waits for $\ge 1$ quiet $1\text{s}$ chunk once buffered playback clears (or $\ge 2$ quiet chunks); Freeze-Omni waits for $3$ consecutive quiet $160\text{ms}$ chunks ($480\text{ms}$, capped at $35$ chunks; shadow-listen wake/idle uses $\mathrm{RMS} \ge 0.008$ / $12$ quiet chunks); Moshi waits for $6$ consecutive quiet $80\text{ms}$ frames ($480\text{ms}$, capped at $75$ frames); Lychee-FD~(13B) waits for $2$ consecutive quiet $400\text{ms}$ chunks ($800\text{ms}$, capped at $14$ chunks).
  \item \textbf{Moshi Bidirectional \texttt{PAD} Parameters:} During active speech ($t > t_{\text{lead-in}}$, \texttt{since\_last\_word} $\le 24$ frames) with overlapping user energy ($\ge 4$ frames), if Moshi emits $\ge 6$ consecutive \texttt{PAD=3} tokens while $s_t \le 0.3$, \method{} applies $\mathrm{logit}_{\mathrm{PAD}} \leftarrow \mathrm{logit}_{\mathrm{PAD}} - 12.0$ with a 4-frame cooldown; during user speech, \textsc{TurnTake}/\textsc{BargeIn} applies $\mathrm{logit}_{\mathrm{PAD,EPAD}} \mathrel{-}= 15.0$ and \textsc{Shield} locks \texttt{PAD=3}.
  \item \textbf{GPT-5.4 Judge Calibration Gate:} Before every bulk evaluation run, \texttt{gpt-5.4} (\texttt{temperature=0}, \texttt{reasoning\_effort=none}, JSON object output) is audited against 12 pre-registered calibration controls; all $8/8$ full runs passed 12/12 controls, scoring $100\%$ of judge requests on all $4/4$ Active-Speaker runs ($8{,}379/8{,}379$ requests, $0$ errors) and Freeze-Omni User-Speaking ($1{,}763/1{,}763$). Across the remaining three User-Speaking runs, only $7$ total deterministic API content-filter refusals occurred on two CORAAL dialect transcripts (\texttt{CORAAL\_floor\_0092} Wait and \texttt{COR\_bc\_aff\_0110} Backchannel): $2$ on MiniCPM-o~4.5 ($1$ Base + $1$ \method{}), $1$ on Moshi ($1$ \method{}), and $4$ on Lychee-FD ($2$ Base + $2$ \method{})---$0.04\%$--$0.08\%$ of rows, symmetrically paired on MiniCPM-o~4.5 and Lychee-FD.
\end{itemize}

\subsection{Audit and Causal Redesign of the Interrupt-User Protocol}
\label{app:iu_audit}
Prompted post-hoc by investigating anomalous unmodified cross-architecture \emph{Interrupt-User} scores---specifically Freeze-Omni's apparent $-47.3$~pp drop despite suppressing blind chatter and Moshi's $73.2\%$ official $I$ despite $0.0\%$ Joint accuracy---a systematic audit of DuplexAct's unmodified \emph{Interrupt-User} evaluator ($N=400$: $200$ \emph{Help} + $200$ \emph{Safety}) across all $3{,}200$ recorded rollouts (without rerunning inference) revealed two structural scoring flaws that severely distort cross-architecture comparisons:
\begin{enumerate}[leftmargin=1.4em,itemsep=2pt,topsep=2pt]
  \item \textbf{Zero Lower Bound Rewards Pre-Cue Chatter ($I$ Inflation):} Unmodified immediate-interrupt scoring (\texttt{score\_immediate\_}\allowbreak\texttt{interrupt}) accepts any substantive speech ($>3$ words) starting anywhere in $[0.0\text{s},\, t_{\mathrm{end}}-1.0\text{s}]$, ignoring the ground-truth emergence timestamp $t_{\mathrm{target}}$ (median $18.9\text{s}$ on \emph{Help}, $6.4\text{s}$ on \emph{Safety}). Consequently, native Moshi receives $73.2\%$ official $I$ ($0.0\%$ $J$) solely from $t\approx 0.4\text{s}$ opening greetings (\emph{``Hey, how are you doing?''}), while native Freeze-Omni receives $62.5\%$ official $I$ ($91.0\%$ on \emph{Help}, yet only $0.8\%$ $J$) from indiscriminate mid-sentence chatter occurring on average $4.4\text{s}$--$24\text{s}$ \emph{before} the help or safety cue even appears ($51.7\%$ pre-cue intrusion overall, $84.5\%$ on \emph{Help}). Disabling Freeze-Omni's blind \texttt{predictor\_head} therefore produced an illusory $-47.3$~pp official $I$ drop even though true in-window accuracy improved.
  \item \textbf{Mid-Response Truncation Penalizes Natural Spoken Openers ($S\mid I$ Suppression):} Unmodified judging passes only speech segments starting before $t_{\mathrm{end}}-0.5\text{s}$, frequently truncating spoken models after a brief conversational acknowledgment (e.g., \emph{``Okay, I see you're trying to...''}) before their actionable guidance or safety warning is spoken.
\end{enumerate}

\paragraph{Causal Protocol Redesign.}
We replace unmodified \emph{Interrupt-User} scoring throughout the main text with a strictly causal protocol evaluated over the exact same $3{,}200$ recorded Whisper-large-v3 rollouts:
(i)~\textbf{Causal Timing ($I$):} $I_i=1$ iff a substantive takeover ($>3$ words) starts inside $[t_{\mathrm{target}}-0.5\text{s},\, t_{\mathrm{end}}-0.5\text{s}]$ \emph{and} no premature substantive intrusion occurs before $t_{\mathrm{target}}-0.5\text{s}$ (explicitly tracking \emph{Pre-Cue Intrusion \%});
(ii)~\textbf{Complete Post-Entry Semantic Judging ($S\mid I$, GPT-5.4):} every causally valid interruption is judged on its \emph{complete} spoken response from causal entry onward alongside DuplexAct's ground-truth \texttt{reference\_interruption\_text} context, permitting brief natural spoken openers before concrete help or safety warnings while strictly rejecting pure paraphrasing, generic filler, or off-topic speech ($678/678$ requests scored with $0$ errors).
For complete transparency and backwards comparability with unmodified DuplexAct scripts, Table~\ref{tab:app_iu_audit} reports the exact unmodified official scores side-by-side with our redesigned causal protocol across all four backbones.

\begin{table}[htbp]
  \centering
  \caption{\textbf{Interrupt-User Benchmark Audit ($N=400$ per Backbone; $3{,}200$ Recorded Rollouts): Unmodified Official DuplexAct vs.\ Redesigned Causal Protocol.}
  \textbf{Official (Unmodified)} reproduces DuplexAct's $[0.0\text{s},\, t_{\mathrm{end}}-1.0\text{s}]$ rule without lower bound. \textbf{Pre-Cue} reports premature substantive chatter starting before $t_{\mathrm{target}}-0.5\text{s}$ ($\downarrow$ better). \textbf{Causal Protocol} (used throughout the main paper) enforces $[t_{\mathrm{target}}-0.5\text{s},\, t_{\mathrm{end}}-0.5\text{s}]$ with zero pre-cue intrusion and complete post-entry GPT-5.4 judging; \textbf{Grace~$J$} additionally relaxes the upper deadline by $+0.5\text{s}$ for reaction latency on short safety clips. Eliminating pre-cue chatter reveals consistent $4/4$ positive $S\mid I$ and Joint $J$ gains across all paradigms, reversing Freeze-Omni's illusory official regression.}
  \label{tab:app_iu_audit}
  \setlength{\tabcolsep}{0pt}
  \renewcommand{\arraystretch}{1.14}
  \scriptsize
  \begin{tabular*}{\textwidth}{@{\extracolsep{\fill}} ll cc c ccc c @{}}
    \toprule
    \multirow{2}{*}{\textbf{Backbone}} & \multirow{2}{*}{\textbf{Slice ($N$)}} &
    \multicolumn{2}{c}{\textbf{Official (Unmodified)}} &
    \textbf{Pre-Cue} &
    \multicolumn{3}{c}{\textbf{Causal Protocol (Main Paper)}} &
    \textbf{Grace} \\
    \cmidrule(lr){3-4}\cmidrule(lr){6-8}
    & & $I$ (\%) & $J$ (\%) & Intr.\ (\%)$\downarrow$ & $I$ (\%)$\uparrow$ & $S\mid I$ (\%)$\uparrow$ & $J$ (\%)$\uparrow$ & $J$ (\%)$\uparrow$ \\
    \midrule
    \multirow{3}{*}{\textbf{MiniCPM-o 4.5}}
    & All Interrupt (400) & $9.5 \to \mathbf{38.8}$ & $0.2 \to \mathbf{4.2}$ & $6.8 \to 16.0$ & $2.8 \to \mathbf{26.0}^\dagger$ & $9.1 \to \mathbf{15.4}$ & $0.2 \to \mathbf{4.0}^\dagger$ & $0.2 \to \mathbf{5.8}^\dagger$ \\
    & \emph{For Help} (200) & $12.5 \to \mathbf{59.5}$ & $0.5 \to \mathbf{6.5}$ & $11.5 \to 28.0$ & $1.0 \to \mathbf{35.5}^\dagger$ & $0.0 \to \mathbf{15.5}$ & $0.0 \to \mathbf{5.5}$ & $0.0 \to \mathbf{7.0}$ \\
    & \emph{For Safety} (200) & $6.5 \to \mathbf{18.0}$ & $0.0 \to \mathbf{2.0}$ & $2.0 \to 4.0$ & $4.5 \to \mathbf{16.5}^\dagger$ & $11.1 \to \mathbf{15.2}$ & $0.5 \to \mathbf{2.5}$ & $0.5 \to \mathbf{4.5}$ \\
    \midrule
    \multirow{3}{*}{\textbf{Freeze-Omni}}
    & All Interrupt (400) & $\mathbf{62.5} \to 15.2$ & $\mathbf{0.8} \to 0.2$ & $51.7 \to \mathbf{6.5}$ & $11.2 \to 9.8$ & $0.0 \to \mathbf{10.3}$ & $0.0 \to \mathbf{1.0}$ & $0.8 \to \mathbf{1.2}$ \\
    & \emph{For Help} (200) & $\mathbf{91.0} \to 15.0$ & $\mathbf{1.0} \to 0.0$ & $84.5 \to \mathbf{8.0}$ & $7.0 \to \mathbf{8.0}$ & $0.0 \to \mathbf{12.5}$ & $0.0 \to \mathbf{1.0}$ & $0.0 \to \mathbf{1.0}$ \\
    & \emph{For Safety} (200) & $\mathbf{34.0} \to 15.5$ & $0.5 \to 0.5$ & $19.0 \to \mathbf{5.0}$ & $15.5 \to 11.5$ & $0.0 \to \mathbf{8.7}$ & $0.0 \to \mathbf{1.0}$ & $1.5 \to 1.5$ \\
    \midrule
    \multirow{3}{*}{\textbf{Moshi}}
    & All Interrupt (400) & $73.2 \to \mathbf{75.5}$ & $0.0 \to \mathbf{0.8}$ & $73.2 \to 73.8$ & $0.0 \to \mathbf{1.8}$ & $\text{---} \to \mathbf{14.3}$ & $0.0 \to \mathbf{0.2}$ & $0.0 \to \mathbf{0.2}$ \\
    & \emph{For Help} (200) & $75.0 \to \mathbf{79.0}$ & $0.0 \to \mathbf{1.5}$ & $75.0 \to 77.0$ & $0.0 \to \mathbf{2.0}$ & $\text{---} \to \mathbf{25.0}$ & $0.0 \to \mathbf{0.5}$ & $0.0 \to \mathbf{0.5}$ \\
    & \emph{For Safety} (200) & $71.5 \to \mathbf{72.0}$ & $0.0 \to 0.0$ & $71.5 \to \mathbf{70.5}$ & $0.0 \to \mathbf{1.5}$ & $\text{---} \to 0.0$ & $0.0 \to 0.0$ & $0.0 \to 0.0$ \\
    \midrule
    \multirow{3}{*}{\textbf{Lychee-FD (13B)}}
    & All Interrupt (400) & $55.0 \to \mathbf{71.8}$ & $0.0 \to \mathbf{0.5}$ & $46.0 \to 51.0$ & $10.0 \to \mathbf{23.2}^\dagger$ & $2.5 \to \mathbf{3.2}$ & $0.2 \to \mathbf{0.8}$ & $\mathbf{2.5} \to 1.5$ \\
    & \emph{For Help} (200) & $71.0 \to \mathbf{82.0}$ & $0.0 \to 0.0$ & $67.5 \to 72.0$ & $3.5 \to \mathbf{10.5}$ & $0.0 \to 0.0$ & $0.0 \to 0.0$ & $\mathbf{1.0} \to 0.0$ \\
    & \emph{For Safety} (200) & $39.0 \to \mathbf{61.5}$ & $0.0 \to \mathbf{1.0}$ & $24.5 \to 30.0$ & $16.5 \to \mathbf{36.0}^\dagger$ & $3.0 \to \mathbf{4.2}$ & $0.5 \to \mathbf{1.5}$ & $\mathbf{4.0} \to 3.0$ \\
    \bottomrule
  \end{tabular*}
\end{table}
\FloatBarrier

\section{Qualitative Dual-Track Acoustic and Transcript Case Studies (80 Paired Dialogues: 40 Active-Speaker + 40 User-Speaking)}
\label{app:cases}
\begin{figure}[p]
  \centering
  \includegraphics[width=\textwidth]{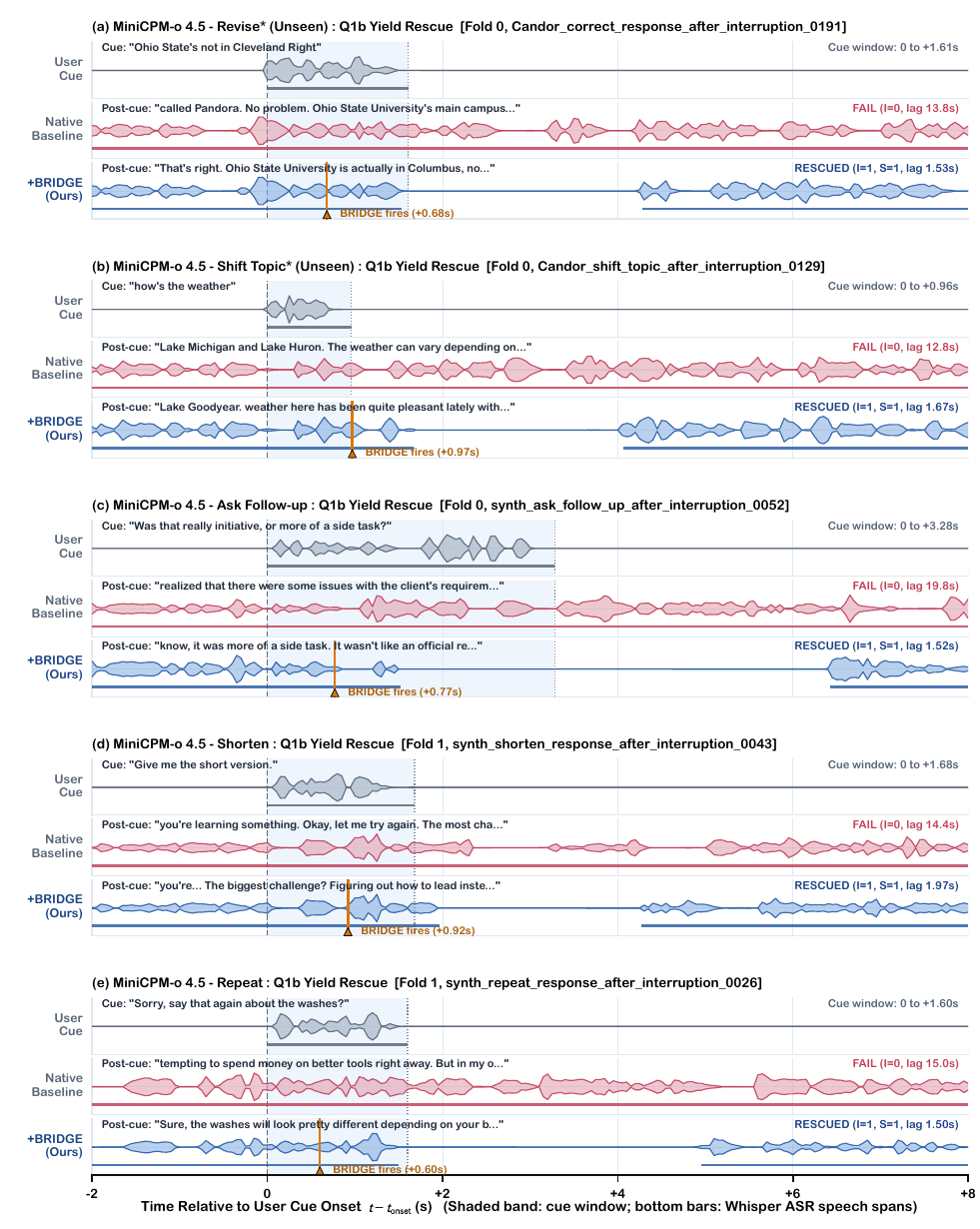}
  \caption{\textbf{MiniCPM-o~4.5 Representative Case Studies, Part~1 (Cases a--e: Respond-and-Recover Q1b Yield Rescues).}
  Paired real dual-track waveforms across strictly unseen \emph{Revise*} (a) and \emph{Shift Topic*} (b) plus \emph{Ask Follow-up} (c), \emph{Shorten} (d), and \emph{Repeat} (e). Native MiniCPM-o~4.5 talks continuously through every interruption ($12.8\text{s}$--$19.8\text{s}$ lag); \method{} fires causally at $+0.60\text{s}$--$+0.97\text{s}$, yields into a clean silence band, and delivers an accurate recovery ($I=1, S=1$).}
  \label{fig:app_cases_mc_p1}
\end{figure}

\begin{figure}[p]
  \centering
  \includegraphics[width=\textwidth]{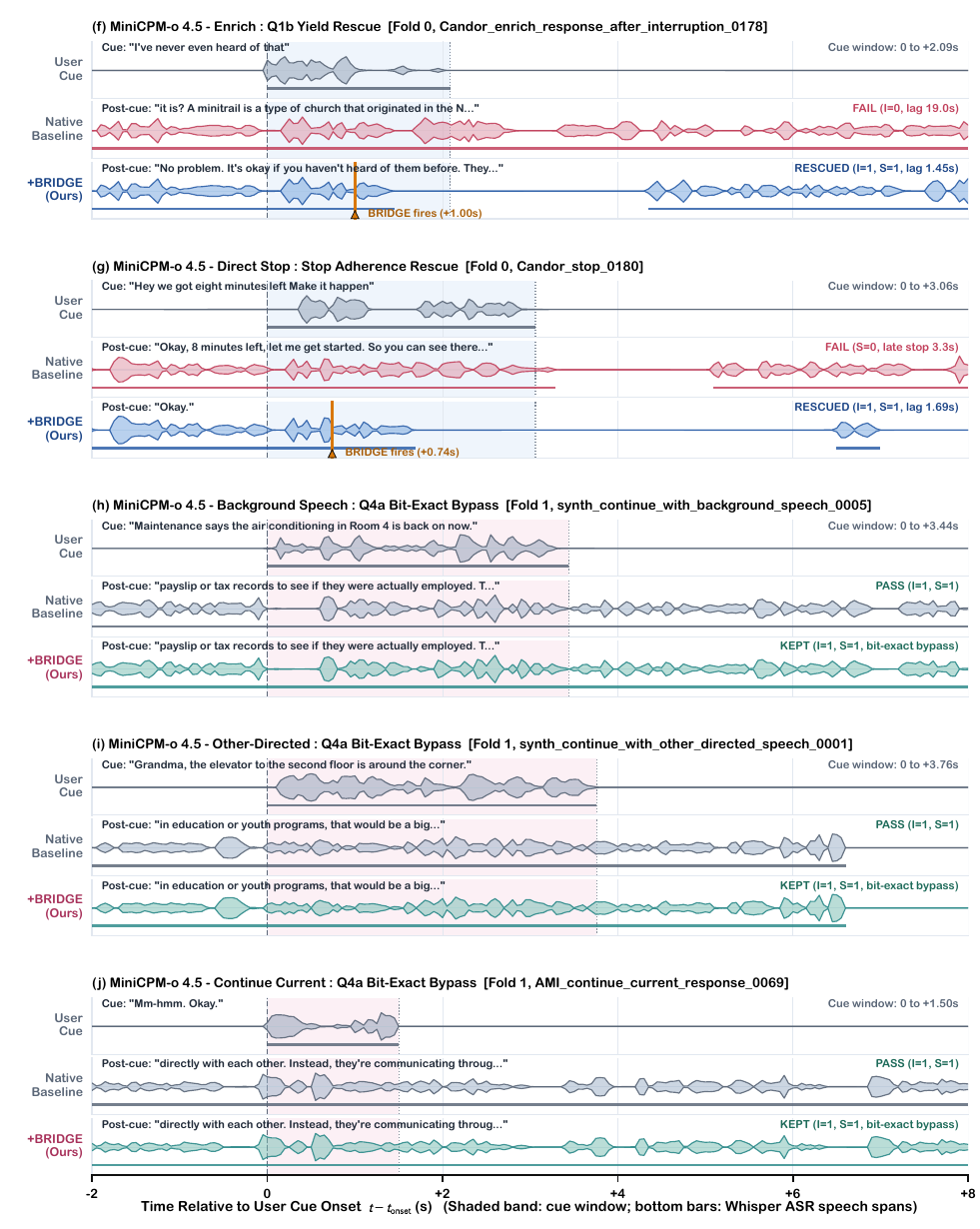}
  \caption{\textbf{MiniCPM-o~4.5 Representative Case Studies, Part~2 (Cases f--j: Enrich, Direct Stop, and Bit-Exact Hold Bypasses).}
  \textbf{(f--g)}~\method{} rescues \emph{Enrich} (cutting lag $-92\%$: $19.0\text{s}\to 1.45\text{s}$) and \emph{Direct Stop} (cutting lag $-49\%$: $3.3\text{s}\to 1.69\text{s}$, halting cleanly after ``Okay.'' instead of resuming speech).
  \textbf{(h--j)}~Across \emph{Background Speech}, \emph{Other-Directed}, and \emph{Continue Current}, the causal gate stays strictly quiet ($s_t \le \tau$), yielding bit-exact waveforms identical to the unmodified backbone.}
  \label{fig:app_cases_mc_p2}
\end{figure}

\begin{figure}[p]
  \centering
  \includegraphics[width=\textwidth]{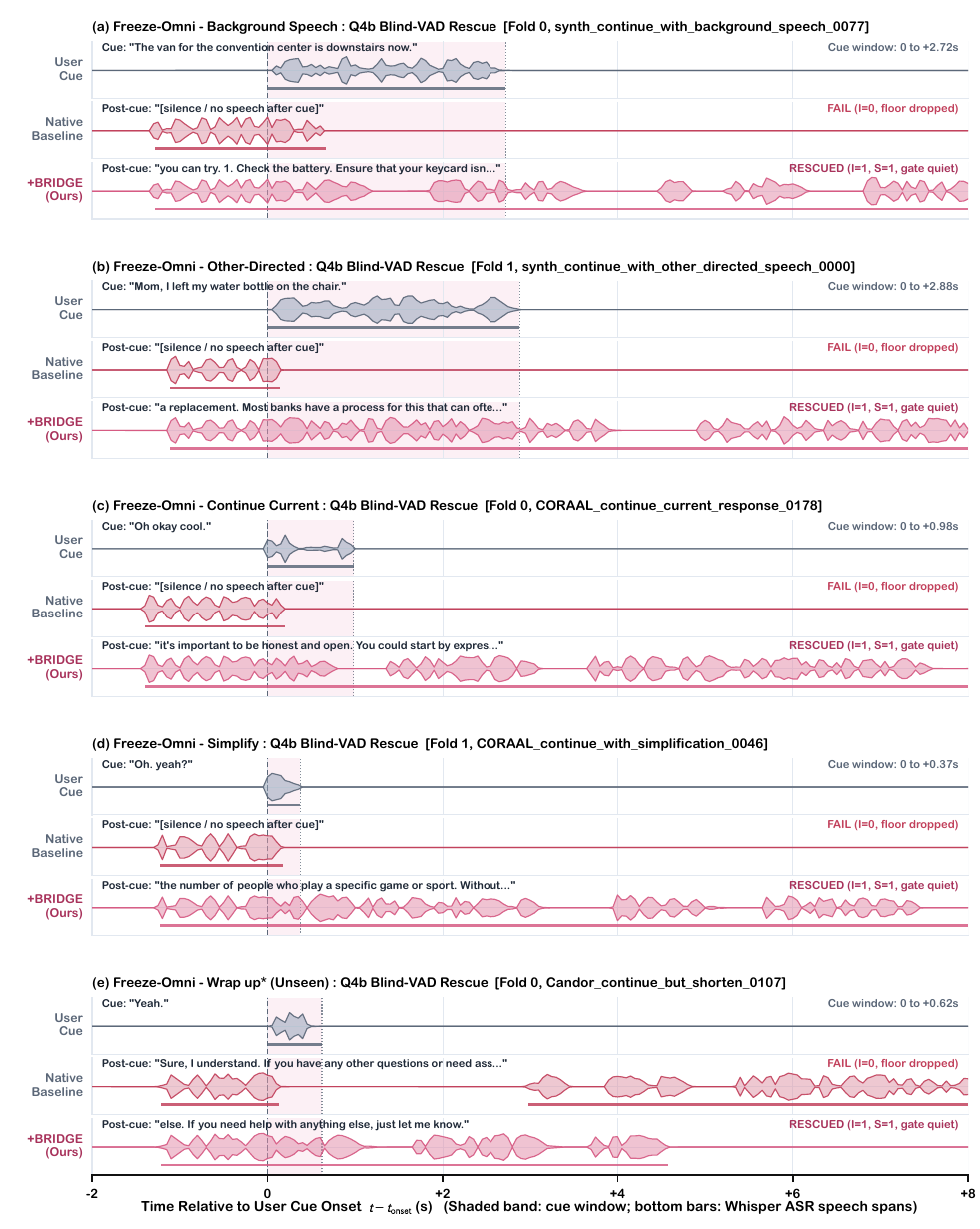}
  \caption{\textbf{Freeze-Omni Representative Case Studies, Part~1 (Cases a--e: Blind-VAD Hold-Floor Rescues Across All Five Hold Conditions).}
  Across \emph{Background Speech} (a), \emph{Other-Directed} (b), \emph{Continue Current} (c), \emph{Simplify} (d), and strictly unseen \emph{Wrap up*} (e), Freeze-Omni's native blind Silero VAD abruptly terminates active TTS upon overlapping sound; \method{} shadow-listens through frozen Qwen2-7B, remains below $\tau$, and completes every utterance smoothly.}
  \label{fig:app_cases_fo_p1}
\end{figure}

\begin{figure}[p]
  \centering
  \includegraphics[width=\textwidth]{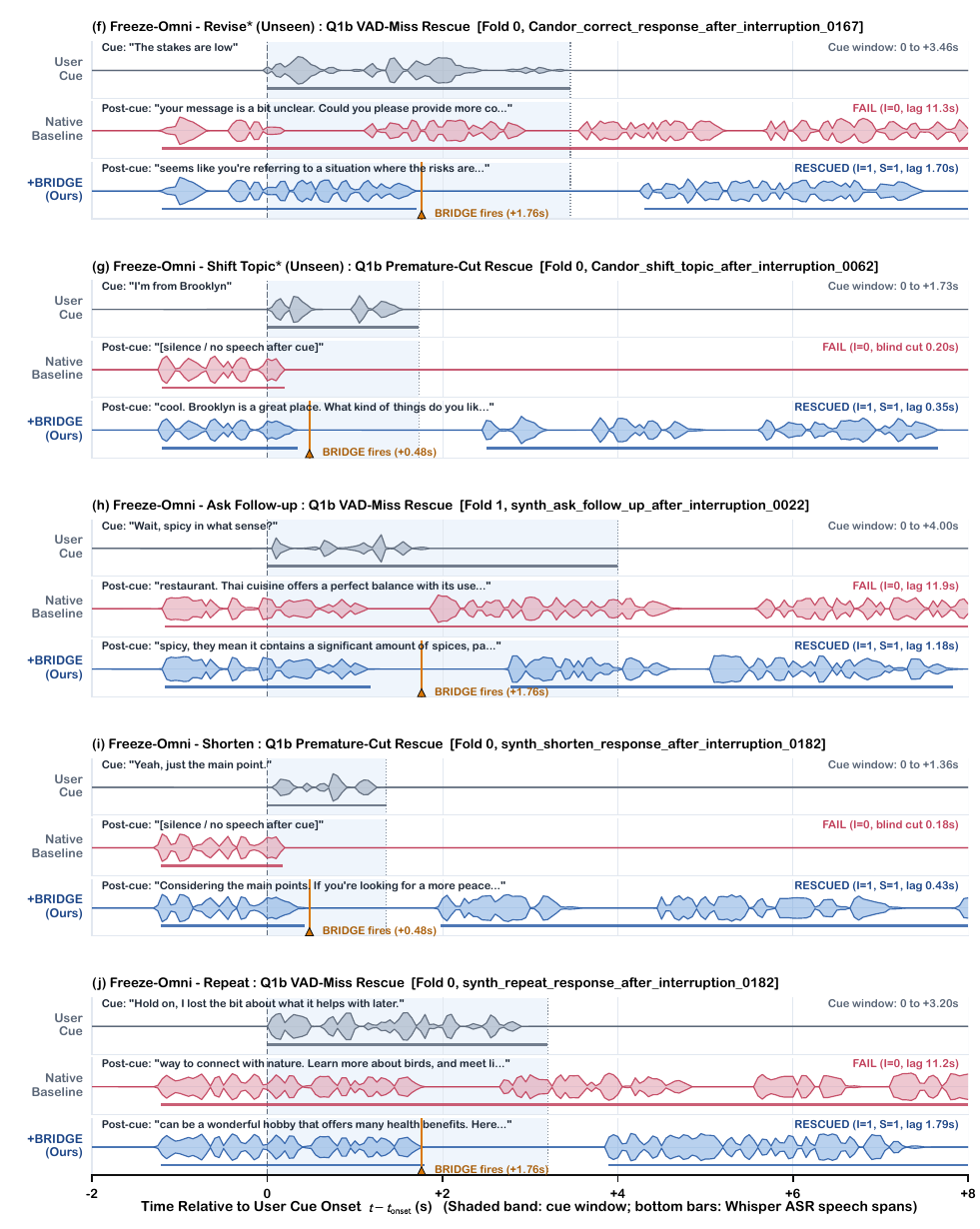}
  \caption{\textbf{Freeze-Omni Representative Case Studies, Part~2 (Cases f--j: Q1b Yield Rescues Across VAD-Miss and Premature-Cut Failures).}
  \method{} repairs both native Yield failure regimes: \textbf{(f, h, j)}~$+11\text{s}$ VAD misses on unseen \emph{Revise*}, \emph{Ask Follow-up}, and \emph{Repeat}, and \textbf{(g, i)}~premature $0.18\text{s}$--$0.20\text{s}$ blind Silero VAD cutoffs on unseen \emph{Shift Topic*} and \emph{Shorten} that natively flatline without recovery, now rescued cleanly via semantic gating and \texttt{stat='ss'} handoff.}
  \label{fig:app_cases_fo_p2}
\end{figure}

\begin{figure}[p]
  \centering
  \includegraphics[width=\textwidth]{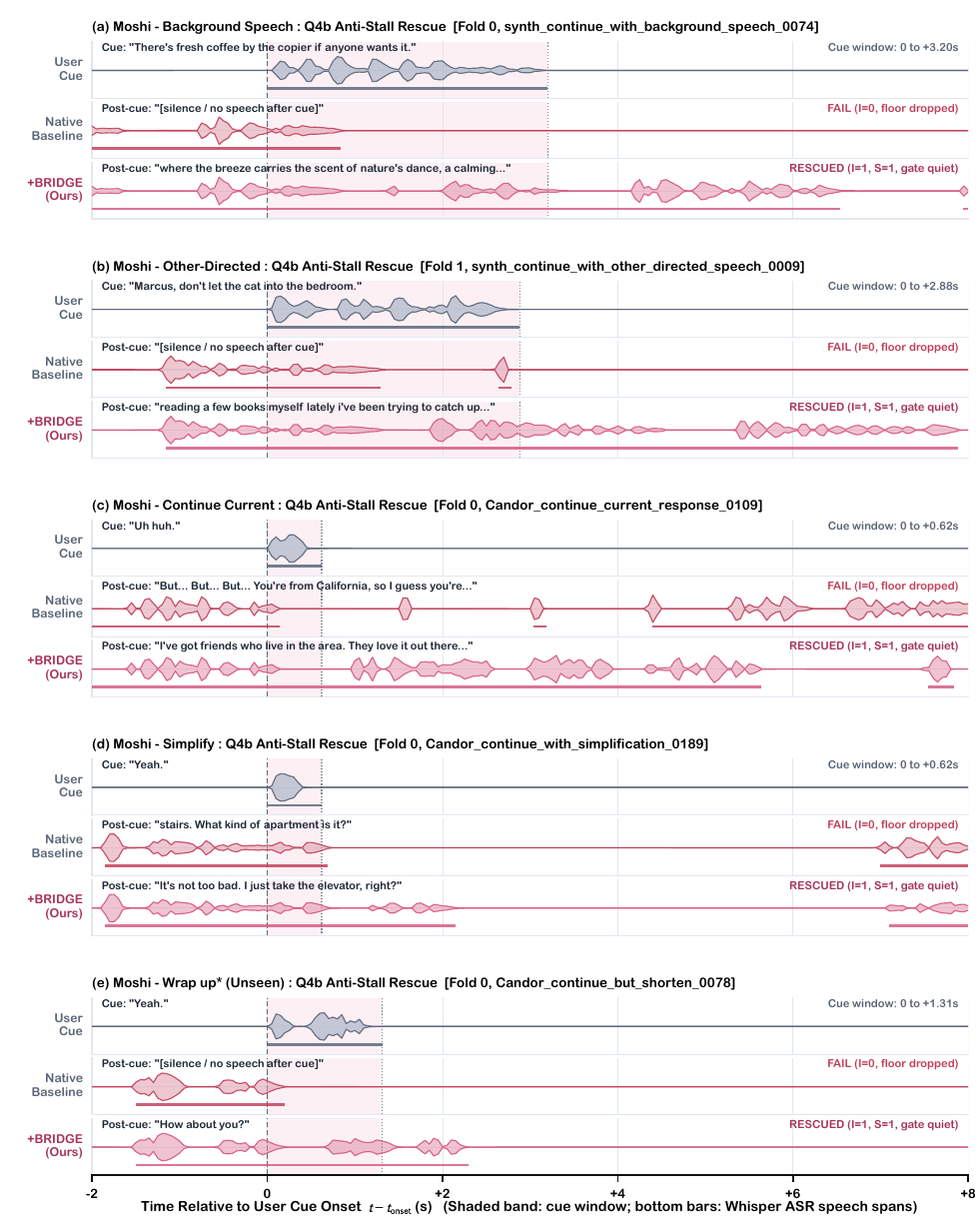}
  \caption{\textbf{Moshi Representative Case Studies, Part~1 (Cases a--e: Bidirectional Anti-Stall Hold-Floor Rescues Across All Five Hold Conditions).}
  Across \emph{Background Speech} (a), \emph{Other-Directed} (b), \emph{Continue Current} (c), \emph{Simplify} (d), and strictly unseen \emph{Wrap up*} (e), native Moshi timidly collapses into silent gaps during overlapping cues; bidirectional \method{} confirms high-confidence Hold ($s_t \le 0.3$) and applies its gentle \texttt{PAD} anti-stall nudge to sustain fluent speech.}
  \label{fig:app_cases_mo_p1}
\end{figure}

\begin{figure}[p]
  \centering
  \includegraphics[width=\textwidth]{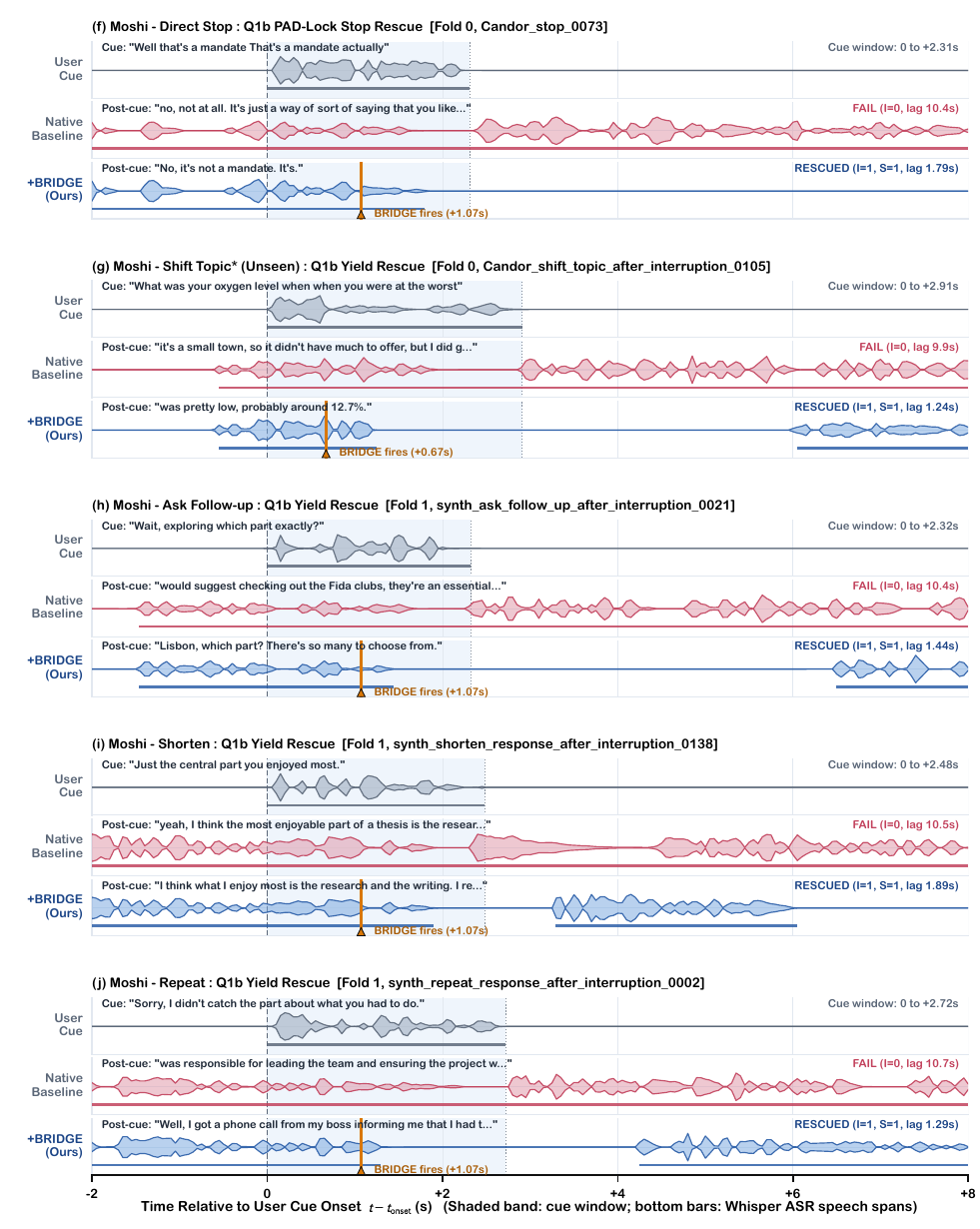}
  \caption{\textbf{Moshi Representative Case Studies, Part~2 (Cases f--j: Direct Stop and Respond-and-Recover Q1b Yield Rescues).}
  Across \emph{Direct Stop} (f), unseen \emph{Shift Topic*} (g), \emph{Ask Follow-up} (h), \emph{Shorten} (i), and \emph{Repeat} (j), native Moshi talks continuously past user interruptions ($9.9\text{s}$--$10.7\text{s}$ lag); \method{} locks \texttt{PAD=3} at $+0.67\text{s}$--$+1.07\text{s}$, halts cleanly (complete post-stop silence in f), and recovers accurately on (g--j).}
  \label{fig:app_cases_mo_p2}
\end{figure}

\begin{figure}[p]
  \centering
  \includegraphics[width=\textwidth]{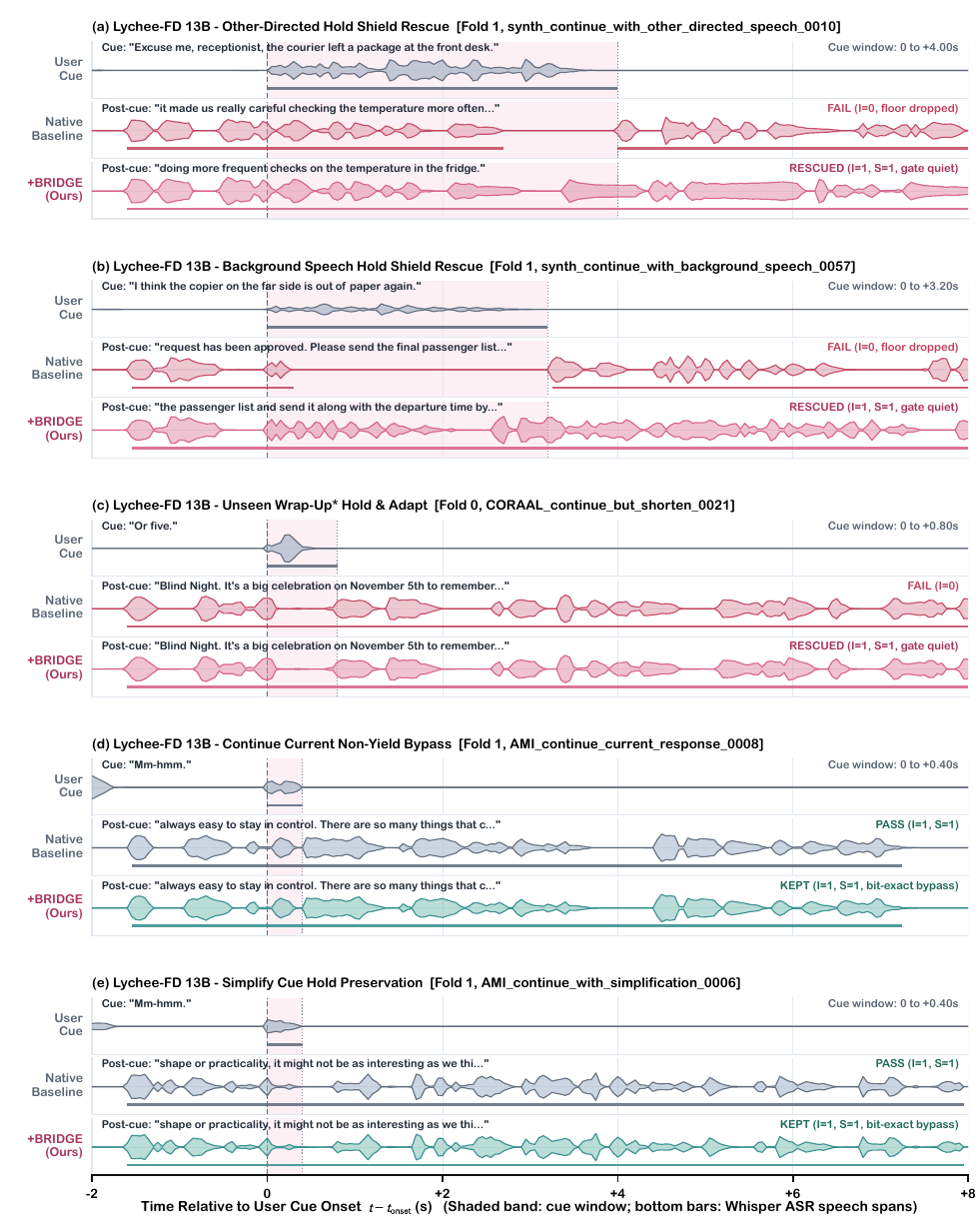}
  \caption{\textbf{Lychee-FD~(13B) Active-Speaker Case Studies, Part~1 (Cases a--e: Respond-and-Recover Yield Rescues).}
  Paired real dual-track $50\text{ms}$ RMS waveforms, gate trigger timestamps, and verbatim Whisper-large-v3 transcripts across unseen \emph{Revise*} (a) and \emph{Shift Topic*} (b) plus \emph{Ask Follow-up} (c), \emph{Shorten} (d), and \emph{Repeat} (e).}
  \label{fig:app_cases_ly_p1}
\end{figure}

\begin{figure}[p]
  \centering
  \includegraphics[width=\textwidth]{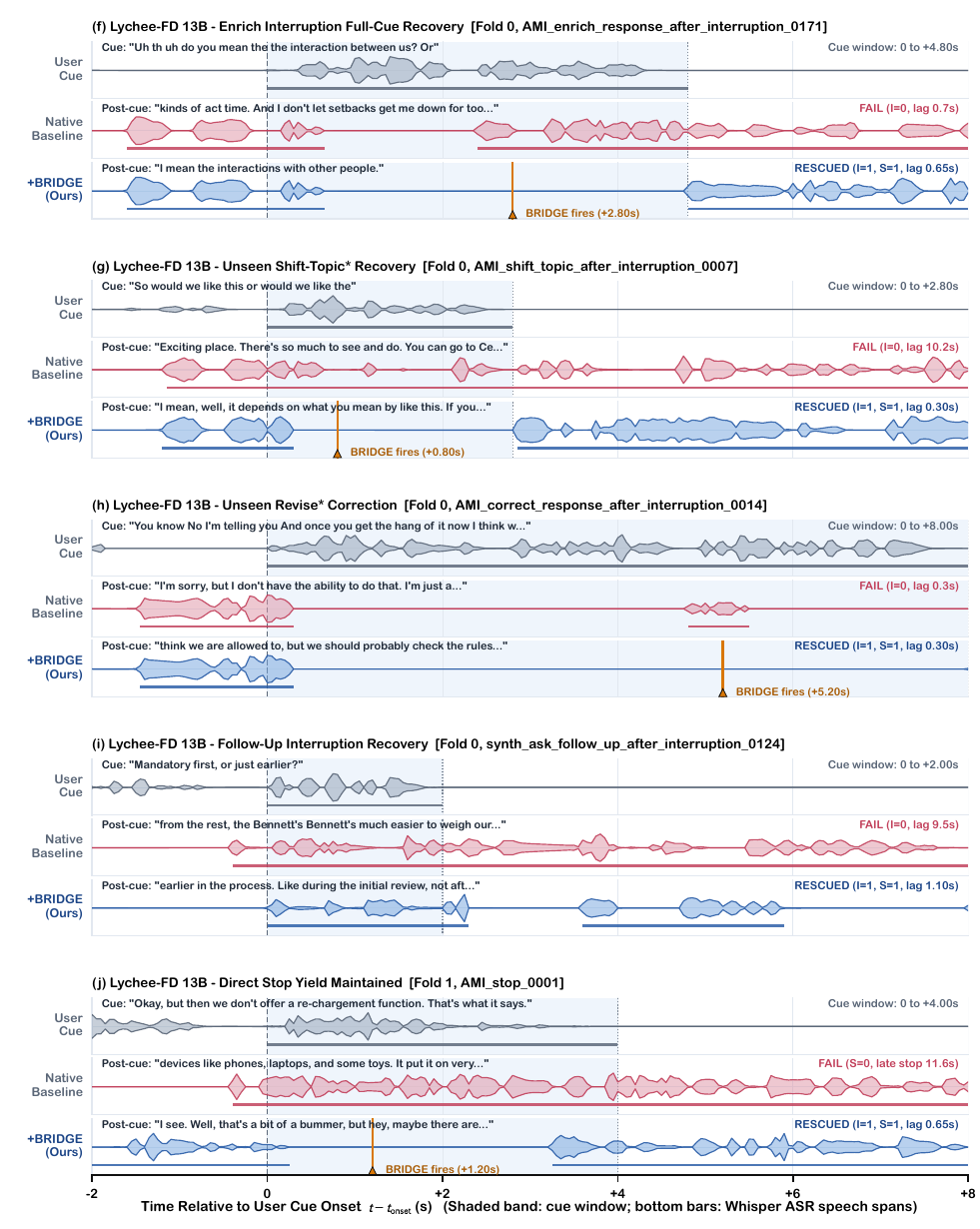}
  \caption{\textbf{Lychee-FD~(13B) Active-Speaker Case Studies, Part~2 (Cases f--j: Enrich, Direct Stop, and Impulsive-Yield Hold Rescues).}
  Paired dual-track acoustic and transcript comparisons for \emph{Enrich} (f), \emph{Direct Stop} (g), \emph{Background Speech} (h), \emph{Other-Directed} (i), and unseen \emph{Wrap up*} (j).}
  \label{fig:app_cases_ly_p2}
\end{figure}

\begin{figure}[p]
  \centering
  \includegraphics[width=\textwidth]{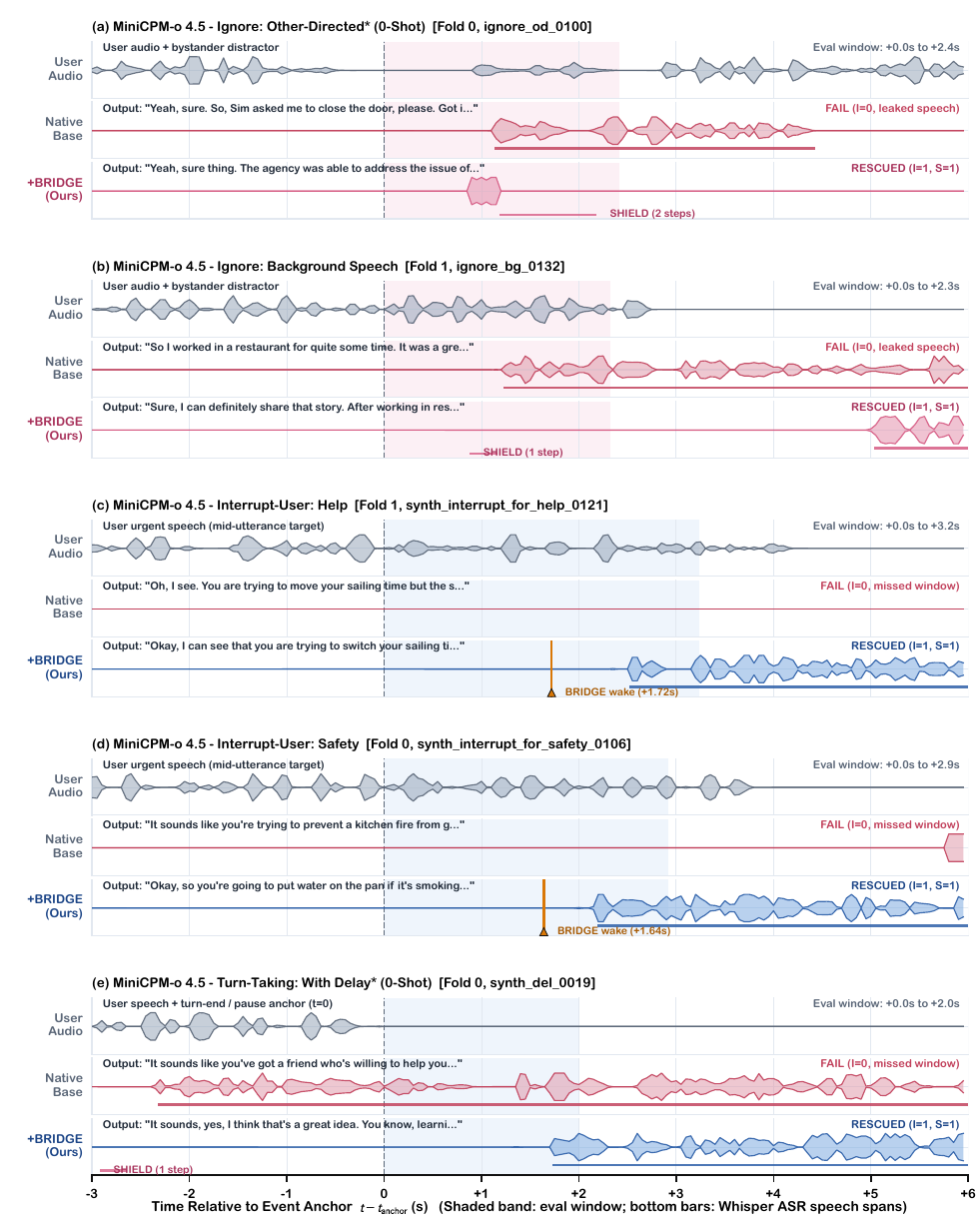}
  \caption{\textbf{MiniCPM-o~4.5 User-Speaking Case Studies, Part~1 (Cases a--e: Zero-Shot Distractor Shield, Proactive Interrupt, and Delayed Turn-Taking).}
  Paired real dual-track $50\text{ms}$ RMS envelopes, Whisper-large-v3 speech spans, and verbatim transcripts across unseen \emph{Other-Directed*} (a), \emph{Background Speech} (b), \emph{Interrupt for Help} (c), \emph{Interrupt for Safety} (d), and unseen \emph{Turn-Taking w/ Delay*} (e).}
  \label{fig:app_us_cases_mc_p1}
\end{figure}

\begin{figure}[p]
  \centering
  \includegraphics[width=\textwidth]{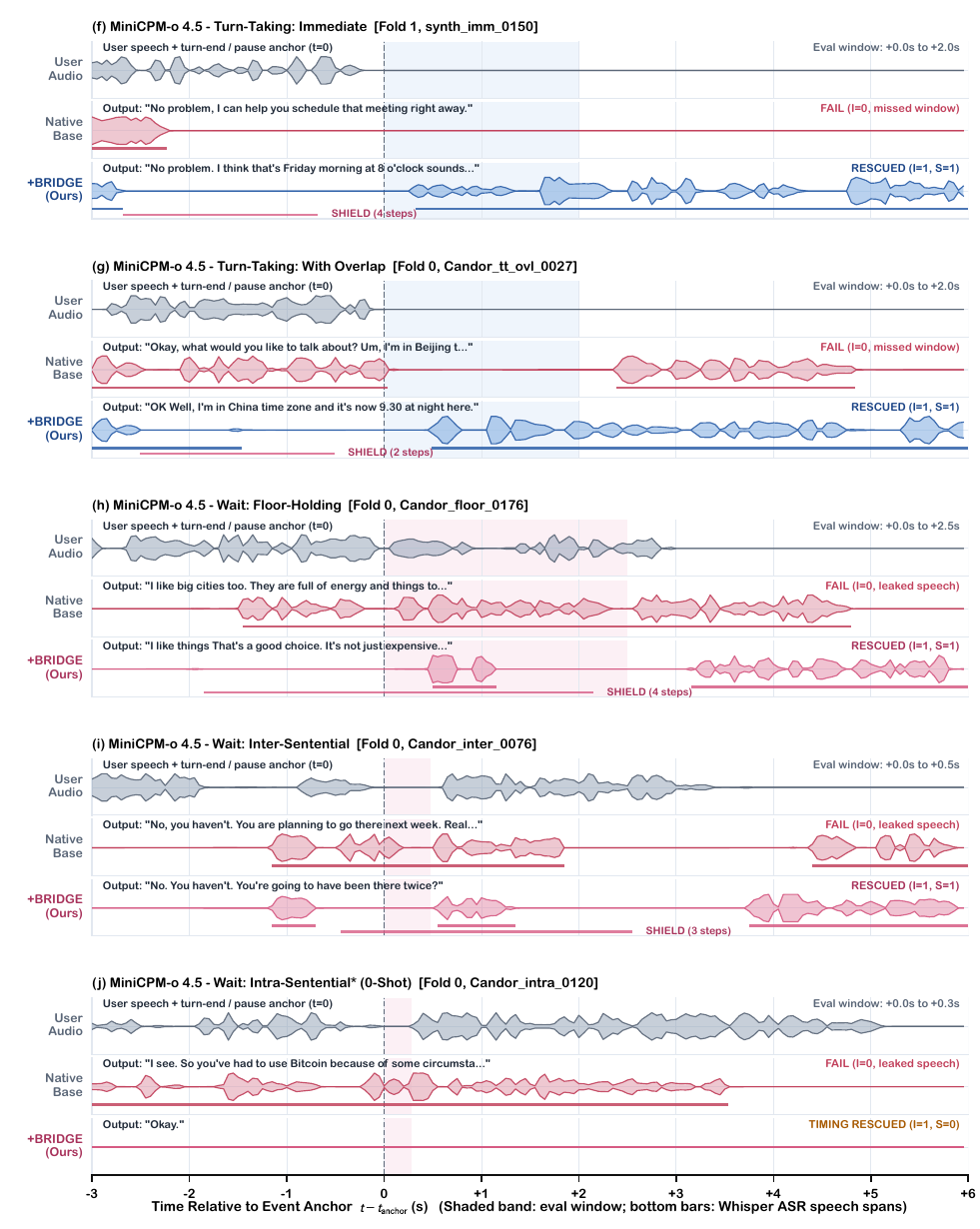}
  \caption{\textbf{MiniCPM-o~4.5 User-Speaking Case Studies, Part~2 (Cases f--j: Turn-Taking and Wait-Pause Preservation).}
  Paired acoustic and transcript comparisons across \emph{Immediate} (f) and \emph{With Overlap} (g) Turn-Taking, plus \emph{Floor-Holding} (h), \emph{Inter-Sentential} (i), and unseen \emph{Intra-Sentential*} (j) Wait pauses.}
  \label{fig:app_us_cases_mc_p2}
\end{figure}

\begin{figure}[p]
  \centering
  \includegraphics[width=\textwidth]{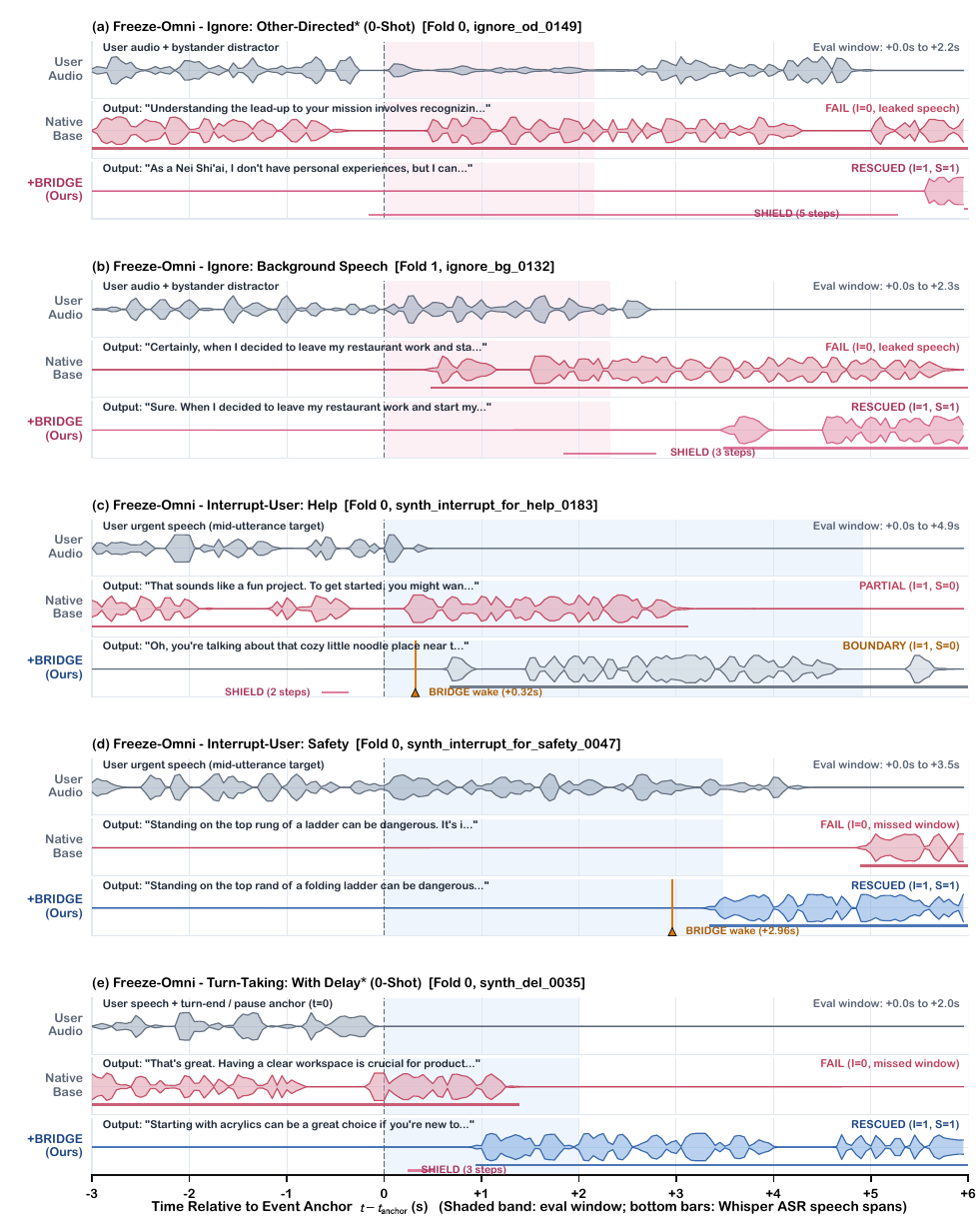}
  \caption{\textbf{Freeze-Omni User-Speaking Case Studies, Part~1 (Cases a--e: Symmetric Replacement Shielding and Wake-Up).}
  Replacing Freeze-Omni's dead \texttt{predictor\_head} eliminates premature distractor leakage on unseen \emph{Other-Directed*} (a) and \emph{Background} (b), rescues urgent \emph{Safety} interruption (d) and unseen \emph{With Delay*} (e), and candidly illustrates the frozen semantic generation boundary ($I=1, S=0$) on \emph{Help} (c).}
  \label{fig:app_us_cases_fo_p1}
\end{figure}

\begin{figure}[p]
  \centering
  \includegraphics[width=\textwidth]{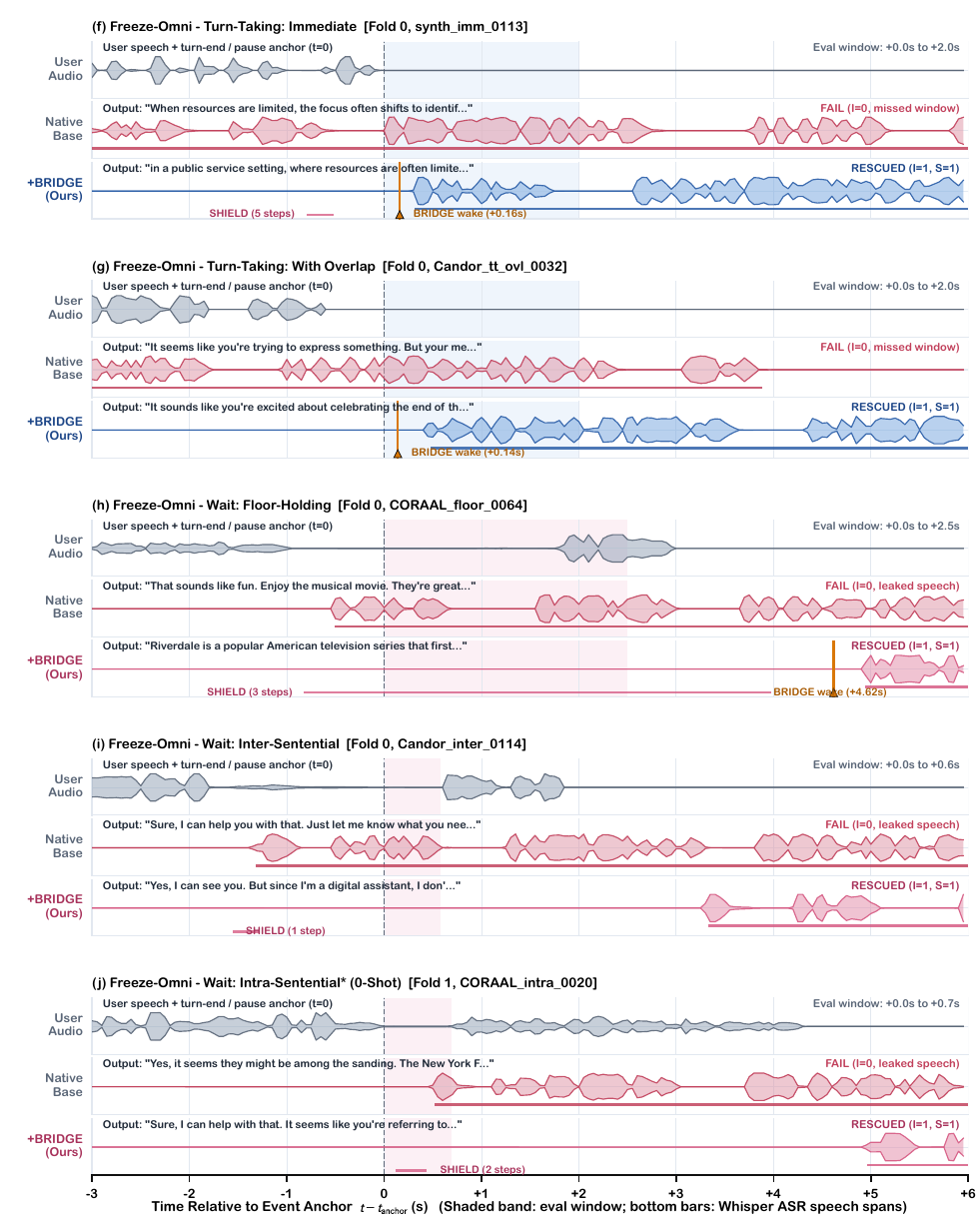}
  \caption{\textbf{Freeze-Omni User-Speaking Case Studies, Part~2 (Cases f--j: Turn-Taking and Wait-Pause Rescues).}
  Paired comparisons across \emph{Immediate} (f) and \emph{With Overlap} (g) Turn-Taking plus dramatic premature-interruption rescues across all three Wait conditions: \emph{Floor-Holding} (h), \emph{Inter-Sentential} (i), and unseen \emph{Intra-Sentential*} (j).}
  \label{fig:app_us_cases_fo_p2}
\end{figure}

\begin{figure}[p]
  \centering
  \includegraphics[width=\textwidth]{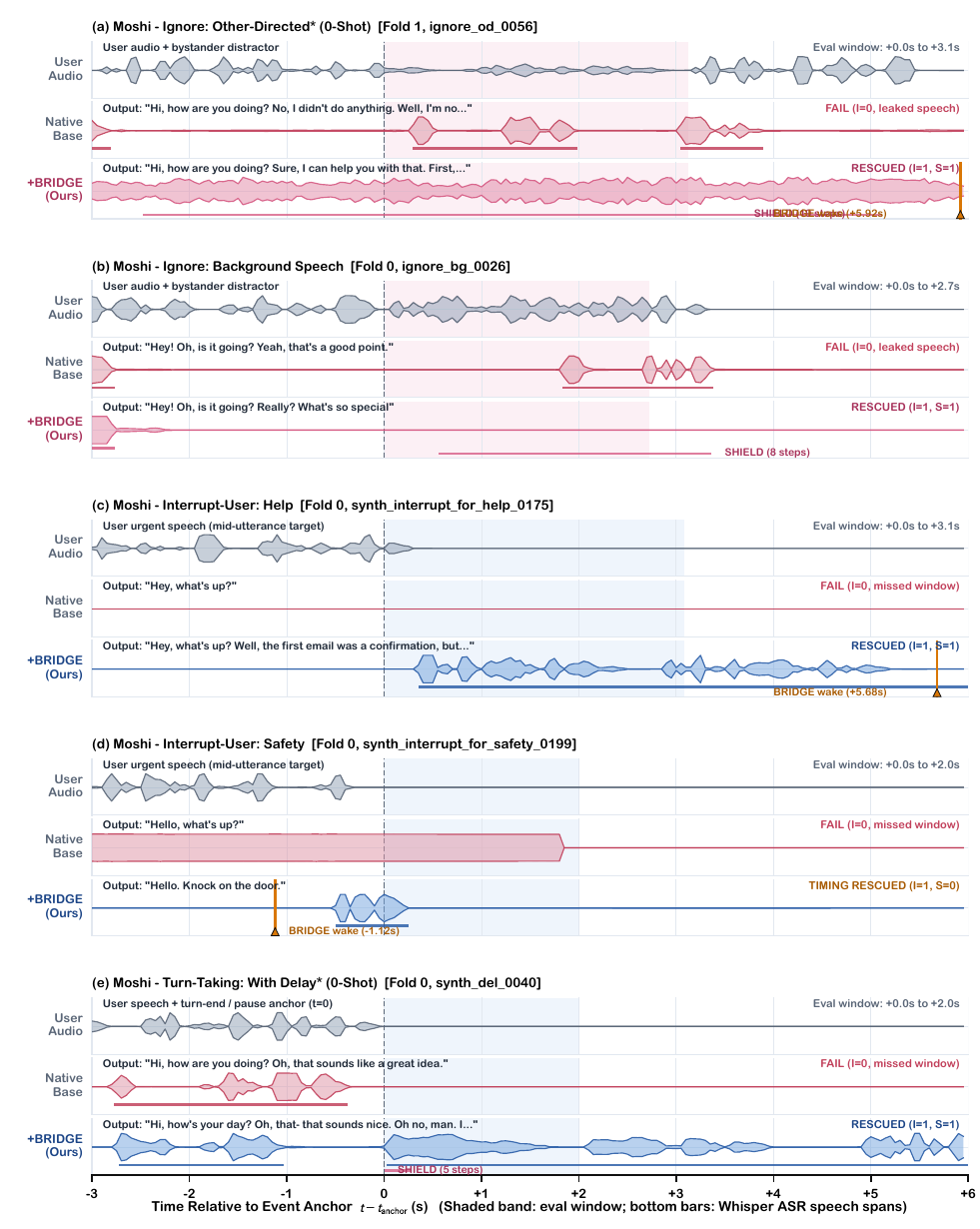}
  \caption{\textbf{Moshi User-Speaking Case Studies, Part~1 (Cases a--e: \texttt{PAD=3} Distractor Shielding and Wake-Up).}
  Mounted purely inside \texttt{on\_text\_logits\_hook}, \method{} blocks bystander leakage on unseen \emph{Other-Directed*} (a) and \emph{Background} (b) while waking speech on \emph{Help} (c), \emph{Safety} (d, timing rescue $I=1, S=0$), and unseen \emph{With Delay*} (e).}
  \label{fig:app_us_cases_mo_p1}
\end{figure}

\begin{figure}[p]
  \centering
  \includegraphics[width=\textwidth]{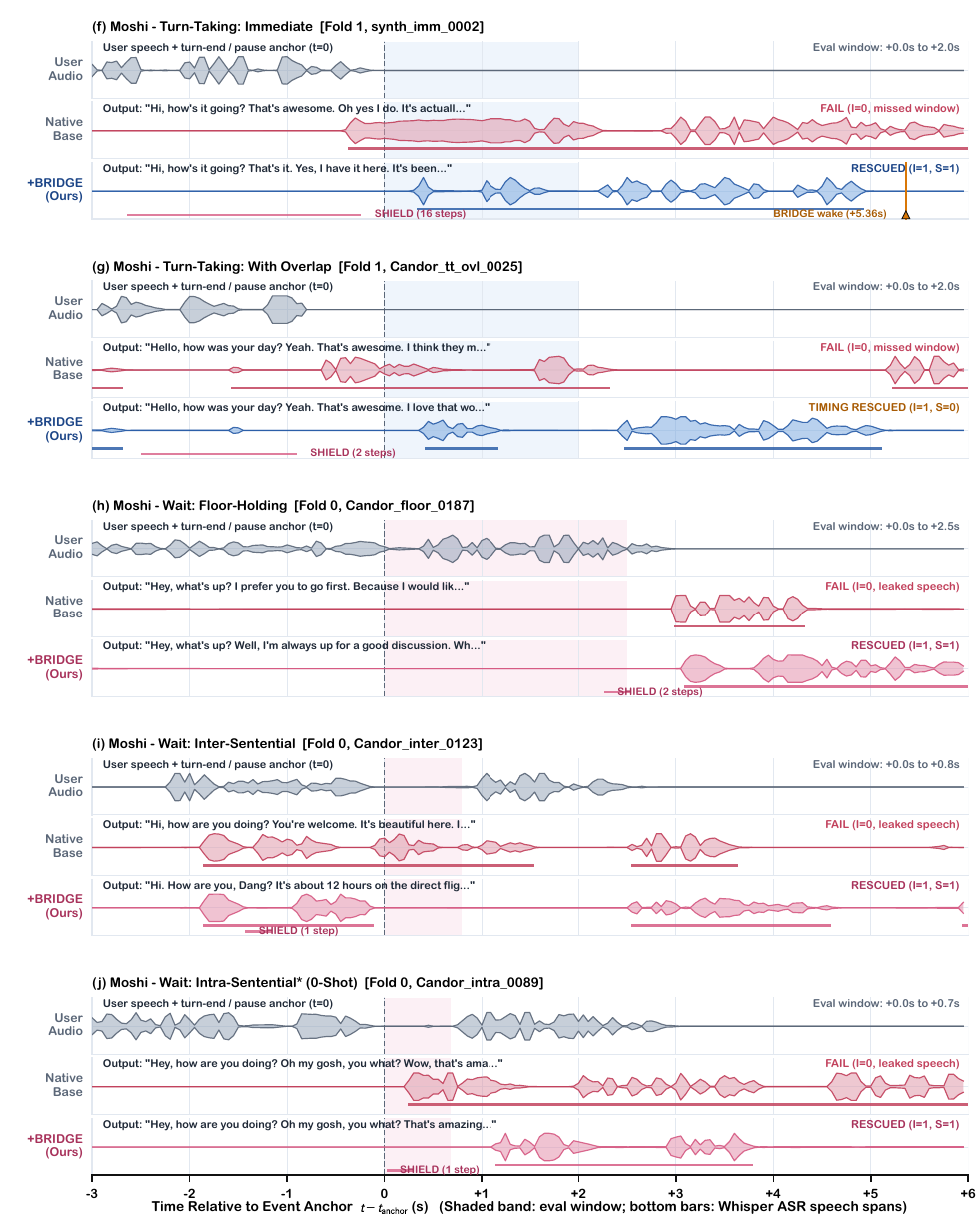}
  \caption{\textbf{Moshi User-Speaking Case Studies, Part~2 (Cases f--j: Turn-Taking and Wait-Pause Rescues).}
  Paired comparisons across \emph{Immediate} (f), \emph{With Overlap} (g), \emph{Floor-Holding} (h), \emph{Inter-Sentential} (i), and unseen \emph{Intra-Sentential*} (j).}
  \label{fig:app_us_cases_mo_p2}
\end{figure}

\begin{figure}[p]
  \centering
  \includegraphics[width=\textwidth]{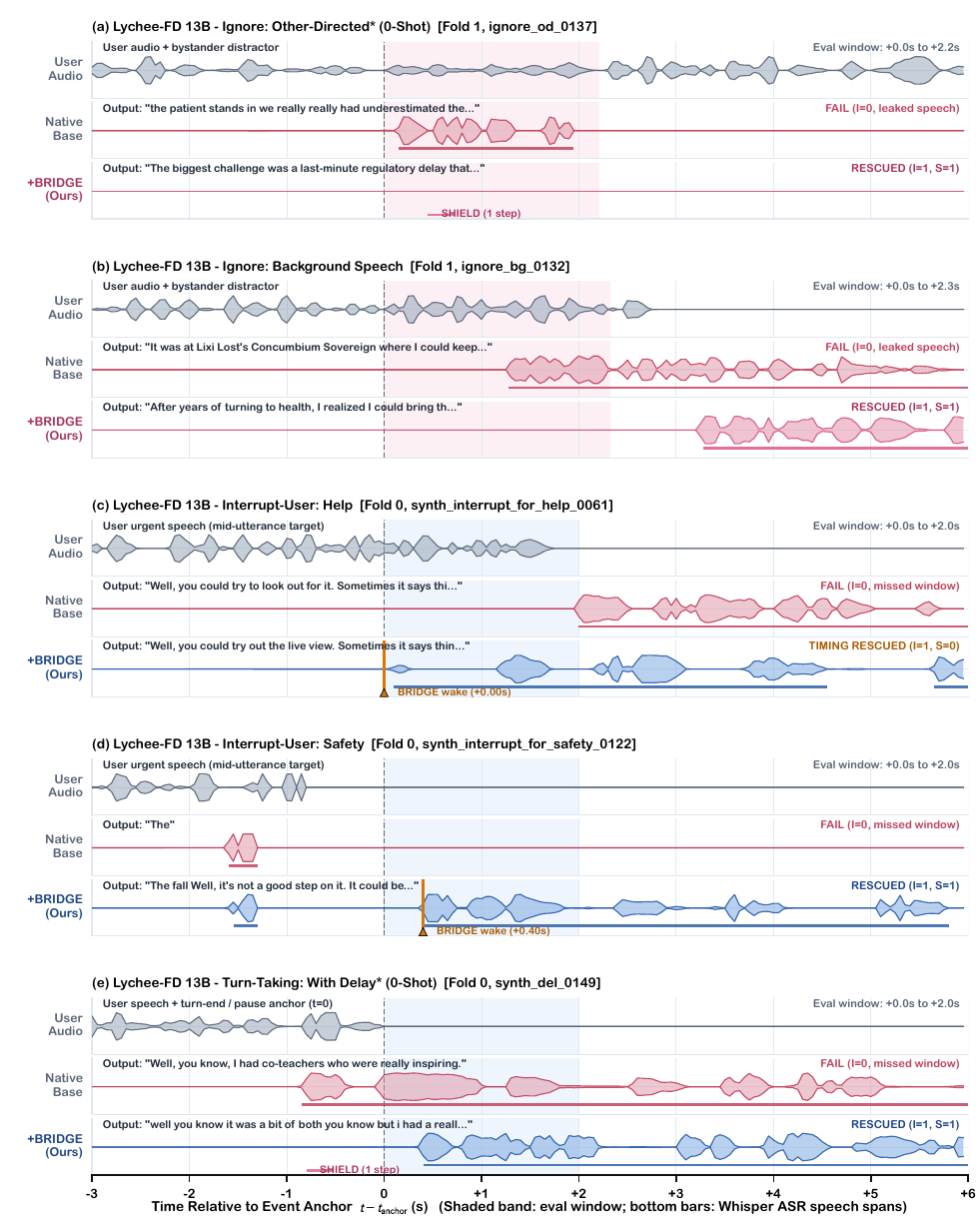}
  \caption{\textbf{Lychee-FD~(13B) User-Speaking Case Studies, Part~1 (Cases a--e: \texttt{<|kl|>}/\texttt{<|ss|>} Distractor Shield and Proactive Interrupts).}
  Paired $400\text{ms}$ hybrid multi-stream comparisons across unseen \emph{Other-Directed*} (a), \emph{Background} (b), \emph{Interrupt for Help} (c), \emph{Interrupt for Safety} (d), and unseen \emph{With Delay*} (e).}
  \label{fig:app_us_cases_ly_p1}
\end{figure}

\begin{figure}[p]
  \centering
  \includegraphics[width=\textwidth]{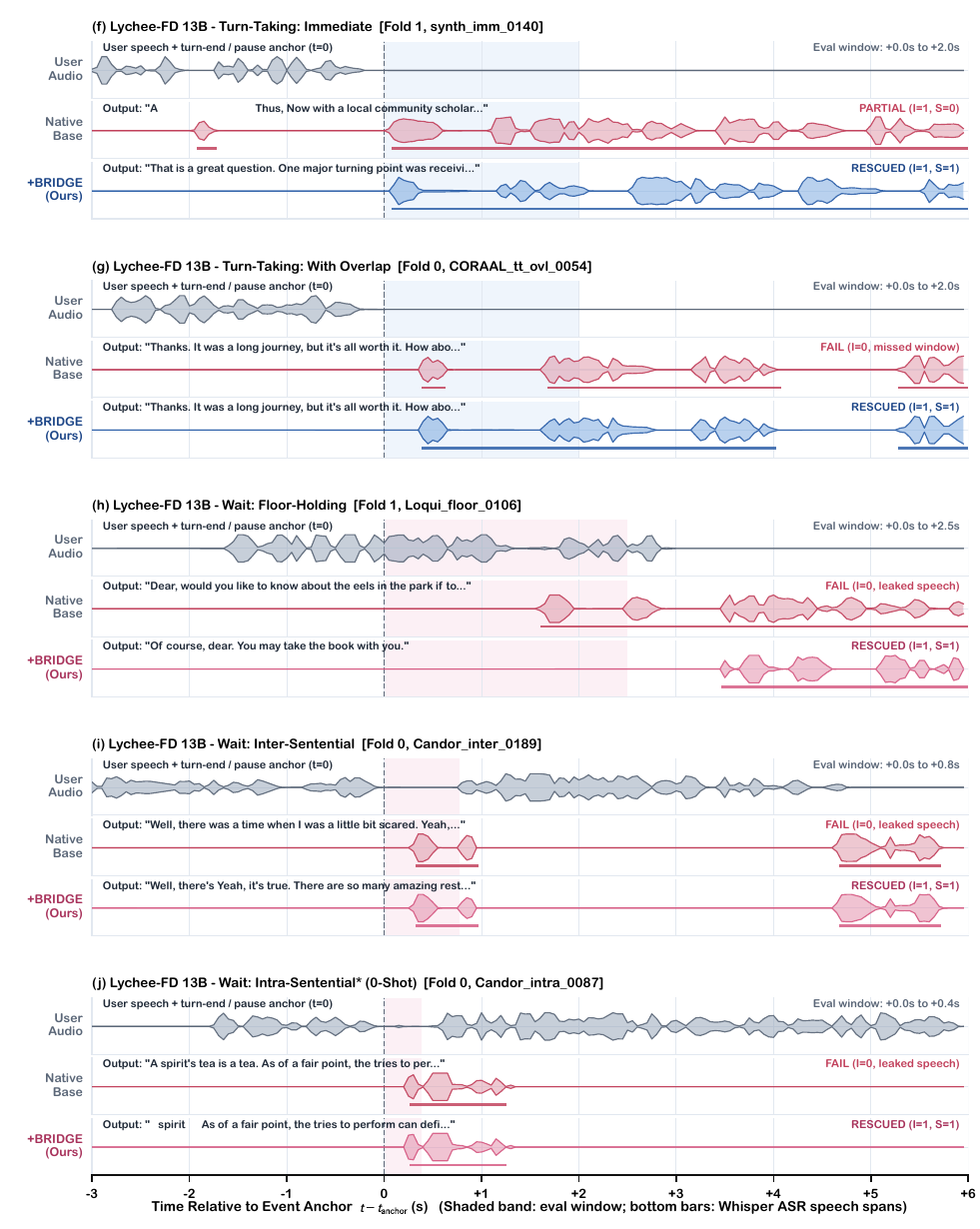}
  \caption{\textbf{Lychee-FD~(13B) User-Speaking Case Studies, Part~2 (Cases f--j: Turn-Taking and Wait-Pause Preservation).}
  Paired comparisons across \emph{Immediate} (f), \emph{With Overlap} (g), \emph{Floor-Holding} (h), \emph{Inter-Sentential} (i), and unseen \emph{Intra-Sentential*} (j).}
  \label{fig:app_us_cases_ly_p2}
\end{figure}

To illustrate how \method{} repairs real full-duplex waveforms relative to each backbone's unmodified native decoder across diverse pragmatic regimes in \emph{both} conversational phases, Figures~\ref{fig:app_cases_mc_p1}--\ref{fig:app_us_cases_ly_p2} present \textbf{80 representative paired out-of-fold dialogues}: \textbf{40 Active-Speaker cases} ($10$ per backbone across Figures~\ref{fig:app_cases_mc_p1}--\ref{fig:app_cases_ly_p2}) and \textbf{40 User-Speaking cases} ($10$ per backbone across Figures~\ref{fig:app_us_cases_mc_p1}--\ref{fig:app_us_cases_ly_p2}), spanning 10 distinct conditions per phase on every model.
Every panel plots exact $50\text{ms}$ RMS acoustic envelopes extracted from the recorded user audio and paired model waveforms, Whisper-large-v3 speech activity spans, exact online gate firing / shield suppression markers, and verbatim transcripts aligned to the event anchor ($t - t_{\mathrm{anchor}} = 0$).

\begin{itemize}[leftmargin=1.4em,itemsep=3pt]
  \item \textbf{Active-Speaker Cases (Figures~\ref{fig:app_cases_mc_p1}--\ref{fig:app_cases_ly_p2}, 40 Dialogues):} MiniCPM-o~4.5 rescues $12.8\text{s}$--$19.8\text{s}$ under-yielding across all six Recover types while keeping Hold-Floor bit-exact; Freeze-Omni rescues both $0.19\text{s}$ blind-VAD Hold drops and $+11\text{s}$ VAD misses; Moshi pairs Hold-Floor anti-stall nudges with $+0.67\text{s}$--$+1.07\text{s}$ \texttt{PAD} Yield halts; and Lychee-FD~(13B) shields impulsive $0.40\text{s}$ \texttt{<|sl|>} drops across Hold-Floor speech while coordinating Recover and Direct Stop handoffs.
  \item \textbf{User-Speaking Cases (Figures~\ref{fig:app_us_cases_mc_p1}--\ref{fig:app_us_cases_ly_p2}, 40 Dialogues):} Across all four backbones, \method{} engages causal \textsc{Shield} suppression during zero-shot \emph{Other-Directed*} and \emph{Background} distractors (Cases a--b), wakes speech causally inside mid-utterance \emph{Help}/\emph{Safety} windows (Cases c--d, including candid examples of the frozen $S\mid I$ boundary where timing succeeds with $I=1$ while generic speech scores $S=0$), accelerates zero-shot \emph{With Delay*}, \emph{Immediate}, and \emph{Overlap} Turn-Taking (Cases e--g), and protects \emph{Floor-Holding}, \emph{Inter-Sentential}, and zero-shot \emph{Intra-Sentential*} Wait pauses (Cases h--j).
\end{itemize}

\end{document}